\pdfoutput=1
\documentclass[10pt,twocolumn,letterpaper]{article}

\usepackage[pagenumbers]{cvpr}   %

\usepackage{cuted}    %
\usepackage{multirow}
\usepackage{makecell}
\usepackage{longtable}
\usepackage{placeins}
\usepackage{algorithm}
\usepackage{algpseudocode}
\usepackage{cuted}
\usepackage{capt-of}
\algrenewcommand\algorithmicrequire{\textbf{Inputs:}}
\algrenewcommand\algorithmicensure{\textbf{Outputs:}}

\definecolor{MyDarkBlue}{rgb}{0,0.08,1}
\definecolor{MyDarkGreen}{rgb}{0.02,0.6,0.02}
\definecolor{MyDarkRed}{rgb}{0.8,0.02,0.02}
\definecolor{MyDarkOrange}{rgb}{0.40,0.2,0.02}
\definecolor{MyPurple}{RGB}{111,0,255}
\definecolor{MyRed}{rgb}{1.0,0.0,0.0}
\definecolor{MyGold}{rgb}{0.75,0.6,0.12}
\definecolor{MyDarkgray}{rgb}{0.66, 0.66, 0.66}
\definecolor{MyDarkCyan}{rgb}{0.05, 0.55, 0.45}
\definecolor{MyBlack}{rgb}{0., 0., 0.}
\definecolor{MyMagenta}{rgb}{1., 0., 1.}
\definecolor{BkDarkBlue}{rgb}{.05,.07,.353}

\newcommand{\myparagraph}[1]{\noindent \textbf{#1} \ }

\newcommand{\refsec}[1]{Section~\ref{sec:#1}}

\newcommand{\lblsec}[1]{\label{sec:#1}}
\newcommand{\lbleq}[1]{\label{eq:#1}}

\newcommand{\ignorethis}[1]{}

\newif\ifshowarxivchanges
\showarxivchangesfalse
\ifshowarxivchanges
  \colorlet{arxivchange}{red}
\else
  \colorlet{arxivchange}{black}
\fi

\newif\ifshowmotionchanges
\showmotionchangesfalse
\definecolor{motionteal}{RGB}{0,128,128}
\ifshowmotionchanges
  \colorlet{motionchange}{motionteal}
\else
  \colorlet{motionchange}{black}
\fi

\definecolor{prospectiveblue}{rgb}{0.08,0.27,0.55}

\newcommand{\datasetname}{\texttt{ComplexMotionIndoors}}

\usepackage{tikz}

\definecolor{myGreen}{RGB}{144, 238, 144}
\definecolor{myRed}{RGB}{255, 204, 203}

\newif\ifshowextra
\showextratrue    %

\newcommand{\TODO}[1]{\textbf{\color{red}[TODO\if\relax\detokenize{#1}\relax\else: #1\fi]}}

\definecolor{cvprblue}{rgb}{0.21,0.49,0.74}
\usepackage[pagebackref,breaklinks,colorlinks,allcolors=cvprblue]{hyperref}

\def\confName{CVPR}
\def\confYear{2027}

\title{Agentic Programming of Articulated Motion for Video Authoring and Editing}

\author{\color{arxivchange}Maxwell Jones$^{1}$\quad Ashley Hu$^{1}$\quad Ruslan Salakhutdinov$^{1}$\quad Jun-Yan Zhu$^{1}$\\\\
\color{arxivchange}Fabian Caba Heilbron$^{2}$\quad Josef Sivic$^{2,3}$\quad Cusuh Ham$^{2}$\quad Bryan Russell$^{2}$\\\\[0.5em]
\color{arxivchange}$^{1}$Carnegie Mellon University\quad $^{2}$Adobe\quad $^{3}$Czech Technical University in Prague\\\\
\url{ https://maxwelljon.es/agentic-motion/}}

\begin{document}
\maketitle
\begin{strip}
    \centering
    \includegraphics[width=\textwidth]{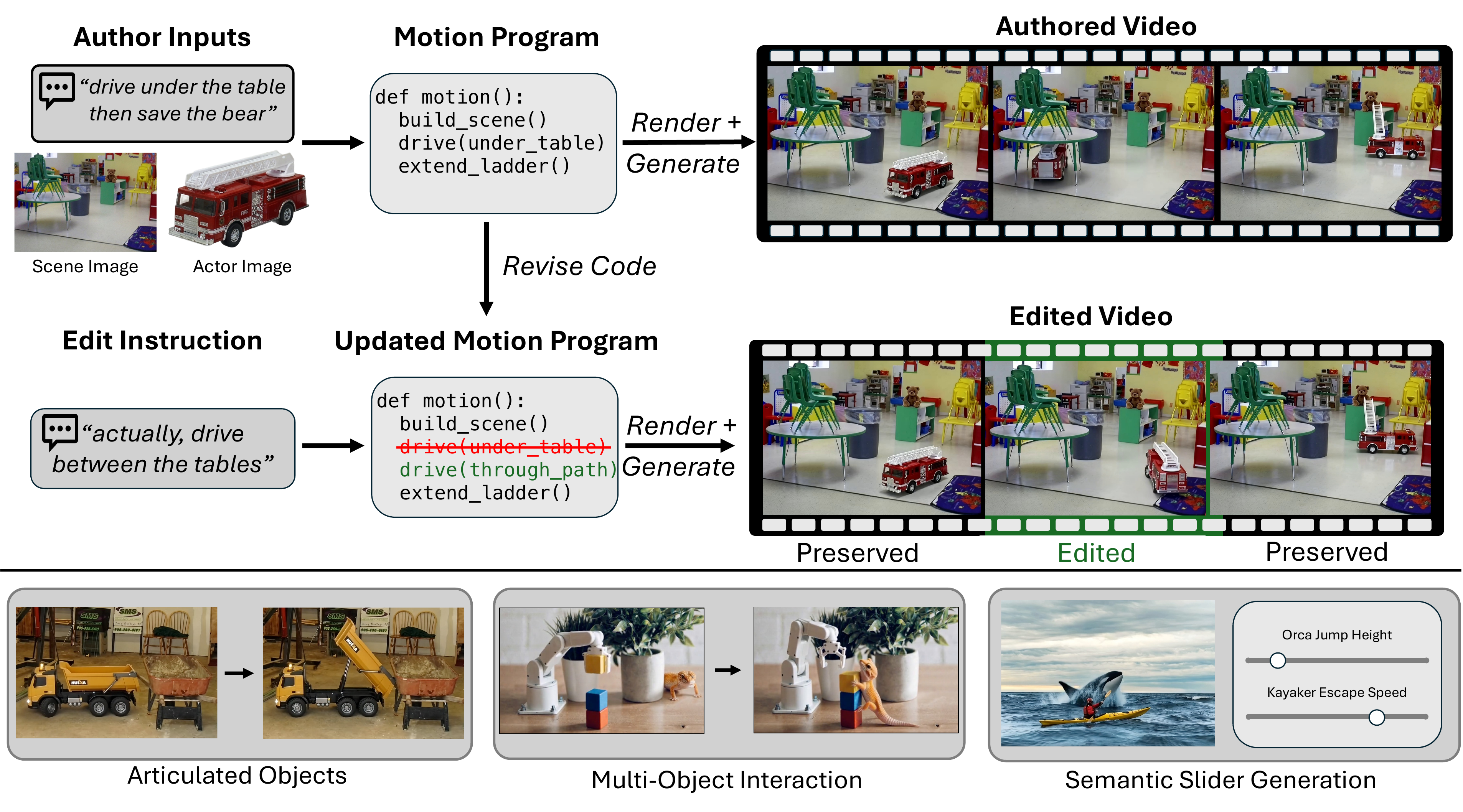}
    \captionof{figure}{\textbf{Editing a video by editing its motion program.}
    \textbf{Top:} From a scene image, an actor image, and a motion prompt, an LLM agent writes a motion program. The rendered program guides a video model that generates the video.
    \textbf{Middle:} Given an edit instruction, the agent revises only the affected code. The edited video changes the driving path and leaves the rest of the motion unchanged.
    \textbf{Bottom:} Further examples show an articulated object, a multi-object interaction, and semantic sliders for adjusting motion parameters directly.}
    \label{fig:teaser}
\end{strip}

\begin{abstract}
Recent video generation models can produce compelling motion from images and language, yet following precise sequences of articulated actions within a scene remains challenging. Existing motion controls such as 3D bounding boxes do not specify the relative motion of articulated parts, while direct video editing can alter motion and scene content that should remain unchanged or simply fail to perform the edit. We present a method that represents the scene and motion as an executable 3D program and retains it across edits. Given a scene photograph, an actor image, and a motion description, a vision tool-aided LLM agent constructs the scene and authors the actor's articulated motion. A video model synthesizes the final video from a render of the program and a scene reference. Subsequent instructions revise the same program before rendering the video again, enabling localized changes to the underlying motion. To help the agent write motions with appropriate contact and timing, we retrieve procedural motion code as in-context examples, which the agent adapts to the actor and scene. To evaluate our method, we present \datasetname, a new benchmark for scene-based motion generation and successive editing with diverse articulated subjects. In a user study, our method improves generation prompt following from 81.9\% to 91.5\% and edit success from 21.0\% to 78.1\% over direct video generation and editing, while better preserving unaffected video content. Compared with bounding-box control and neural motion authoring, our method achieves substantially higher geometric control adherence and motion naturalness, respectively. 
\ifshowextra
Fine-tuning an open-weight video model on synthetic motion-reference pairs further improves adherence to the authored motion.
\fi
\end{abstract}

\vspace{-20pt}

\section{Introduction}

Video content creators often seek to realize a specific sequence of actions within a scene and refine individual actions as their creative intent evolves. For example, consider a toy firetruck added to a photograph of a playroom, tasked with driving under a table and then extending its ladder to rescue a bear (Figure \ref{fig:teaser}). The fire truck must follow an ordered sequence of actions while maintaining appropriate interactions with scene objects. If the user subsequently requests driving between the tables instead, the video should reflect the requested change while preserving the remaining motion and scene content.

Current video models can produce compelling motion from images and language, but fine-grained control over articulated motion and scene interactions is not straightforward. Video editing models support appearance changes such as style transfer, yet changing a specific action while preserving unaffected motion and scene content is difficult. Prior motion controllability methods use controls (\eg, 3D bounding boxes) to specify motion. However, bounding boxes specify position and extent but do not describe the relative motion of an actor's parts or contact with scene surfaces. Learned motion priors provide more detailed articulation, but adapting and composing their motions to satisfy complex scene-dependent instructions remains challenging.

We propose generating a 3D program to represent both the scene and requested motion, and retaining that program as the state for subsequent edits. Such a representation provides explicit control over scene geometry, actor articulation, and motion timing, while allowing a language-model agent to compose and revise individual behaviors directly in code. A video model synthesizes realistic videos conditioned on a render of the program and an appearance reference. To make an edit, the agent revises the relevant motion code within the program, then generates a new video from the updated render. A shared appearance reference encourages visual consistency across successive generations. By explicitly representing scene geometry and articulated motion, our framework supports diverse articulated objects, multi-object interactions, and automatically generated semantic sliders for continuous motion control (Figure~\ref{fig:teaser}).

\begin{figure*}
    \includegraphics[width=\linewidth]{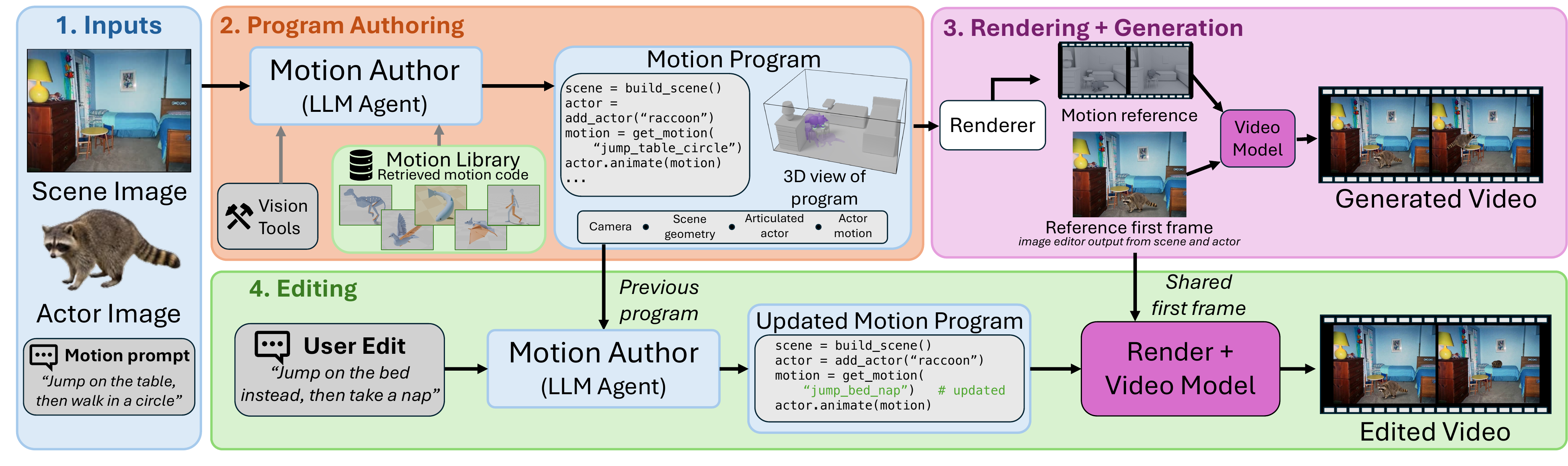}
   \caption{\textbf{Method overview.}
\textbf{(1) Inputs:} input scene, actor image, and motion prompt.
\textbf{(2) Program authoring:} an LLM agent writes a motion program encoding the camera, geometry, articulated actor, and precise motion. The agent measures the scene with vision tools (depth~\cite{piccinelli2025unidepthv2}, segmentation~\cite{ravi2025sam}) and receives motion code retrieved from a motion database as in-context examples.
\textbf{(3) Rendering + generation:} the program is rendered as a gray motion reference. A video model conditioned on this motion reference and a reference first frame outputs the generated video.
\textbf{(4) Editing:} given a user edit, the LLM agent revises the original program into an updated motion program, which is rendered and passed to the video model with the shared first frame to produce the edited video.}
    \label{fig:method}
    \vspace{-10pt}
\end{figure*}

The agent jointly constructs the scene and motion in an executable 3D program, using vision tools and render/photo overlays to check spatial relationships and revise its choices (Fig.~\ref{fig:method}). To provide reference motion structure, we retrieve procedural motion code, filtered by species and body plan. Unlike fixed motion trajectories, these code examples expose the underlying motion construction, allowing the agent to adapt contact sequences, motion phases, and continuous parameters to different actor proportions and scene geometries. On tasks where retrieval returns a reference, human raters prefer the resulting motion to that of the same agent without retrieval.

We introduce \datasetname, a benchmark for scene-based motion generation and successive editing with diverse articulated subjects. Using the same video model, our method improves generation prompt following from 81.9\% to 91.5\% over direct video generation, and edit success from 21.0\% to 78.1\% over direct video editing, while better preserving unaffected video content. Compared with bounding-box control, our articulated motion representations improve visible-mask IoU from 0.337 to 0.543. Human raters also prefer the naturalness of our motions over those produced by a neural motion authoring baseline in over 68\% of comparisons across subject categories. 
\ifshowextra
Fine-tuning an open-weight video model on synthetic motion-reference pairs further improves geometric control adherence. Our contributions are:
\fi
\begin{itemize}
    \item An agentic programming formulation for scene-based articulated motion generation and editing, retaining an executable motion program as persistent state.

    \item A vision-grounded authoring agent that retrieves and adapts procedural motion code to diverse subjects and scene interactions.

    \item \datasetname, a benchmark for scene-based motion generation and successive editing, and comprehensive evaluations demonstrating the advantages of our representation.
\end{itemize}

\section{Related work}
\lblsec{related}

\myparagraph{Video generation, editing, and motion control.} Image- and reference-conditioned video models~\citep{seedance2026seedance,minimax2026h3,team2025kling} generate highly realistic videos, but given a detailed, multi-step motion request, they often drop steps, misplace motion, or alter unrelated content. Instruction-based video editors~\citep{jiang_2025_vace} and motion-editing methods~\citep{mou2024revideo,tu_2024_motioneditor} edit pixels directly and can change content that should stay the same. Prior work therefore adds explicit controls to constrain generation: reference-object insertion~\citep{jin2025insertanywhere,tu2025videoanydoor}, box-based spatial blocking~\citep{bhat2026loosecontrolvideo}, cinematic box/camera control~\citep{wang2025cinemaster}, point-trajectory control~\citep{geng2025motionprompting,wang2024motionctrl}, 3D point-track editing~\citep{lee2026tracks}, part-level drag~\citep{li2025puppet,li2024dragapart}, and guidance from rendered 3D proxies~\citep{zhang2025i2v3d}. These controls make motion explicit, but often rely on low-level geometric specifications, such as boxes or trajectories. LLMs can plan coarse box layouts~\cite{lian2023lvd}, but boxes do not capture articulated motion. Point tracks do, but they involve hundreds of per-frame coordinates, and serializing such geometry as text quickly becomes impractical for LLMs~\cite{wang2024llamamesh}. Programs and structured scene representations offer a compact alternative. Recent methods have an LLM write a Blender program whose render guides a video generator~\cite{li2026videococo,lv2024gpt4motion}, but they start from text alone and target physically consistent dynamics. World Narrative Model~\cite{chen2026world} uses agents to build an editable 4D scene that guides a video model, but it animates skeletal characters with per-frame joint rotations from a learned motion model and does not evaluate successive text-driven edits. We instead reconstruct the scene and build an articulated actor from input photos, including objects without a skeleton such as a fire truck with an extending ladder (Fig.~\ref{fig:teaser}), write the actor's motion as code so that later edits revise it, and expose key parameters as semantic sliders for direct adjustment.

\myparagraph{Agents and executable 3D representations.} Tool-using agents interleave reasoning, execution, and feedback~\citep{yao2022react,yang2024swe,shinn2023reflexion}. LLM agents can also write executable code for 3D content -- Blender scenes refined with visual feedback~\cite{hu2024scenecraft}, dynamic and editable 4D scenes~\cite{liu2026simworlds}, physically simulated 4D worlds revisable through language~\cite{zhang2026gs}, and articulated objects~\citep{zhou2026articraft,le2025articulate,zhao2025real2code} and their animation~\cite{zou2026artimo}. Separately, single-image reconstruction methods recover static scene geometry~\cite{ardelean2025gen3dsr,huang2025midi,ma2026rest3d,meng2026scenegen,yin20263d}. Our agent instead writes a single program that captures the photographed scene, actor articulation, trajectory, and timing. 

\myparagraph{Procedural and learned motion.}Classical locomotion controllers generate motion from explicit gait structure, contact timing, and body kinematics~\citep{coros2011locomotion,girard1985computational,boulic1990global}. Other work covers simulated swimming~\citep{tan2011articulated} and measured flight kinematics~\citep{berg2010wing}. Learned methods instead generate joint motion from data. Recent models animate arbitrary skeletons from text~\cite{mou2026unimate} and can be paired with automatic rigging~\cite{zhang2025one}. For human and animal actors, we adapt the classical controllers into a library of motion code that our agent retrieves as in-context examples and tailors to an actor it builds without a predefined skeleton.

\section{Method}
\lblsec{method}

Given a scene photo, an actor image, and a motion prompt, we generate a video in which the actor performs the requested motion in the scene, and support subsequent edits while preserving unaffected motion and scene content. Directly editing videos can fail to produce the requested change or unintentionally alter unaffected motion and scene content. Our key idea is to use motion programs that encode scene, camera, actor, and motion as persistent state across generation and editing, allowing individual actions to be explicitly modified while retaining the rest of the program. We then synthesize realistic videos conditioned on rendered motion programs.
\subsection{Representing a Video via a Motion Program}

\myparagraph{Motion programs.}
We define a motion program $P$ as an executable program that encodes scene geometry, camera information, articulated actor geometry, and actor motion over time. This allows the actor's motion to be defined relative to scene geometry and modified directly in code.

\myparagraph{Motion program generation.}
We define a motion program generator $\mathcal{A}$ that
takes a scene image $I$, actor image $J$, and motion
prompt $p$ as input and outputs an initial motion
program $P_0$. We additionally condition the generator on a first frame $F$, obtained by inserting the actor into the scene using an image editing model, and provide vision tools $\mathcal{T}$ for grounding the program in the input images:
\begin{equation}
    P_0 = \mathcal{A}(I, J, F, p, \mathcal{T}).
    \lbleq{program}
\end{equation}
We describe our implementation of motion program generator $\mathcal{A}$ in Section~\ref{sec:authoring}.

\myparagraph{Video generation.}
A renderer $R$ executes the program to produce a video motion reference, which a video generation model $G_\theta$ receives along with first frame $F$ and a description $d_0$ of the requested motion derived from $p$:
\begin{equation}
    V_0 = G_\theta(R(P_0), F, d_0).
    \lbleq{generation}
\end{equation}
The rendered video provides explicit geometry and motion guidance, while the first frame provides a reference for the appearance of the actor and scene. This allows us to author geometry and motion using simple gray materials without explicitly modeling realistic appearance.

\subsection{Program Editing}

After generating $V_0$ from program $P_0$, we retain the program for subsequent edits. At step $k$, the motion program generator receives the previous program $P_{k-1}$, previous description $d_{k-1}$, edit instruction $e_k$, and initial inputs $I$, $J$, and $F$. The generator revises the requested behavior while preserving unaffected scene and motion code.

Given the description of the full revised motion $d_k$, we synthesize a new video from the updated render and shared first frame $F$:
\begin{equation}
\begin{aligned}
    P_k &= \mathcal{A}_{\text{edit}}(P_{k-1}, e_k), \\
    V_k &= G_\theta(R(P_k), F, d_k).
\end{aligned}
\lbleq{edit}
\end{equation}
Here, $\mathcal{A}_{\text{edit}}$ edits an existing motion program, with additional conditioning omitted for brevity. In our benchmark, $d_k$ is specified alongside the edit instruction.

The motion program generator can extend or replace the previous program $P_{k-1}$, and is instructed to make the smallest changes necessary to satisfy the edit. One strategy is to execute $P_{k-1}$ unchanged and modify only the relevant animation curves.

\myparagraph{Direct parameter editing.}
In addition to natural language edits, we expose semantic motion parameters, such as the amplitude of an articulated motion, through sliders. Users can modify these parameters and re-render the program without further language-model inference (see \refsec{supp-ui} for the interface).

\subsection{Motion Program Authoring}
\label{sec:authoring}

We implement the motion program generator $\mathcal{A}$ and editor $\mathcal{A}_{\text{edit}}$ as a language-model coding agent that jointly constructs camera, scene geometry, articulated actor, and actor motion in an executable Python program using Blender.

\myparagraph{Vision-grounded scene authoring.}
We provide vision tools $\mathcal{T}$ for obtaining metric depth and camera intrinsics \cite{piccinelli2025unidepthv2}, detecting objects \cite{liu2024grounding}, and obtaining segmentation masks \cite{kirillov2023segment}, and backprojecting pixels or segmented regions into 3D points. During authoring, the agent determines which scene elements to measure and how to construct geometry from these measurements. %

\myparagraph{Articulated actor and motion authoring.}
Given the actor image $J$, first frame $F$, and authored scene geometry, the agent constructs an articulated actor by defining meshes and parent-child relationships between parts, with pivots at the corresponding joints. This allows actor construction without a predefined skeleton or fixed mesh topology. The agent defines the global trajectory and relative transformations of articulated parts over time, typically dividing complex motions into temporal segments corresponding to the requested actions. As scene and motion are authored within the same program, the agent can use scene geometry to specify motion, e.g., using the height of a surface to determine the landing position for a jump.

\myparagraph{Program execution and refinement.}
The agent generates the motion program incrementally, proposing code blocks that extend the accepted program. We execute the resulting program, retaining the new code only if execution succeeds; otherwise, we return the error to the agent. The agent can also perform numerical calculations and inspect rendered frames, overlays, and contact sheets to revise the program. The full authoring details are \refsec{supp-impl}.

\subsection{Retrieval-Augmented Motion Code}

{\color{motionchange}
To help the agent author complex motion with appropriate
contact sequences, timing and joint articulation, we construct a library
$\mathcal{M}$ of 114 procedural motion code entries across
14 body plans, drawing from prior locomotion controllers
and biomechanics literature~\cite{coros2011locomotion, girard1985computational, boulic1990global, berg2010wing, tan2011articulated, ellington1984aerodynamics, bertram1999point, hu2009mechanics, robilliard2007gait}.} Given the actor and motion
prompt for humanoids and animals, we retrieve relevant code $L_0$ by matching body
plans and requested actions, and provide it as additional conditioning to the motion program generator conditions in Equation~(\ref{eq:program}).

Unlike fixed motion trajectories, procedural code provides
reusable motion structure that the agent can adapt to its
authored actor and scene. For subsequent edits, retrieval
uses the edit instruction and previous motion description.
We provide library and retrieval details in \refsec{supp-retrieval}.
\ifshowextra
\subsection{Fine-tuning for Enhanced Rendering}
\lblsec{finetuning}

Off-the-shelf video generation models can loosely follow
geometric motion references, but may not reproduce the
precise motion specified by the program. To improve motion
alignment, we fine-tune an open-weight instantiation of
$G_\theta$ to more faithfully follow these references.
We construct training examples from
PointOdyssey~\cite{zheng2023pointodyssey} by pairing each
target RGB clip with an aligned geometric guide $B$,
constructed from source depth, point tracks, and geometric
proxies, which plays the role of $R(P)$. The model is
conditioned on $B$, the target's first frame $F$, and
description $d$.

Following rectified flows, we sample a target video latent
$z$, Gaussian noise $\epsilon \sim \mathcal{N}(0,I)$, and
timestep $t$. Using these, we form our noisy latent $z_t$
and predict the velocity $v_t$:
\begin{equation}
\begin{aligned}
    z_t &= (1-t)\epsilon + tz, \\
    v_t &= v_\theta(z_t, t; B, F, d).
\end{aligned}
\end{equation}
The model predicts the velocity with target $z-\epsilon$.
We train with the standard rectified-flow objective:
\begin{equation}
    \mathcal{L}_{\text{RF}}(\theta)
    =
    \mathbb{E}\left[
        \left\|v_t-(z-\epsilon)\right\|_2^2
    \right].
\end{equation}
We optimize the model using LoRA~\cite{hu2021lora}. Full training details are provided in \refsec{supp-training}.
\fi

\newcommand{\newcontent}[1]{\textcolor{arxivchange}{#1}}
\section{Experiments}
\lblsec{experiments}

We use GPT-6-Astra~\cite{openai2026gpt6astra} as the coding agent and  Seedance \cite{seedance2026seedance} as the video generation model (unless noted otherwise). We evaluate our method for video generation, editing, and rendering from motion programs.

\subsection{Complex motion benchmark}
\lblsec{setup}

\myparagraph{\datasetname.}
We evaluate generation and editing on \datasetname, which contains tasks built on photographs from MIT Indoor Scenes~\citep{quattoni2009recognizing}. For each scene, we specify an articulated actor along with a multi-part generation prompt. Actors include animals, humanoids, robots, and vehicles. The generation prompts require the actor to contact, climb onto, pass behind, or move around objects in the scene, while editing prompts change parts of its motion, including the number of times certain motions occur, the timing of the motion, and the actor's articulation. Overall, our benchmark contains 42 generation tasks and 126 planned edits across 42 chains of three successive edits. For the generation prompt-following study, we evaluate 235 distinct prompt subparts.

\subsection{Baselines}
\lblsec{baselines}

\myparagraph{End-to-end generation and editing.}
We compare against end-to-end Seedance~\cite{seedance2026seedance} (E2E-SD), a frontier video model capable of both video generation and editing. For generation, Seedance receives the clean scene photograph, actor reference, and motion request, without an authored 3D plan. For editing, we initialize Seedance with a video generated by our method and subsequently provide its preceding edited video along with the new edit instruction.

\myparagraph{Bounding-box control.}
Since LooseControlVideo~\cite{bhat2026loosecontrolvideo} (LCV) requires users to manually author the inputs, we instead adapt its conditioning mechanism using oriented 3D bounding boxes for objects in the scene as an automated baseline. Given an input image, we locate and construct 3D bounding boxes for scene elements using GroundingDINO~\cite{liu2024grounding}, SAM 2~\cite{ravi2025sam}, and DepthAnythingV2~\cite{yang2024depth}. Next, we allocate one bounding box for the actor, and use an LLM to predict its position and orientation at a sequence of keyframes.

\myparagraph{Neural motion generation.}
To compare against neural motion generation methods, we use TRELLIS~\citep{xiang2025structured} to generate a mesh from the actor image and UniRig~\citep{zhang2025one} to rig it. An LLM agent queries UniMate~\citep{mou2026unimate} on the resulting rig for motions and assembles the resulting clips in a scene built by our agentic image-to-3D approach, similar to World Narrative Model~\citep{chen2026world}. The agent may connect, retime, and position the clips but must keep their joint curves. This baseline is referred to as Neural-Mot.

\subsection{Evaluation Metrics}

\myparagraph{Human evaluation.}
We evaluate on three dimensions:\\
(1) \textit{Prompt following.} For generation, we ask users to independently assess whether each subpart of the motion prompt is satisfied. For editing, we ask whether the requested edit is successfully applied. We report the fraction of affirmative responses.\\
(2) \textit{Motion quality.} We conduct head-to-head comparisons of videos generated by our method and baselines, asking users which video exhibits more natural motion. We additionally use these questions to evaluate the effect of our motion retrieval library.\\
(3) \textit{Edit quality and preservation.} We conduct head-to-head comparisons of edited videos, asking users which video better implements the requested edit and which better preserves the remainder of the input video.

We collect over 5,000 responses from over 100 unique participants through Prolific. Each question receives up to 3 ratings{\color{motionchange} \ unless stated otherwise}. We report uncertainty estimates and statistical significance using the procedures described in \refsec{supp-statistics}.

\myparagraph{Automated evaluation.}
(1) \textit{Control adherence.} Following LooseControlVideo~\citep{bhat2026loosecontrolvideo}, we measure Containment, the fraction of generated actor-mask pixels within the control region, and TrajErr, the distance between the generated actor and control centroids normalized by the image diagonal. We additionally report visible-mask IoU and rectangle IoU for different renderers, measuring overlap between the generated actor and its rendered control using their masks and bounding boxes, respectively.\\
(2) \textit{Edit preservation.} We measure PSNR and LPIPS~\citep{zhang2018unreasonable} outside the edited region relative to both the preceding video and the original video in the edit sequence. We additionally measure DINOv2~\citep{oquab2023dinov2} feature similarity between the generated actor and the actor reference image to evaluate actor identity. Formal metric definitions and uncertainty estimates are provided in \refsec{supp-metrics}.

\subsection{Generation and Editing Results}
\lblsec{user_study}

\begin{figure}
\includegraphics[]{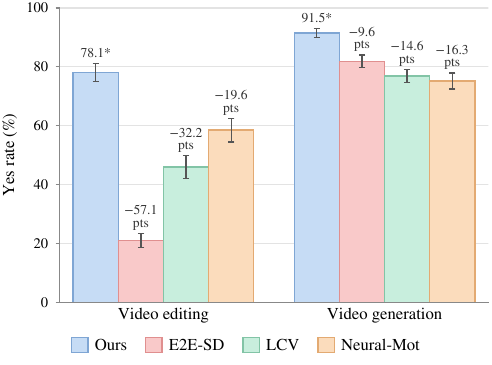}
\caption{
\textbf{Human prompt following evaluation on \datasetname.}
We conduct user studies comparing our method against
end-to-end Seedance (E2E-SD) LooseControlVideo (LCV), and a neural motion baseline (Neural-Mot) on prompt following.
All videos are rendered with Seedance. We report the percentage of Yes responses, with bootstrap standard errors. $^*$ indicates that our method is statistically significantly better than every baseline 
}
\vspace{-10pt}
\label{fig:T8_human}
\end{figure}

\myparagraph{Generation and editing prompt following.}
Our method achieves the highest prompt-following success for both generation and editing (Figure~\ref{fig:T8_human}). Users rate 91.5\% of generation subparts as followed, compared to 81.9\% for the highest baseline, E2E-SD. For editing, our method achieves a Yes rate of 78.1\%, compared to 58.5\% for the highest baseline, Neural-Mot. In this setting, all control-based methods substantially outperform direct Seedance editing, which achieves an edit success rate of 21.0\%. Our method significantly outperforms every baseline in both generation and editing prompt following, indicating that code-based motion control improves prompt following for multi-step motions and is particularly effective for subsequent edits.
\begin{table}[t]

\centering
\footnotesize
\setlength{\tabcolsep}{3pt}
\resizebox{.75\linewidth}{!}{%
\begin{tabular}{lcc}
\toprule
Metric & Reauthor & Ours \\
\midrule
First-frame IoU $\uparrow$
    & 0.479{\tiny$\pm$.029}
    & 0.469{\tiny$\pm$.030} \\
Motion IoU $\uparrow$
    & 0.339{\tiny$\pm$.017}
    & \textbf{0.845}$^{*}${\tiny$\pm$.014} \\
Trajectory deviation $\downarrow$
    & 0.345{\tiny$\pm$.032}
    & \textbf{0.093}$^{*}${\tiny$\pm$.018} \\
\midrule
Agent turns $\downarrow$
    & 15.4{\tiny$\pm$.4}
    & \textbf{8.9}$^{*}${\tiny$\pm$.3} \\
API cost (\$) $\downarrow$
    & 1.60{\tiny$\pm$.09}
    & \textbf{0.63}$^{*}${\tiny$\pm$.04} \\
\bottomrule
\end{tabular}
}
\caption{\textbf{Editing vs.\ reauthoring motion programs.}
We compare editing an existing motion program against
reauthoring the actor and motion from scratch across all examples and edit chains.
First-frame IoU measures alignment with the reference first
frame, while motion IoU and trajectory deviation measure
silhouette overlap and normalized centroid distance relative
to the previous motion reference.
We report means with bootstrap standard errors over chains, and $^*$ indicates a statistically significant difference.
}
\vspace{-15 pt}
\label{tab:S_rewrite_baseline}
\end{table}

\begin{table}[t]

\color{arxivchange}\captionsetup{font={color=arxivchange}}

\centering
\small
\setlength{\tabcolsep}{4pt}
\renewcommand{\arraystretch}{1.12}
\resizebox{.75\linewidth}{!}{%
\begin{tabular}{@{}lcc@{}}
& \multicolumn{2}{c}{Yes Rate $\uparrow$} \\
\cmidrule(lr){2-3}
Prompt Following Setting & E2E-SD + $F$ & Ours \\
\midrule
Editing
    & 17.3{\tiny$\pm$2.9}
    & \textbf{77.7}$^{*}${\tiny$\pm$3.1} \\
Generation
    & 86.1{\tiny$\pm$1.6}
    & \textbf{91.5}$^{*}${\tiny$\pm$1.4} \\
\bottomrule
\end{tabular}%
}
\caption{\textbf{Human prompt-following evaluation on \datasetname.}
We compare our method against an end-to-end Seedance baseline (E2E-SD) conditioned on the same composite first frame $F$ as our method. We report the percentage of Yes responses for editing and generation prompts, with bootstrap standard errors.
$^{*}$ indicates that our method is statistically significantly better than the baseline.}
\vspace{-10 pt}
\label{tab:supp_e2e_firstframe}
\end{table}

\myparagraph{Matched First-Frame Conditioning.}
To control for differences in first-frame conditioning,
we additionally evaluate E2E-SD using the same composite
first frame as our method. In this setting, our method maintains
statistically significantly higher generation prompt following and editing success, with a particularly large
advantage in editing (\textcolor{arxivchange}{+60.4} percentage points). \textcolor{arxivchange}{As shown in Table~\ref{tab:supp_e2e_firstframe}, our method achieves 91.5\% prompt-part satisfaction compared to 86.1\% for E2E-SD, and a higher edit-application Yes rate (77.7\% vs.\ 17.3\%). Further details are provided
in the supplement.}

\myparagraph{Editing vs.\ reauthoring.}
To evaluate the benefit of retaining motion programs across edits, we compare our method against reauthoring the actor and motion from scratch using the same scene geometry, camera, and first frame. As shown in Table~\ref{tab:S_rewrite_baseline}, editing the program better preserves the previous motion reference, achieving a Motion IoU of 0.845 compared to 0.339 for reauthoring, while reducing trajectory deviation from 0.345 to 0.093. Additionally, editing requires fewer agent turns and reduces the average authoring cost from $\$1.60$ to $\$0.63$. This indicates that retaining motion programs allows for more consistent and efficient motion editing.
\begin{table}[t]

\centering
\footnotesize
\setlength{\tabcolsep}{3pt}
\resizebox{.8\linewidth}{!}{%
\begin{tabular}{lccc}
\toprule

Question & E2E-SD & LCV & Neural-Mot \\
\midrule
Preserves prev. video better $\uparrow$
    & \textbf{58.4}$^{*}${\tiny$\pm$2.3}
    & \textbf{55.3}{\tiny$\pm$3.8}
    & \textbf{68.2}$^{*}${\tiny$\pm$3.5} \\
\bottomrule
\end{tabular}%
}
\caption{\textbf{Edit preservation.}
Head-to-head comparison of our method against baselines
on preserving video content unrelated to the requested
edit. We report the percentage of votes favoring our method, with bootstrap standard errors over edit steps. $\ast$ indicates statistically significant
wins over the corresponding baseline.}
\label{tab:edit_preservation}
\end{table}

\myparagraph{Preservation across successive edits.}
We run head-to-head comparisons of our method against baselines on how well the edited videos preserve the parts of the input video that should remain unchanged. As shown in Table~\ref{tab:edit_preservation}, our method is preferred for preservation over all three baselines, with statistically significant improvements over E2E-SD and Neural-Mot.

\begin{table}[t]

\centering
\footnotesize
\setlength{\tabcolsep}{3pt}
\resizebox{\linewidth}{!}{%
\begin{tabular}{lcccc}
\toprule
Metric & E2E-SD & LCV & Neural-Mot & Ours \\
\midrule
Root PSNR$_3$ $\uparrow$
    & 22.58{\tiny$\pm$.62}
    & 27.79{\tiny$\pm$1.42}
    & \underline{28.00}{\tiny$\pm$1.43}
    & \textbf{28.54}{\tiny$\pm$.98} \\
Root LPIPS$_3$ $\downarrow$
    & 0.222{\tiny$\pm$.015}
    & 0.164{\tiny$\pm$.029}
    & \underline{0.122}{\tiny$\pm$.019}
    & \textbf{0.105}{\tiny$\pm$.012} \\
Parent PSNR $\uparrow$
    & 28.01{\tiny$\pm$.62}
    & 27.43{\tiny$\pm$1.27}
    & \underline{28.68}{\tiny$\pm$1.17}
    & \textbf{30.05}{\tiny$\pm$1.08} \\
Parent LPIPS $\downarrow$
    & \underline{0.100}{\tiny$\pm$.010}
    & 0.151{\tiny$\pm$.025}
    & 0.117{\tiny$\pm$.015}
    & \textbf{0.089}{\tiny$\pm$.010} \\
DINO $\uparrow$
    & 0.661{\tiny$\pm$.024}
    & \textbf{0.694}{\tiny$\pm$.019}
    & 0.689{\tiny$\pm$.025}
    & \underline{0.692}{\tiny$\pm$.022} \\
\bottomrule
\end{tabular}
}
\caption{\textbf{Drift across edits analysis.} Our method versus end-to-end Seedance (E2E-SD), LooseControlVideo (LCV) and a neural motion baseline (Neural-Mot) for video editing. Root PSNR$_3$ and LPIPS$_3$ measure thrice-edited
video similarity to the initial generated video. Parent PSNR and
LPIPS measure similarity to the previous video. DINOv2 measures
average actor similarity to the actor reference.
}
\vspace{-15 pt}
\label{tab:T4}
\end{table}

We additionally measure preservation of the unchanged region over successive edits in Table~\ref{tab:T4}. After three edits, our method preserves the unchanged region of the original video at 28.54\,dB PSNR and 0.105 LPIPS, compared to 22.58\,dB and 0.222 for direct Seedance editing. Our method also achieves the highest mean PSNR and lowest mean LPIPS relative to the preceding video across available outputs. Our method retains the best preservation of both the original and the preceding video. These results show the effectiveness of our approach at preserving scene content across successive edits.
\begin{table}[t]

\centering
\small
\setlength{\tabcolsep}{2.5pt}
\renewcommand{\arraystretch}{1.1}

\newcommand{\winrate}[2]{%
    #1{\scriptsize$\pm$#2}%
}

\begin{tabular*}{\linewidth}{
    @{\extracolsep{\fill}}lcc@{}
}
\toprule
& \multicolumn{2}{c}{Motion naturalness $\uparrow$} \\
\cmidrule(lr){2-3}
Baseline & Humans \& animals & Other \\
\midrule

E2E-SD
    & \winrate{12.5}{4.8}
    & \winrate{25.0}{5.7} \\

LCV
    & \winrate{28.1}{5.8}
    & \winrate{\textbf{53.6}}{5.8} \\

Neural-Mot
    & \winrate{\textbf{78.9}$^{*}$}{5.3}
    & \winrate{\textbf{68.8}$^{*}$}{6.5} \\

\midrule
{\color{motionchange}w/o Retrieval$^{\dagger}$}
    & {\color{motionchange}\winrate{\textbf{59.9$^{*}$}}{3.9}}
    & -- \\
\bottomrule
\end{tabular*}

\caption{
\textbf{Human evaluation on \datasetname.}
We conduct user studies comparing our method against
end-to-end Seedance generation (E2E-SD), LooseControlVideo
(LCV), a neural motion baseline (Neural-Mot),
and our method without motion retrieval. H/A corresponds to humanoid/animal objects, while “Other” corresponds to other articulated objects. We report the percentage of votes favoring our method
with Wilson standard errors. $^*$ indicates a statistically significant preference for our method. {\color{motionchange}$^{\dagger}$Evaluated on an expanded task set to cover all motions from library (\refsec{supp-retrieval-study}).}
}
\label{tab:T8_human_head_to_head}
\vspace{-10pt}
\end{table}

\myparagraph{Motion quality.}
We run head-to-head comparisons of our method against baselines on motion quality, asking which has more natural motion (Table~\ref{tab:T8_human_head_to_head}). For humanoids and animals, our method underperforms E2E-SD and LCV, which give the video model greater freedom to use its learned motion priors. On other articulated objects, our method performs comparably to LCV, while outperforming Neural-Mot across subject categories.

Despite our higher instruction-subpart satisfaction, E2E-SD is preferred in pairwise comparisons for naturalness. This highlights the distinction between satisfying individual motion instructions and the overall quality of their execution. Matching the motion realism of frontier video models with code-based animation remains challenging.

\begin{figure*}
    \includegraphics[width=\linewidth]{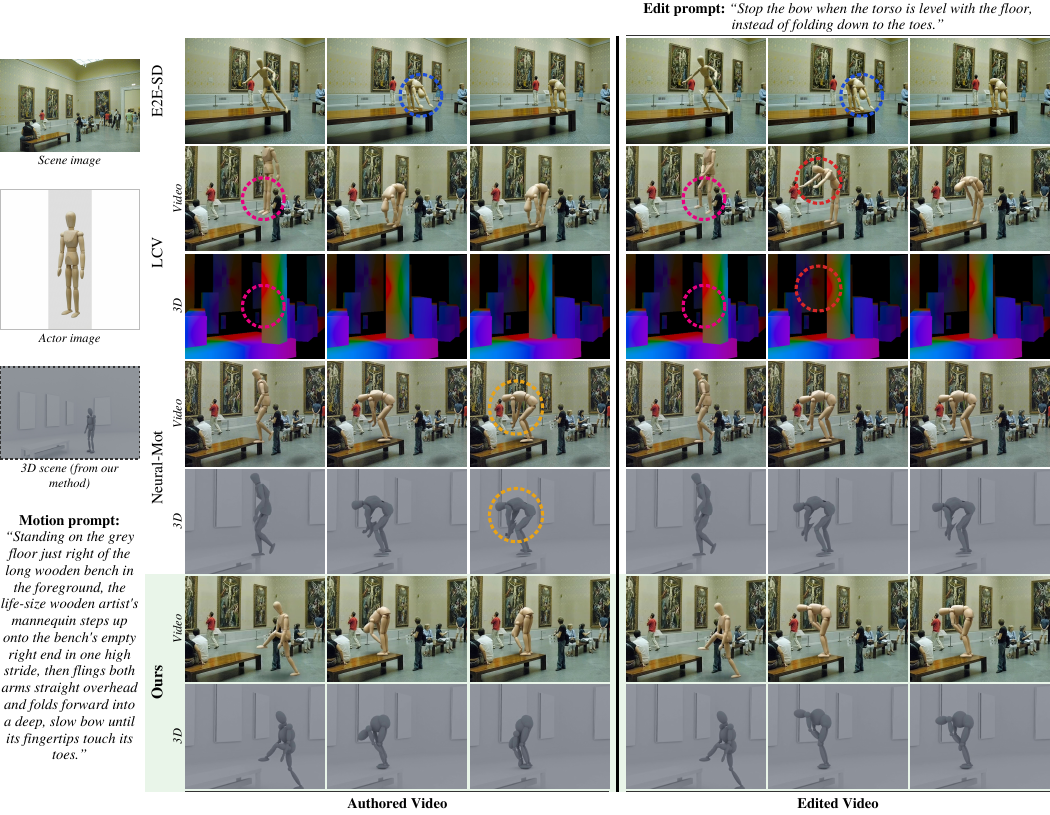}
    \caption{\textbf{Qualitative example of our method compared to baselines.} Note that only our method generates the requested motion, applies the edit, and preserves the rest.
Rows labeled \emph{3D} show the render that conditions the video model.
End-to-end Seedance (E2E-SD) repeats the deep bow and ignores the edit (blue).
LooseControlVideo (LCV) changes the step onto the bench, which the edit does not target (pink), and its actor leaves the bounding box (red).
The neural motion baseline (Neural-Mot) does not complete the initial bow (yellow).}
    \label{fig:qual_results}
\end{figure*}

\subsection{Analysis of Motion Programs}

\myparagraph{Articulated geometry.}
To evaluate the effect of the geometric representation, we retain the authored motion plans and replace the actor and scene objects with tight bounding boxes before rendering. We evaluate both representations against the original articulated actor's visible silhouette. As shown in Table~\ref{tab:T3a}, articulated geometry improves visible-mask IoU from 0.337 to 0.543 with Seedance and from 0.329 to 0.472 with H3. This illustrates the advantage of providing fine-grained geometry as a control signal.

\begin{table}[t]
\centering
\small
\setlength{\tabcolsep}{4pt}
\renewcommand{\arraystretch}{1.1}

\newcommand{\geomscore}[2]{%
    #1{\scriptsize$\pm$#2}%
}

\begin{tabular*}{\linewidth}{
    @{\extracolsep{\fill}}lcc@{}
}
\toprule
Method & Visible-mask IoU $\uparrow$ & Visible-rect. IoU $\uparrow$ \\
\midrule
Tight boxes SD & \geomscore{0.341}{.031} & \geomscore{0.464}{.037} \\
Tight boxes H3 & \geomscore{0.338}{.026} & \geomscore{0.442}{.034} \\
SD             & \geomscore{0.500}{.033} & \geomscore{\textbf{0.596}}{.040} \\
H3             & \geomscore{0.451}{.034} & \geomscore{0.535}{.042} \\
\ifshowextra
H3-ft (Ours)   & \geomscore{\textbf{0.509}}{.038} & \geomscore{0.586}{.046} \\
\fi
\bottomrule
\end{tabular*}

\caption{
\textbf{Geometry and video model ablation.}
Evaluation of our authored plans on the 30 MIT indoor scenes of \datasetname~using different geometries and video models: Seedance (SD\cite{seedance2026seedance}) and H3\cite{minimax2026h3}. ``Tight boxes'' refers to replacing our object geometry with tight bounding boxes before scene rendering. H3-ft is H3 with a LoRA fine-tuned for 1000 steps on our training set, captioned with an open-source vision-language model. All rows of a scene use the same authored plan, and the three H3 rows also share the same first frame, text prompt and seed. Visible-mask IoU uses the true object silhouette, while Visible-rect. IoU calculates IoU on tight bounding boxes. $\pm$ is the bootstrap standard error over the 30 scenes.
}
\vspace{-10 pt}
\label{tab:T3a}
\end{table}

Our method also achieves containment of 0.657, compared to 0.485 for LCV, and lower trajectory error (Table~\ref{tab:T1}).

\myparagraph{Neural motion generation.}
Our method performs similarly to Neural-Mot on automatic control-adherence metrics, as both use an articulated object as a control signal. However, our method achieves higher human-rated prompt following and motion quality. Additionally, neural motion generation completes only 35 of 42 videos, as some UniRig skeletons are rejected by UniMate. Our method completes all 42 videos, illustrating the flexibility of authoring articulated objects and their motions directly in code without requiring a predefined skeleton.

\myparagraph{Motion retrieval ablation.}
{\color{motionchange}
We compare our method with and without motion code retrieval on 47 tasks with humanoid or animal actors. These are made up of all humanoid or animal actors from the original benchmark, as well as 29 extra tasks on in-the-wild photographs, including many animals outside the library (\Cref{tab:T8_human_head_to_head}). We evaluate with 12 raters per example, and provide full results in \refsec{supp-retrieval-study}. Human raters prefer the retrieval-augmented method in 59.9\% of comparisons, a statistically significant preference.
}

\myparagraph{Static scene authoring evaluation.}
We additionally evaluate the image-to-3D capabilities of our agent on 30 indoor views with ground-truth geometry. Our method achieves an F-score of 86.6, compared to 80.0 for REST3D~\cite{ma2026rest3d} and 78.8 for zero-shot GPT-6 Astra \textcolor{arxivchange}{(Table~\ref{tab:gt3d})}. The full reconstruction evaluation and ablations are provided in \refsec{supp-gt3d}.

\begin{table}[t]
\color{arxivchange}\captionsetup{font={color=arxivchange}}%
\centering
\footnotesize
\setlength{\tabcolsep}{2.5pt}
\resizebox{\linewidth}{!}{%
\begin{tabular}{l cccc c}
\toprule
& \multicolumn{4}{c}{GT, aligned (30 views)} & GT, metric \\
\cmidrule(lr){2-5}
Method
    & CD $\downarrow$
    & F $\uparrow$
    & F-obj $\uparrow$
    & IoU $\uparrow$
    & F@10cm $\uparrow$ \\
\midrule
MIDI~\citep{huang2025midi}
    & 5.09 & 65.0 & 25.4 & 0.103 & -- \\
SceneGen~\citep{meng2026scenegen}
    & 3.49 & 69.9 & 31.8 & 0.122 & -- \\
Gen3DSR~\citep{ardelean2025gen3dsr}
    & 3.55 & 76.3 & 27.7 & 0.157 & 42.0 \\
3D-Fixer~\citep{yin20263d}
    & 7.39 & 54.8 & 7.2 & 0.028 & 12.6 \\
REST3D$^{\dagger}$~\citep{ma2026rest3d}
    & 3.14 & 80.0 & 48.2 & 0.233 & 39.1 \\
GPT-6 Zero Shot~\citep{openai2026gpt6astra}
    & 2.31 & 78.8 & 48.9 & 0.223 & 31.4 \\
Ours
    & \textbf{1.74}
    & \textbf{86.6}
    & \textbf{56.0}
    & \textbf{0.346}
    & \textbf{56.2} \\
\bottomrule
\end{tabular}
}
\caption{\textbf{Single-image 3D scene reconstruction.}
We evaluate on MetaScenes-Hard~\citep{yu2025metascenes},
Replica~\citep{straub2019replica}, and
ScanNet++~\citep{yeshwanth2023scannet++}.
\emph{GT, aligned} uses one similarity transform per scene;
\emph{GT, metric} evaluates predictions in each method's camera frame
with one fitted scale.
Zero-shot GPT-6 Astra~\citep{openai2026gpt6astra} is competitive with
prior methods, while our tool-using system achieves the best result on
every metric.
$^{\dagger}$GPT-6-Astra-based REST3D without its physics-simulation stage.}
\label{tab:gt3d}
\end{table}

\vspace{-5 pt}
\begin{table}[t]
\centering
\footnotesize
\setlength{\tabcolsep}{2.5pt}
\renewcommand{\arraystretch}{0.9}
\resizebox{.8\linewidth}{!}{%
\begin{tabular}{lccccc}
\toprule
Method & \# Videos & Containment $\uparrow$ & TrajErr $\downarrow$\\
\midrule
LCV
    & 42/42
    & 0.485{\tiny$\pm$.043}
    & 0.077{\tiny$\pm$.010} \\
Neural-Mot
    & 35/42
    & \textbf{0.658}{\tiny$\pm$.037}
    & \underline{0.019}{\tiny$\pm$.003} \\
Ours
    & 42/42
    & \underline{0.657}{\tiny$\pm$.030}
    & \textbf{0.018}{\tiny$\pm$.003} \\
\bottomrule
\end{tabular}
}
\caption{Our method versus LooseControlVideo (LCV) and a neural motion baseline (Neural-Mot) on containment and trajectory error for rendered videos. All videos are rendered with Seedance. $\pm$ is the bootstrap standard error over examples. Note that the values for Neural-Mot are aggregated for 35/42 videos due to errors by the algorithm.
}
\label{tab:T1}
\vspace{-20pt}
\end{table}

\ifshowextra
\subsection{Video Model Rendering}
\lblsec{finetune}

\myparagraph{Fine-tuning data.}
We fine-tune H3 Ref2VA on 2,000 PointOdyssey-derived pairs~\citep{zheng2023pointodyssey}, using a rank-16 LoRA~\citep{hu2021lora} for 1,000 steps. Full details are in \refsec{training_data_supp}.

\myparagraph{Renderers.}
We compare Seedance~\cite{seedance2026seedance}, frozen H3~\cite{minimax2026h3}, and our fine-tuned H3 on visible-mask and -rectangle IoU between the control input and segmented actor output (Tab.~\ref{tab:T3a}). Fine-tuning increases visible-mask IoU from 0.451 to 0.509 relative to base H3. Our fine-tuned model achieves comparable control adherence to Seedance, illustrating that open-weight video models can be finetuned to follow motion programs comparably to closed source .
\fi

\subsection{Qualitative Results}

We show qualitative comparisons in Figure~\ref{fig:qual_results}. E2E-SD fails to perform the edit of making the mannequin bow only halfway, instead retaining the deep bow of the initial video. LCV uses bounding boxes to represent the actor, which do not explicitly communicate the articulation of bending down. Consequently, the actor extends outside its bounding box during the bow. Further, the jumping motion onto the bench changes between the original and edited videos despite not being targeted by the edit. In fact, both are wrong as the prompt mentions ``stepping up'' onto the bench, but the bounding box control signal cannot communicate this. Neural-Mot fails to produce the full bow in the initial video. Our method successfully generates the initial motion, performs the requested edit, and preserves the preceding motion while following the motion reference.

\section{\textcolor{arxivchange}{Limitations}}
\label{sec:limitations}
{\color{arxivchange}Our method relies on an agent to construct scene geometry and articulated motion from a single photograph. Errors in depth, segmentation, and geometric reasoning can lead to incorrect scene dimensions or actor placement. Our programs are kinematic descriptions, and execution success does not guarantee physical validity, contact consistency, or the absence of interpenetration. Direct video generation produces more natural motion in our human evaluation, indicating that the learned motion prior of the video model remains valuable. The video model may also modify appearance in regions that the motion program leaves unchanged. In addition, generating and rendering motion programs incurs language-model and rendering costs before video generation.}

\section{Conclusion}
We presented a method for generating and editing articulated motion in video using executable motion programs. By retaining and revising these programs, our method enables precise motion control across successive edits. Experiments demonstrate improved instruction following, edit success, and motion preservation. However, our approach can sacrifice motion naturalness for controllability compared to end-to-end frontier video models, and extremely complex objects or scenes may be limited by an agent's ability to author them in 3D.

\section{Acknowledgements}
We would like to thank Aditya Chetan, Ava Pun, Ruihan Gao, Sheng-Yu Wang, Gaurav Parmar, and Nupur Kumari for their insightful feedback and input that contributed to the finished work. Maxwell Jones is supported by the Rales Fellowship. This project is partly supported by the Packard Fellowship.

\FloatBarrier
{
    \small
    \bibliographystyle{ieeenat_fullname}
    \bibliography{main}
}

\providecommand{\newcontent}[1]{#1}
\clearpage
\onecolumn
\appendix
\begin{center}
{\Large\bfseries Supplementary Material}
\end{center}

\section{Motion program implementation}
\label{sec:supp-impl}
\label{sec:supp-agent}

We describe the implementation of our motion program generator $\mathcal{A}$ and editing agent $\mathcal{A}_{\mathrm{edit}}$. Both use GPT-6-Astra~\cite{openai2026gpt6astra} through the OpenAI Responses API. The agent authors a Python program using the Blender Python API, encoding the camera, scene geometry, articulated actor, and motion. A headless Blender worker executes the program and renders the motion reference used by the video model. We use the same authoring pipeline for all actor categories, without a fixed skeleton or motion parameterization.

\subsection{Input preparation}

Given a scene photograph $I$ and an actor description, we generate a canonical actor reference $J$ and insert the actor into the photograph using Gemini 3.1 Flash Image~\cite{googledeepmind2026gemini31pro}. The resulting composite image $F$ specifies the initial appearance, pose, size, and position of the actor in the scene. We resize the scene photograph and composite to a maximum long side of 1,024 pixels, and the actor reference to a maximum long side of 768 pixels when passing it to the agent. We precompute metric depth and camera intrinsics for the scene photograph using UniDepthV2~\cite{piccinelli2025unidepthv2}; depth estimation for the composite first frame is conditioned on the photograph's intrinsics.

The agent receives the three images, the motion prompt, the actor name and articulated-part description, the estimated camera intrinsics and depth percentiles, and the target frame count and resolution. We append retrieved motion code and its contact sheets when applicable (\refsec{supp-retrieval}). We instruct the agent to construct the scene from visual measurements, match the first-frame pose of the actor, and animate the requested actions in order. The target duration is fixed for each task.

\subsection{Vision tools and scene authoring}

The agent has access to the vision tools in Table~\ref{tab:supp-vision}. These tools operate on either the scene photograph or the composite first frame. The agent can use the tools in a separate Python process for numerical measurements or directly in the Blender program. We cache the resulting tool outputs so that reexecuting the program does not require repeating inference. We do not provide the agent with precomputed object geometry, 3D bounding boxes, or a floor plane.

\begin{table}[h]
\centering\small
\begin{tabular}{@{}p{.23\linewidth}p{.26\linewidth}p{.44\linewidth}@{}}
\toprule
Tool & Backend & Output \\
\midrule
\texttt{K()}, \texttt{depth()} & UniDepthV2 ViT-L~\cite{piccinelli2025unidepthv2} & Camera intrinsics and metric optical-axis depth \\
\texttt{detect()} & GroundingDINO-base~\cite{liu2024grounding} & Boxes, labels, and confidence scores for a text query \\
\texttt{segment()} & SAM ViT-B~\cite{kirillov2023segment} & Binary mask conditioned on a box or points \\
\texttt{backproject()} & Depth and intrinsics & 3D points, median centroid, robust bounds and extents \\
\texttt{unproject()} & Depth and intrinsics & 3D position of a selected pixel \\
\texttt{overlay()}, \texttt{mask\_vis()} & Image operations & Image overlays and mask visualizations \\
\bottomrule
\end{tabular}
\caption{Vision and geometry tools provided to the coding agent. Detection uses box and text thresholds of 0.30 and 0.25, respectively. Backprojection returns up to 20,000 points and the 2nd and 98th percentiles along each coordinate axis.}
\label{tab:supp-vision}
\end{table}

Given a pixel $(u,v)$, its depth $D(u,v)$ and intrinsics $K$, the backprojection tool returns the point
\begin{equation}
    x_{\mathrm{cam}} = D(u,v)K^{-1}[u,v,1]^\top.
\end{equation}
The point is represented in the OpenCV camera coordinate system. The agent converts coordinates into the Blender world frame when constructing the scene. A typical approach is to segment the floor, fit a plane to its backprojected points, and use the estimated plane normal and distance to establish the camera orientation and height. The agent can similarly estimate the height and extent of surfaces and occluders from the corresponding object masks. These measurements are used to build the parts of the scene relevant to the requested motion.

\subsection{Articulated actor and motion}

The agent constructs an actor from meshes corresponding to its articulated parts. It uses parent-child relationships and joint pivots to define their relative transformations, and authors trajectories and keyframes for the requested motion. The initial pose is determined using $F$; the canonical actor image $J$ provides additional information about proportions and appendages. As the scene and actor are authored together, the agent can use scene measurements when defining the motion, such as setting the landing height of a jump to the height of a table.

The agent is instructed to author smooth trajectories, maintain contact where appropriate, and avoid interpenetration. For locomotion, the instructions encourage continuous paths, appropriate speed profiles, and coordinated articulation. The agent can implement numerical checks for contact, reach, and clearance in its program and inspect the resulting renders.

\subsection{Program execution and render feedback}

The agent authors the program incrementally. At each step it can append a code block, execute a separate numerical calculation, or inspect a render of the current program. When a block is submitted, the worker resets the Blender scene, executes the complete program including the proposed block, and accepts the block only if execution succeeds. Otherwise, the previous program is retained and the error is returned to the agent. In edit mode the agent can also replace the complete program, subject to the same execution check. The final accepted code is an executable record of the scene and motion.

The worker fixes the frame range and render resolution and reapplies its lighting and material settings. We use headless Blender 4.2 with Cycles, 12 samples and denoising. The actor meshes use a dark gray material and scene meshes use a lighter gray material. The worker uses a 960-pixel render width, preserving the aspect ratio of the input, and outputs the motion reference at 24 fps. We use an H.264 video with CRF 18. The agent can inspect individual rendered frames together with a 50\% overlay on $F$, and a nine-frame contact sheet sampled uniformly over the clip. Frame overlays are useful for checking alignment of the authored scene and first-frame pose; contact sheets are useful for inspecting the progression of the motion.

\begin{table}[h]
\centering\small
\begin{tabular}{@{}p{.28\linewidth}p{.65\linewidth}@{}}
\toprule
Agent action & Behavior \\
\midrule
\texttt{run\_python} & Execute scratch Python code for measurements or numerical calculations; return stdout and errors. \\
\texttt{run\_blender\_code} & Append a block and rebuild the full program; accept only on successful execution. \\
\texttt{replace\_program} & Replace the full program in edit mode; restore the accepted program on failure. \\
\texttt{render\_frame} & Render a specified frame and return an overlay on the composite first frame. \\
\texttt{render\_animation} & Render the complete clip and return a nine-frame contact sheet. \\
\texttt{view\_image} & Inspect an image produced during the current session. \\
\texttt{finish} & End the agent session. \\
\bottomrule
\end{tabular}
\caption{Actions available to the motion program authoring agent. A run without a successfully rendered animation is treated as a failure.}
\label{tab:supp-agent-tools}
\end{table}

The agent is responsible for checking the motion using numerical measurements and visual feedback. In the evaluated sessions, the last accepted program is the one rendered for the video model.

\subsection{Program editing}
\label{sec:supp-editing}

For edit $k$, we provide the agent with the full previous program $P_{k-1}$, the previous cumulative motion description $d_{k-1}$, the edit instruction $e_k$, the three original input images, the previous program's first-frame render and contact sheet, and retrieved code when applicable. We load and execute the previous program before the agent begins editing. The agent is instructed to change only the requested behavior while retaining the camera, static scene, actor, and the unaffected phases, paths and contacts of the motion. When the requested clip length changes, the agent is instructed to retime the motion to the new frame count.

The agent may append code to modify existing objects or animation curves, or replace the program with a revised version. 

For video generation, we render the updated program and condition the video model on this motion reference, the shared first frame $F$, and the full cumulative motion description $d_k$. The video model does not receive the previous generated RGB video.

\subsection{Agent configuration and cost}
\label{sec:supp-hyperparameters}

Table~\ref{tab:supp-master} summarizes the authoring configuration. We use the same model and reasoning effort in generation and editing, with separate limits on the number of model turns, wall time and API cost. The full text conversation is provided on each turn. We retain the images in the initial message and in the ten most recent image-bearing follow-ups; older follow-up images are replaced by text placeholders. No evaluated authoring or editing session reaches its budget cap.

\begin{table}[h]
\centering\small
\begin{tabular}{@{}p{.42\linewidth}p{.51\linewidth}@{}}
\toprule
Setting & Value \\
\midrule
Model & GPT-6-Astra; medium reasoning effort \\
Maximum output tokens & 16,000 per model response \\
Temperature / seed & Not specified \\
Generation budget & 80 turns, 7,200 s, \$20 \\
Edit budget & 40 turns, 3,600 s, \$10 \\
Program build / scratch Python & 300 s / 600 s timeout \\
Still / animation render & 1,200 s / $\max(900,30N)$ s timeout \\
Render backend & Blender 4.2, Cycles, 12 samples, denoising \\
Motion reference & 960-pixel width, 24 fps, H.264 (CRF 18) \\
\ifshowextra
Training video model & MiniMax-H3 Ref2VA; rank-16 LoRA, 1,000 steps \\
\fi
\bottomrule
\end{tabular}
\caption{Key implementation settings. $N$ is the number of frames in the target clip.
\ifshowextra
Training and inference settings are detailed in \refsec{supp-training}.
\fi
}
\label{tab:supp-master}
\end{table}

For the 42 generation sessions, the median number of turns is 19, the median authoring cost is \$1.73, and the median wall time is 21.8 minutes. For the 119 completed editing sessions, the corresponding values are 8 turns, \$0.54, and 12.9 minutes. We report billed API costs when available; otherwise, we estimate cost using rates of \$1.58 per million input tokens and \$75.2 per million output tokens, fitted to billed calls. Wall time includes model calls and motion-reference rendering and depends on hardware load and API latency. These costs exclude the subsequent video model call.

\section{Interactive editor}
\lblsec{supp-ui}

\begin{figure*}[t]
\centering
\begin{minipage}[t]{0.325\linewidth}\centering
  \includegraphics[width=\linewidth]{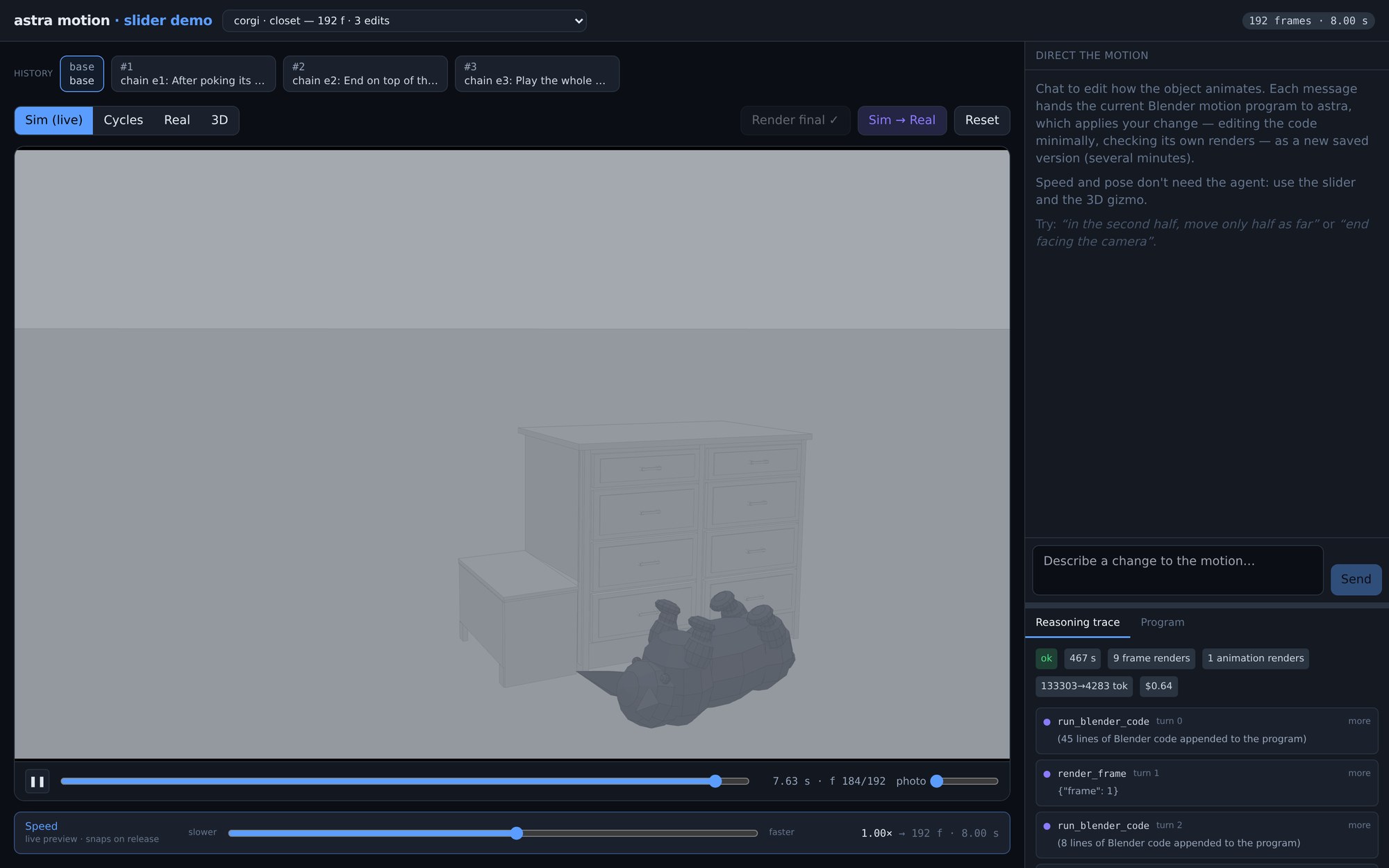}\\[1pt]
  {\footnotesize (a) Chat editing, version history and live preview}
\end{minipage}\hfill
\begin{minipage}[t]{0.325\linewidth}\centering
  \includegraphics[width=\linewidth]{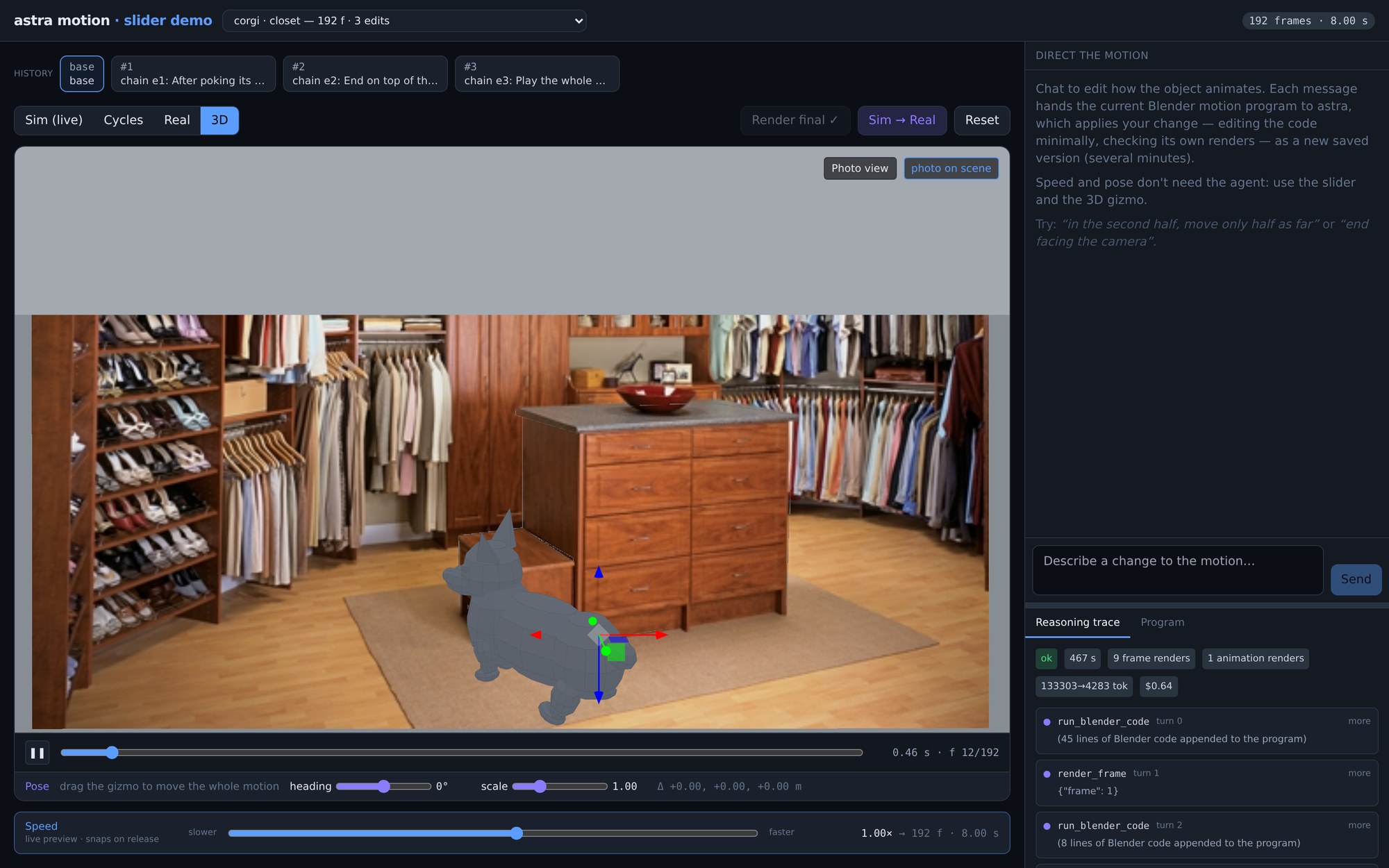}\\[1pt]
  {\footnotesize (b) 3D view with the pose gizmo over the photograph}
\end{minipage}\hfill
\begin{minipage}[t]{0.325\linewidth}\centering
  \includegraphics[width=\linewidth]{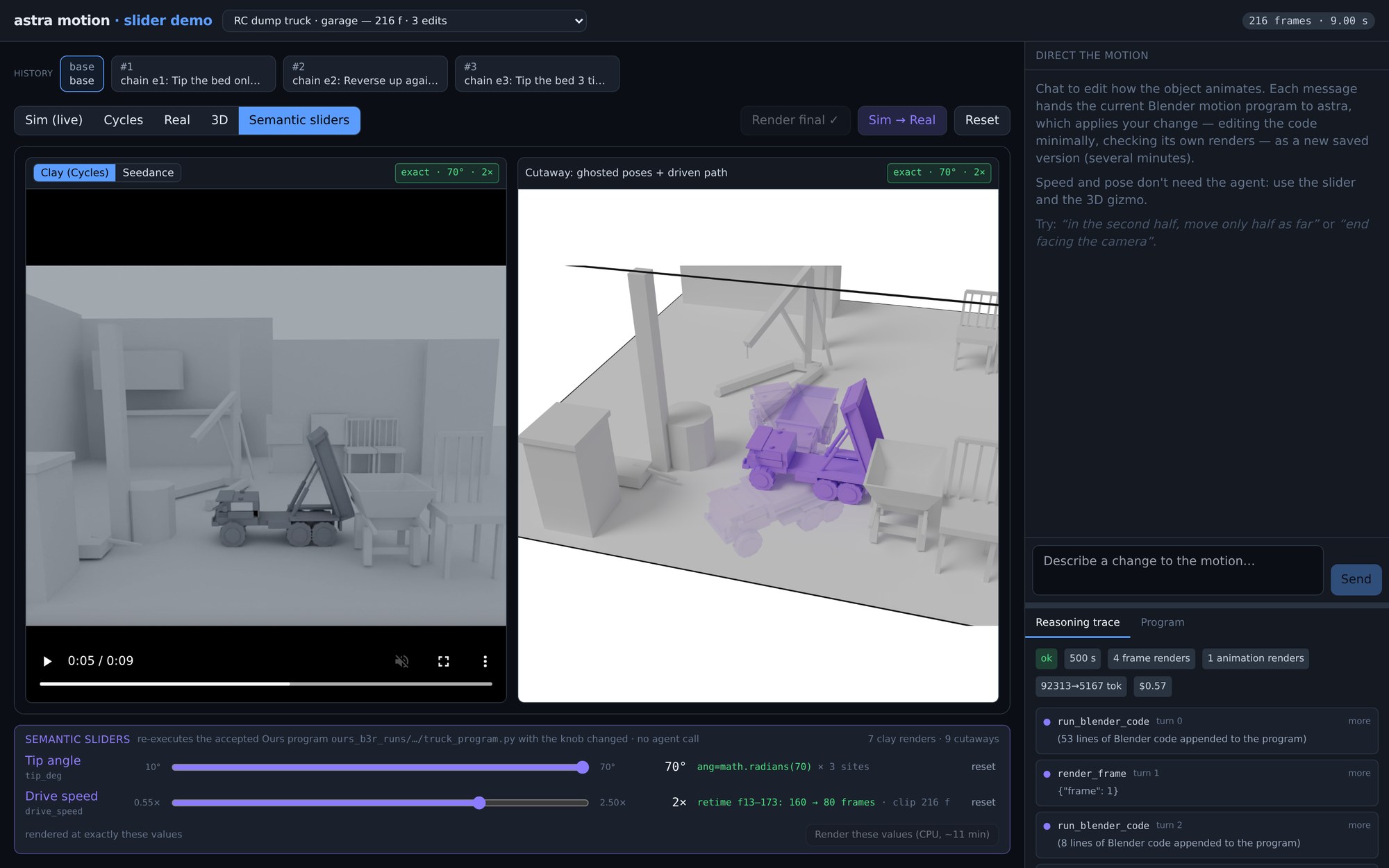}\\[1pt]
  {\footnotesize (c) Semantic sliders (tip angle, drive speed)}
\end{minipage}\\[6pt]
\begin{minipage}[t]{0.8\linewidth}\centering
  \includegraphics[width=\linewidth]{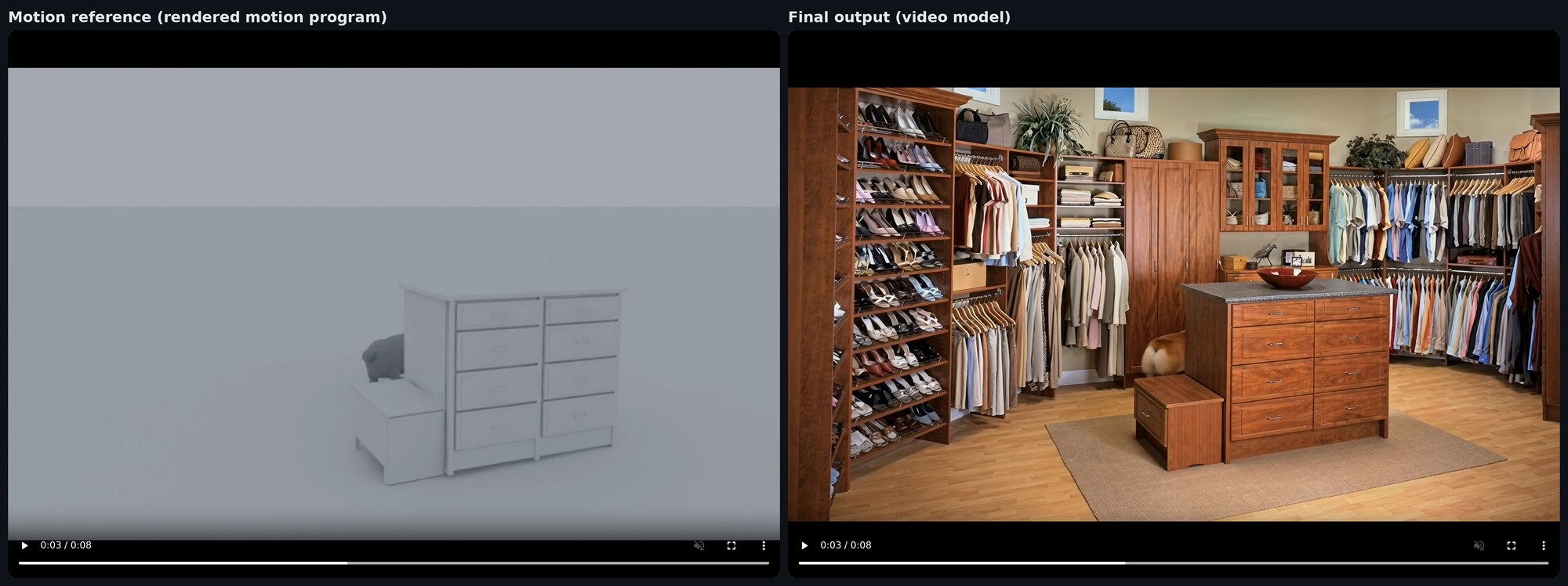}\\[1pt]
  {\footnotesize (d) Motion reference rendered from the program (left) and the generated video (right) at the same time step}
\end{minipage}
\caption{\textbf{Interactive editor.}
(a)~The user edits the motion through chat; every edit is a saved version of the motion program.
(b)~The actor's whole motion can be moved, turned or scaled directly in 3D without a language-model call.
(c)~Semantic sliders change named parameters of the motion program (here a 70$^\circ$ tip angle at $2\times$ drive speed); the program is re-executed and re-rendered without a language-model call.
(d)~The \emph{Cycles} and \emph{Real} views at the same time step.}
\label{fig:supp_ui}
\end{figure*}

We built an interactive editor around the motion program (Figure~\ref{fig:supp_ui}).
The user directs the motion in a chat panel: each message hands the current program to the coding agent, which edits it as in Section 3, and the result is saved as a new version in a history strip from which any earlier version can be revisited or branched.
View tabs show a live in-browser preview of the program (\emph{Sim}), the rendered motion reference (\emph{Cycles}), the generated video (\emph{Real}), and a 3D view of the authored scene and actor over the photograph, all with a shared time scrubber.

A speed slider retimes the program and re-bakes the preview in about a second.
In the 3D view, a gizmo with heading and scale controls moves the actor's entire motion, saved as a new version.
Semantic sliders expose named motion parameters of the program, for example the tip angle of the dump truck's bed and its drive speed: the chosen value is substituted into the program, which is re-executed and re-rendered in Blender; at the authored value the re-render reproduces the original motion reference exactly.
\emph{Sim$\rightarrow$Real} then runs the video model on the current motion reference, and outputs whose program has changed since they were rendered are marked as stale.

\subsection{Representative agent instructions}

The authoring system prompt asks the agent to work as a technical 3D artist and character animator in a headless Blender process. It specifies that the agent must determine which measurements are necessary: ``Nothing else is given: no reconstructed meshes, no 3D boxes, no ground plane -- deciding what to measure, and how to turn the measurements into geometry, is your job.'' The agent is instructed to construct the camera and scene, match the inserted first frame, and animate the actor over the fixed frame range. After rendering the animation, it receives the contact sheet with instructions to check the ordered motion and correct the most important remaining issue.

The editing prompt overrides the initial authoring workflow. Its preservation instructions include: ``The camera, the scene geometry and the dummy are DONE: do not rebuild, re-measure, move or rescale them'' and ``Change ONLY what the edit asks. Keep the same frame-1 pose/spot/facing/size and every phase, path, contact and timing the edit does not touch.'' The first message supplies the accepted program in full, the previous motion description, and the new instruction prefaced by ``apply exactly this, change nothing else.'' The agent receives the parent contact sheet for visual comparison.

\subsection{Representative authoring and editing examples}

\paragraph{Authoring a toy fire truck.} The task requires the fire truck to drive to a table, extend its ladder, retract it, drive behind a trash can, and reappear before extending its ladder over a shelf. The agent first segments the floor and uses a robust plane fit to estimate the camera height (1.629 m). It backprojects points corresponding to the table, trash can and shelf, and constructs scene geometry. It then builds the truck from articulated parts, including wheel and steering pivots, a rotating ladder turntable, a raising boom and telescoping ladder segments. It authors spline-based driving paths and uses distance traveled to set wheel rotation. The agent identifies an insufficient clearance around the trash can using a numerical check, revises the route, and inspects rendered frames to check occlusion. The final program contains 274 lines and is authored in 23 turns.

\paragraph{Editing a mannequin's bow.} In the example in Figure 4 of the main paper, the initial motion includes stepping onto a bench, raising the arms and bowing to the toes. The edit requests that the torso stop when level with the floor. The agent receives the existing program and changes the maximum torso angle to $\pi/2$, while retaining the preceding step and arm motion. It renders the final pose and first frame to inspect the result, and generates the new motion reference. This edit requires five agent turns. As an alternative to replacing part of the source, the agent can execute the previous program unchanged and modify its animation curves, as in an edit of the corgi motion that inserts an additional peek by time-warping the existing animation.

\section{Motion retrieval library}
\label{sec:supp-retrieval}

{\color{motionchange}
\subsection{Library construction}

Our motion library $\mathcal{M}$ contains 114 entries across 14 body plans. The entries refer to motion blocks in 27 Python files, which contain reference-rig parameters, shared numerical routines, gait and contact schedules, and procedural motion functions. Each entry specifies its body plan, action, tags, source, and a contact sheet illustrating the reference motion. It also describes the motion in sections: the discrete structure to keep, such as contact order and joint bending directions; timing and per-joint angle ranges measured from the reference program; scaling guidance; how the program constructs the motion; and the joint convention of the reference rig. Table~\ref{tab:motion_library_full} lists the complete library.

The library consists of kinematic programs informed by previous locomotion and biomechanics work. Quadruped references are kinematic ports of the gait graphs, steering and leap phases of Coros et al.~\cite{coros2011locomotion}, extended with symmetric gaits~\cite{hildebrand1965symmetrical} and postures. Hoofed references use measured horse and giraffe footfall timing~\cite{robilliard2007gait,basu2019locomotor,basu2019running} on a rig with the joint directions of an unguligrade limb. Human, dinosaur and bird ground references use foot-placement and gait models~\cite{girard1985computational,boulic1990global}. Swimming and flapping references use periodic per-joint programs following procedural articulated swimming~\cite{tan2011articulated}, and bat and insect manoeuvres blend between phases with minimum-jerk ramps~\cite{flash1985coordination}. Snake references follow slithering and sidewinding models~\cite{hu2009mechanics,marvi2014sidewinding}, brachiation follows a pendulum model of gibbon locomotion~\cite{bertram1999point}, and multi-legged references follow insect, spider and crab stepping studies~\cite{wilson1966insect,wilson1967stepping,blickhan1987locomotion}. Speeds, frequencies and phase timings are set from measured biomechanics, such as bird take-off and landing kinematics~\cite{berg2010wing} and hovering insect flight~\cite{ellington1984aerodynamics}; Table~\ref{tab:motion_library_full} lists the sources of every entry. The code provides the agent with contact order, phase structure, and relative motion parameters to adapt to its own actor.

\begin{table}[h]
\centering\small
\begin{tabular}{@{}lcl@{}}
\toprule
Body plan & Entries & Example actions \\
\midrule
Quadruped & 26 & Walk, trot, gallop, bound, turn, jump, sit, rear up \\
Ungulate & 8 & Walk, trot, canter, gallop, t\"{o}lt, pace \\
Human & 8 & Walk, run, transition, turn, jump, hop \\
Dinosaur & 7 & Walk, run, transition, turn, jump \\
Bird & 16 & Ground gaits, hopping, flight, take-off, landing \\
Bat & 6 & Flapping flight, flight turn, take-off, landing \\
Insect & 7 & Hover, flapping flight, flight turn, landing \\
Swimmer & 13 & Swim, speed change, turn, dart, glide \\
Sprawling & 5 & Walk, high walk, turn, swim \\
Snake & 5 & Slither, sidewind, turn \\
Brachiator & 3 & Continuous-contact and ricochetal brachiation \\
Hexapod & 4 & Crawl, scurry, speed change, turn \\
Arachnid & 3 & Crawl, turn, exploratory crawl \\
Crab & 3 & Sideways walk and run, forward crawl \\
\bottomrule
\end{tabular}
\caption{Distribution of motion entries by body plan. The full inventory is in Table~\ref{tab:motion_library_full}.}
\label{tab:supp-library-summary}
\end{table}}

\subsection{Retrieval procedure}

We retrieve code deterministically before invoking the authoring agent. We first match the actor's name against body-plan word lists (including optional plurals). If multiple body plans match, we use the first in the order bat, insect, swimmer, bird, dinosaur, human, quadruped. Actors without a matching body plan receive no library code. The query is the motion description for generation, and the concatenation of the edit instruction and previous cumulative description for editing.

Within a body plan, each entry has action patterns and tags. Some entries also have required action or directional patterns; for example, a jump onto a surface requires both a jump word and an upward-direction word. For a candidate passing these gates, we compute a lexical score
\begin{equation}
 s = 4\min(2,n_{\mathrm{action}}) + \sum_{j\in\mathcal{T}_{\mathrm{match}}} w_j + b_{\mathrm{direction}},
\end{equation}
where $n_{\mathrm{action}}$ is the number of matches to the core action pattern, $w_j=1$ for a single-word tag and $w_j=2$ for a multi-word tag. For upward or downward jump entries, $b_{\mathrm{direction}}$ is three times the number of matching directional words, capped at two matches; otherwise it is zero. We return every entry with $s\geq4$. For swimmer and insect entries, we additionally select species-specific variants through a fixed fallback order. The retrieved context includes the shared code and the selected tagged blocks from each matching file, together with the selected contact sheets.

\subsection{Adapting the retrieved code}

The reference code is provided as an in-context example. We instruct the agent to rederive limb lengths, joint locations, and absolute timing for its own rig. Where appropriate, it retains the contact and phase order, relative stride and lift heights, duty factors and phase offsets. The reference includes scaling guidance based on limb or body length, including time scaling proportional to the square root of the length ratio. The scene and first-frame constraints take precedence over the reference motion. The agent is responsible for mapping the relevant reference structure onto its own joints; there is no fixed retargeting procedure.

\paragraph{Example: hen.} For a task involving jumps onto furniture, strutting and wing flapping, the library retrieves bird ground and flight motions. The authored program adapts the reference's head-bobbing structure~\cite{frost1978optokinetic,troje2000head} by holding the head during approximately half of each step before moving it forward, and uses a crouch followed by a ballistic jump to reach the measured table height. It also adapts the extended downstroke and flexed recovery of the reference wingbeat, using a 3 Hz frequency instead of the reference pigeon's 9.8 Hz frequency. The agent writes its own two-link leg geometry and motion functions.

{\color{motionchange}
\subsection{Retrieval study}
\label{sec:supp-retrieval-study}

We evaluate retrieval in a pairwise study on 47 tasks. These include the 18 \datasetname \ tasks with humanoid or animal actors and 29 tasks from an in-the-wild set built on photographs from Unsplash and Places365~\cite{zhou2017places}. The in-the-wild tasks contain up to four interacting actors, moving or inserted scene objects, and underwater and water-surface scenes. Most of their animals, such as an elephant, a kangaroo and a gibbon, are outside the library. Both methods use the same inputs and authoring agent, and the baseline receives no library code. All videos are rendered with Seedance. For 17 \datasetname tasks, we reuse the baseline videos of our earlier no-retrieval runs. Participants see the two videos side by side, played in sync with randomized left-right order, and answer the two pairwise generation questions of \refsec{supp-human}.
}
\ifshowextra
\section{Video synthesis and fine-tuning}
\label{sec:supp-training}

\subsection{Motion-reference conditioning}

We use Seedance~\cite{seedance2026seedance} and MiniMax-H3 Ref2VA~\cite{minimax2026h3} as video models. For Seedance, we provide the gray motion reference as a reference video and $F$ as a reference image. A video-model-specific text prompt specifies the appearance of the actor and scene and the requested motion, and identifies the gray actor's motion and timing as the reference to follow. We use GPT-5.5~\cite{openai2026gpt55} to construct the prompt. During editing, the text describes the full revised motion. For H3, we provide the motion reference and first frame in its Context-IR format as \texttt{<Video 1>} and \texttt{<Picture 1>}, respectively; the first frame also serves as a frame-0 keyframe. We use identical prompts and conditioning for the base and fine-tuned H3 models.

\subsection{Training data construction}
\label{sec:training_data_supp}
We construct paired geometric motion references and target videos from PointOdyssey~\cite{zheng2023pointodyssey}. We use 2,000 training pairs drawn from 98 training and sample sequences, and 299 held-out pairs drawn from 28 validation and test sequences. The source sequences are disjoint. Candidate windows require the actor to retain at least 15\% visible tracks in at least 80\% of frames, to move at least 0.25 m or articulate, and to have label purity of at least 0.85. Sequences without 3D tracks are excluded. The training set is balanced over nine clip lengths from 56 to 192 frames, at 24 fps. Source resolution is $960\times540$, and the training bucket is $512\times288$.

We build the geometric reference $B$ from the available depth maps, instance masks, camera parameters and point tracks. We repair invalid depth at fog-speckle pixels by copying the nearest valid label and depth. Static objects are fused over 48 keyframes, and moving tracks are grouped by instance. We retain detailed geometric surfaces for objects near the actor's swept volume and for occluders that hide at least 3\% of its tracks. The proximity threshold is sampled uniformly between 0.3 and 1.5 m, and the number of nearest objects from one to four. Other visible objects are represented by oriented boxes when they exceed a sampled image-area threshold (0.1--0.6\%), with a 15\% probability of dropping such boxes. We also include a ground plane.

For static objects, we triangulate depth surfaces, cutting triangles at depth discontinuities. For the actor, we either render a closed depth slab or use a proxy composed of near-rigid parts. We obtain the latter by grouping point tracks into 6--18 parts using rigid alignment and approximating them with ellipsoids and capsule joints. We use a depth slab when track coverage is insufficient (below 0.85). In the training set, 1,139 references use a depth slab and 861 use a proxy actor. We optionally perturb static objects by a rigid translation with standard deviation 1 cm (1,022 of 2,000 examples). We use the same gray materials and lighting convention as our authored motion references. We either use the original camera or stabilize it to the first-frame camera, depth-warping the target RGB frames and rejecting clips with mean hole fraction above 0.04.

The target is the PointOdyssey RGB clip. Its first frame $F$ is used both as a reference image and as a keyframe. The keyframe latent is formed from 0.999 times the clean latent plus 0.001 times noise. 
We construct captions in H3's Context-IR format: Qwen3-VL-32B-Instruct~\cite{bai2025qwen3} describes the subject's appearance and position, the scene and the lighting in $F$, and templates add motion and camera descriptions derived from the tracks and camera trajectory.
For prefix crops we use reference-relative motion wording. The text encoder receives both media references, and text is limited to 2,048 tokens.

\subsection{Training objective}

We fine-tune H3 using a low-rank adapter (LoRA)~\cite{hu2021lora}. Following the rectified-flow formulation~\cite{liu2022flow}, let $z$ be the target video latent and $\epsilon\sim\mathcal{N}(0,I)$. We form
\begin{equation}
 z_t=(1-t)\epsilon+tz,
\end{equation}
with native velocity target $z-\epsilon$. The evaluated training configuration uses a guidance-distilled target with scale 3.5. In particular, for a blank text prompt define
\begin{equation}
 \bar v_{\varnothing}=\mathrm{sg}\left[v_\theta(z_t,t;B,F,\varnothing)\right],
\end{equation}
where $\mathrm{sg}$ is stop-gradient. The loss used for training is
\begin{equation}
 \mathcal{L}=\mathbb{E}_{z,\epsilon,t}\left[\left\|v_\theta(z_t,t;B,F,d)-\left[\bar v_{\varnothing}+3.5\left((z-\epsilon)-\bar v_{\varnothing}\right)\right]\right\|_2^2\right].
\end{equation}
We sample timesteps uniformly from a 1,000-point grid, with noise-level shift $\sigma\mapsto 12\sigma/(1+11\sigma)$ and no additional loss weighting. A training-assistant adapter (ostris) is active during training forwards. We freeze the text encoder and use rank-16 LoRA with alpha 16 on the DiT linear layers, excluding the adaptive-layer-normalization projection. This includes the attention and feed-forward projections in all 50 transformer blocks and two token-refiner blocks.

\begin{table}[h]
\centering\small
\begin{tabular}{@{}ll@{}}
\toprule
Setting & Value \\
\midrule
Optimizer & AdamW~\cite{loshchilov2017decoupled} \\
Learning rate / weight decay & $2\times10^{-4}$ / $10^{-4}$ \\
Schedule & Linear decay to 0.1 of the initial rate \\
Gradient clipping & Maximum norm 1.0 \\
Batch size / accumulation & 1 / 1 \\
Training steps / seed & 1,000 / 42 \\
Precision & bf16 \\
Memory & Gradient checkpointing, 40\% DiT layer offload \\
Caching & Video latents and text embeddings \\
Hardware & One A100 80 GB \\
Training time & 17 h 17 min (plus 6 h 41 min caching) \\
\bottomrule
\end{tabular}
\caption{Fine-tuning configuration for the evaluated H3 adapter. We use the checkpoint at the prescribed final step (1,000).}
\label{tab:supp-training-config}
\end{table}

\subsection{Inference}

For H3 and H3-ft, we use the eight-step distilled Ref2VA transformer with INT8 quantization and SageAttention~\cite{zhang2025sageattention}, served with SGLang~\cite{zheng2024sglang}. The fine-tuned adapter is merged dynamically. We use eight sampling steps, seed 42, flow shift 12, and a short edge of 768 pixels. The reference is truncated to the largest valid $17n+5$ frame count not exceeding its length. The same first-frame keyframe and Context-IR prompt are used for both models. The inference resolution and maximum clip length (up to 209 frames) exceed those used for training. For Seedance, we use the reference-to-video model with seed 42, and no audio.

\fi
\section{Benchmark construction}
\label{sec:supp-benchmark}

\datasetname{} contains 42 tasks based on photographs from the test split of MIT Indoor Scenes~\cite{quattoni2009recognizing}, one photograph per selected scene category. We select color images with a short side of at least 300 pixels that contain a suitable floor or support surface and several objects that can serve as motion targets or occluders. The actor is not present in the original photograph. We use animals, humanoids, robots, toy vehicles and other self-actuated articulated objects, with an actor reference image and a composite first frame prepared as described in \refsec{supp-impl}.

Each task contains an ordered motion prompt and three to seven annotated subparts, including the initial actor location. Prompts are drafted with LLM assistance and curated by the authors. We request large, visible, physically plausible motions, including contact with scene surfaces, climbing or jumping, moving around objects, and passing behind or under occluders. We provide a total of 241 annotated subparts; 235 subparts across 41 tasks are used in the per-step human evaluation. The full benchmark manifest is in Table~\ref{tab:benchmark_manifest}.

\begin{table}[h]
\centering\small
\begin{tabular}{@{}lrlr@{}}
\toprule
Actor category & Tasks & Edit type & Edits \\
\midrule
Animal & 17 & Repetition & 21 \\
Robot & 10 & Amplitude & 20 \\
Vehicle & 9 & Added action & 19 \\
Other articulated object & 4 & Tempo & 18 \\
Humanoid & 2 & Spatial target & 16 \\
 & & Occlusion path & 15 \\
 & & Manner & 14 \\
\midrule
Total & 42 & Total & 123 \\
\bottomrule
\end{tabular}
\caption{Actor and editing distributions in \datasetname.}
\label{tab:supp-benchmark-distribution}
\end{table}

\paragraph{Edit chains.} For 41 of the tasks, we provide three successive edit instructions, with three distinct edit types per chain. The remaining task was flagged by the Seedance API, so we exclude it from the editing evaluation for all methods. Each edit has a delta instruction, a duration rule, and a standalone cumulative description of the updated motion. We use seven edit types: changes to tempo, amplitude, repetition, spatial target, occlusion path, manner, and added actions. The original clips contain 120--216 frames at 24 fps; edited clips contain 120--332 frames. Of the 123 planned edit steps, 65 retain the previous duration, 40 add frames, and 18 change the playback speed. The duration for a speed change $s$ is the previous frame count divided by $s$, rounded to an integer. The cumulative description becomes the previous motion description for the next edit.

\section{Baseline implementation}
\label{sec:supp-baselines}

\paragraph{Direct video generation and editing.} For E2E-SD generation, we condition Seedance~\cite{seedance2026seedance} on the scene photograph, actor reference and motion request, without a composite first frame or geometric motion reference. For editing, we use the previous RGB video and the delta instruction, asking the model to apply only the requested change. Subsequent steps edit the baseline's own preceding RGB output. In the qualitative mannequin comparison (Figure 4), we instead edit the direct Seedance generation shown in the figure.

\paragraph{Bounding-box control.} We adapt LooseControlVideo~\cite{bhat2026loosecontrolvideo} to use Seedance as the video model. We detect scene objects with GroundingDINO~\cite{liu2024grounding}, obtain masks with SAM 2~\cite{ravi2025sam} and metric depth with DepthAnythingV2~\cite{yang2024depth}. We fit gravity-aligned oriented bounding boxes to the resulting 3D points. A GPT-6-Astra planning call specifies the actor box dimensions and timed center and yaw keyframes, which we interpolate using PCHIP~\cite{fritsch1980monotone} for position and linear interpolation for yaw. The baseline uses DNOCS renders of the scene and actor boxes, together with the same composite first frame as our method. For editing, we revise the previous box plan with the new instruction and render a new control video.

\paragraph{Neural motion authoring.} We use TRELLIS~\cite{xiang2025structured} to generate the actor mesh, UniRig~\cite{zhang2025one} to generate a skeleton and skinning, and UniMate~\cite{mou2026unimate} to generate articulated motion clips. A GPT-6-Astra agent assembles the clips in scenes constructed by our scene authoring pipeline, with a budget of 60 turns, 14 renders and 3,600 s. It can position, connect and retime the clips, but cannot modify their joint curves. We render the resulting control and use Seedance with the composite first frame. Of the 42 generation tasks, 35 produce RGB videos; six automatically generated skeletons are rejected by UniMate and one video is blocked by the renderer's moderation system. For 15 of the 36 successfully constructed motion references, we use scenes from an earlier version of our authoring pipeline. We retain this distinction when interpreting comparisons.

\paragraph{Tight-box ablation.} To separate the effect of the geometric reference from changes in the authored motion, we take the saved scene and motion program and replace each physical scene object's geometry with one tight oriented box, and the entire actor with one oriented box per frame. We keep the floor, walls, windows and flush structural surfaces. This removes actor articulation and detailed scene geometry while retaining the original camera, trajectory, timing, first frame and text prompt. The H3 and Seedance comparisons use the same inference settings.

\section{Evaluation metrics}
\label{sec:supp-metrics}

\subsection{Control adherence}

We use actor masks obtained from the generated RGB videos using SAM 3~\cite{carion2026sam}, with a text query identifying the actor. The mask is compared with the corresponding rendered control, after a single first-frame ECC alignment~\cite{evangelidis2008parametric}. For the same-plan comparisons, we segment at 1,024-pixel resolution on every frame, using the top-ranked mask from the actor-specific text query. Let $M_t$ denote the generated actor mask, $A_t$ the control region, and $D_{\mathrm{img}}$ the image diagonal. Containment is
\begin{equation}
 \mathrm{Containment}_t=\frac{|M_t\cap A_t|}{|M_t|},
\end{equation}
with zero assigned to a missed detection. Trajectory error is
\begin{equation}
 \mathrm{TrajErr}_t=\frac{\|c(M_t)-c(A_t)\|_2}{D_{\mathrm{img}}},
\end{equation}
where $c$ is the mask centroid. We compute trajectory error on detected frames. We average frame scores within each clip, then average over clips. For containment and trajectory error, each method is evaluated against its own control (an articulated amodal silhouette for our method and the neural baseline, and the projected actor box for LCV). Our evaluation uses every frame for our method and a stride of two for the baseline control-adherence measurements.

For the same-plan rendering experiment, we evaluate against the visible actor mask $S_t$ of the original articulated motion reference. Visible-mask IoU is
\begin{equation}
 \mathrm{IoU}_t=\frac{|M_t\cap S_t|}{|M_t\cup S_t|}.
\end{equation}
Rectangle IoU uses the tight 2D bounding rectangles of these masks. A missed actor detection contributes zero IoU. We use these metrics to compare video model adherence to shared authored plans. We do not report detection rate or occlusion accuracy as primary metrics because the intended motion can include leaving the frame or becoming fully occluded, and we do not have ground-truth RGB actor trajectories.

\subsection{Video preservation}

For each edit, we measure appearance consistency relative to both the immediately preceding video (parent) and the initial video (root). We define a spatial region outside the actor's swept area using the union of the parent and edited amodal actor masks from our motion references over time. We dilate the union using an elliptical kernel with radius $\max(3,0.04D_{\mathrm{img}})$ pixels and use its complement as the evaluation mask. The same mask is used for all methods. Masks are aligned using a first-frame affine transformation.

We sample 32 normalized times from each video, using the nearest frame at each time, and compute PSNR and LPIPS~\cite{zhang2018unreasonable} outside the masked actor region. We report parent comparisons over available edit steps and root comparisons after the third edit. Because the mask is derived from our authored program, another method's actor can fall outside the mask and contribute to the measured difference. Different camera trajectories or timing can also affect the scores. We therefore use human preservation judgments as complementary evidence. For optional actor-identity diagnostics (not included in the four-column main preservation table), we use the cosine similarity of DINOv2~\cite{oquab2023dinov2} features between the detected actor crop and its original reference image, on detected frames.

\section{Editing versus reauthoring}
\label{sec:supp-rewrite}

\subsection{Protocol}

We compare editing the existing program with reauthoring the actor and its complete motion from scratch, starting from the same parent at each edit step. For reauthoring, we execute the parent program, remove the actor and animation, and save the static scene. The new agent loads this scene with the camera and scene geometry fixed, and receives a summary of these properties, the same input images and perception caches, and the target clip length. It receives the cumulative description of the requested edited motion, but not the previous program or its actor-motion contact sheet. Our editing agent instead receives the previous program, previous cumulative description, edit instruction and previous renders. Both use GPT-6-Astra with medium reasoning effort and the same target composite first frame. Retrieval uses the editing query for our method and the cumulative description for reauthoring.

Each comparison starts from our program at the previous edit step, rather than from independently accumulated reauthoring outputs. This allows us to compare changes relative to a common parent without confounding the result with earlier differences. We hold the camera and static scene fixed in the reauthoring arm so that the evaluation focuses on the actor and motion. The agents have different text and program context, as described above. We evaluate the motion references directly without the video model. All 41 first-edit pairs are available.

\subsection{Motion-reference metrics}

We project each actor-prefixed mesh through the scene camera to obtain an actor-only silhouette $S_i$ at 320-pixel width, without drawing scene occluders. We define its 3D centroid $c_i$ as the mean of its world-space mesh vertices. For a parent clip with $T$ frames and an edited clip with $T'$ frames, we use nearest-index normalized-time correspondence
\begin{equation}
 \pi(i)=\operatorname{round}\left(\frac{i(T'-1)}{T-1}\right),\qquad i=0,\ldots,T-1.
\end{equation}
The motion-reference silhouette IoU is
\begin{equation}
 \mathrm{MotionIoU}=\frac{1}{|\mathcal{I}|}\sum_{i\in\mathcal{I}}\frac{|S_i^{\mathrm{prev}}\cap S_{\pi(i)}^{\mathrm{new}}|}{|S_i^{\mathrm{prev}}\cup S_{\pi(i)}^{\mathrm{new}}|},
\end{equation}
where $\mathcal{I}$ excludes frames with both silhouettes empty. We also report the fraction of these frames with IoU greater than 0.5. Trajectory deviation is
\begin{equation}
 \mathrm{TrajDev}=\frac{1}{TD}\sum_{i=0}^{T-1}\|c_{\pi(i)}^{\mathrm{new}}-c_i^{\mathrm{prev}}\|_2,
\end{equation}
where $D$ is the diagonal of the parent actor's world-space bounding box at the first frame. We do not align individual motion phases; these metrics compare the complete motion, including intentionally changed portions.

We additionally measure first-frame IoU against the previous program and the target first frame $F$. To obtain the actor mask in $F$, we threshold the absolute difference between blurred $F$ and the blurred scene photograph at 40, apply morphological opening and hole filling, and retain the largest connected region. We compute program line similarity using the Python \texttt{difflib.SequenceMatcher} ratio, inlining executed source files and excluding the scene-loading header.

\section{Retargeting from Video Note}
We evaluated recovering the geometric motion of a corgi in a video generated by Seedance using Agent Star\cite{mazur2026agentstar}. However, this required iterative feedback looping to analyze the video frames of the video and rendered recovered motions, which cost over \$100 in API calls for the single clip that we attempted to recover. Not only is this cost-prohibitive compared to our method, but the recovered motions had sudden starts and stops and were not as smooth as the motions generated by our method, failing to replicate the natural motions of the corgi in the generated video. Therefore, it is not viable to generate editable geometry by recovering it from a generated video to leverage the smoother and more natural movement in the generated video.

\section{Static scene reconstruction}
\label{sec:supp-gt3d}
\label{sec:gt3d}

We additionally evaluate the scene-authoring component on 30 views with ground-truth 3D geometry: ten MetaScenes-Hard scenes~\cite{yu2025metascenes} from CoLa3D~\cite{cai2026cola3d}, ten Replica views~\cite{straub2019replica}, and ten ScanNet++ DSLR views~\cite{yeshwanth2023scannet++}. We select the ten MetaScenes-Hard scenes with the most objects. Replica and ScanNet++ views contain at least nine annotated non-structural instances, each covering at least 0.5\% of the image after occlusion. We exclude structural elements such as floors, walls, ceilings, doors and windows from the ground-truth object inventory. ScanNet++ images are undistorted to a pinhole camera.

All methods receive a single RGB image and the dataset noun vocabulary. We compare with MIDI~\cite{huang2025midi}, SceneGen~\cite{meng2026scenegen}, Gen3DSR~\cite{ardelean2025gen3dsr}, 3D-Fixer~\cite{yin20263d}, and REST3D~\cite{ma2026rest3d}. MIDI uses Grounded-SAM~\cite{ren2024grounded}, SceneGen uses MIDI's masks, 3D-Fixer uses GroundingDINO~\cite{liu2024grounding}, SAM 2~\cite{ravi2025sam} and MoGe-2~\cite{wang2026moge}, and Gen3DSR uses its own segmentation, camera and depth pipeline. We use GPT-6-Astra for all LLM/VLM calls in REST3D and omit its physics stage. Our zero-shot comparison uses the same scene-authoring agent, model and budgets, without vision tools or render feedback. Our full method uses the vision tools and render feedback described above.

\myparagraph{Single-image 3D scene construction.}MIDI jointly generates scene instances with multi-instance diffusion~\citep{huang2025midi}; Gen3DSR decomposes scene reconstruction into modular object-level operations~\citep{ardelean2025gen3dsr}; SceneGen predicts compositional geometry and placement in one feedforward pass~\citep{meng2026scenegen}; and 3D-Fixer performs coarse-to-fine in-place completion~\citep{yin20263d}.
Structured 3D latent models provide reusable object-generation infrastructure~\citep{xiang2025structured}.
These systems target geometry.
Our static benchmark evaluates a scene-only adapter separately from the joint scene-and-motion system.
It retains the benchmark's mask and calibration assistance, and keeps MIDI-native and Fixer-MIDI evaluation conventions separate.

\subsection{Evaluation protocol}

\paragraph{Track A: aligned geometry.} We evaluate reconstructed scene geometry after fitting one similarity transform per scene using ICP from several initial rotations, with the ground-truth scene normalized into $[-1,1]^3$. We report bidirectional squared Chamfer distance (CD) and the scene F-score at distance threshold 0.1. Given point sets $X$ and $Y$, define precision and recall at threshold $\tau$ as the fractions of points in each set whose nearest neighbor in the other is within $\tau$; the F-score is their harmonic mean. We also match predicted and ground-truth objects using Hungarian assignment~\cite{kuhn1955hungarian} on 3D box IoU, and evaluate matched object geometry using 20,480 points per object, normalization and ICP alignment. Missed ground-truth objects contribute zero to object F-score and box IoU. We report object recall and precision as the fractions of ground-truth and predicted objects that are matched, respectively.

\paragraph{Track B: camera-frame geometry.} For Replica and ScanNet++, we also evaluate each method's predicted camera and scene without fitting a scene rotation or translation. We map its camera coordinates into the ground-truth frame using the ground-truth camera pose and fit one global scale about the camera. We report metric distances and F-scores at 5 and 10 cm. We additionally report results without scale fitting. MIDI and SceneGen do not predict a camera and are excluded from Track B.

\begin{table*}[t]
\centering
\footnotesize
\setlength{\tabcolsep}{4pt}
\begin{tabular}{l c ccccccccc c}
\toprule
& & \multicolumn{4}{c}{Scene} & \multicolumn{5}{c}{Object} & \\
\cmidrule(lr){3-6}\cmidrule(lr){7-11}
Method & Success & CD $\downarrow$ & F $\uparrow$ & Comp $\downarrow$ & F-rec $\uparrow$ & CD $\downarrow$ & F $\uparrow$ & Box IoU $\uparrow$ & Recall $\uparrow$ & Precision $\uparrow$ & min/view \\
\midrule
\multicolumn{12}{@{}l}{\emph{MetaScenes-Hard (10 views, 15.1 objects/view)}} \\
MIDI~\citep{huang2025midi} & 10/10 & 5.26 & 70.0 & 2.34 & 68.3 & 13.68 & 31.6 & 0.135 & 0.72 & 0.70 & 4.1 \\
SceneGen~\citep{meng2026scenegen} & 10/10 & 2.68 & 67.2 & 1.08 & 78.8 & 12.76 & 34.6 & 0.113 & 0.82 & 0.73 & 13.1 \\
Gen3DSR~\citep{ardelean2025gen3dsr} & 10/10 & 4.05 & 67.4 & 2.84 & 60.2 & 14.59 & 21.2 & 0.098 & 0.66 & 0.76 & 27.9 \\
3D-Fixer~\citep{yin20263d} & 10/10 & 7.87 & 49.4 & 5.90 & 43.9 & 20.14 & 7.1 & 0.026 & 0.18 & \textbf{0.98} & 3.0 \\
REST3D$^\dagger$~\citep{ma2026rest3d} & 10/10 & 1.63 & 88.4 & 1.28 & 86.4 & \textbf{2.48} & 71.5 & 0.362 & 0.85 & 0.94 & 11.8 \\
GPT-6 Zero Shot & 10/10 & 1.38 & 85.0 & 0.64 & 85.7 & 4.34 & 64.7 & 0.313 & 0.92 & 0.94 & 5.9 \\
Ours & 10/10 & \textbf{0.62} & \textbf{92.3} & \textbf{0.30} & \textbf{92.9} & 2.78 & \textbf{73.9} & \textbf{0.431} & \textbf{0.97} & 0.97 & 7.4 \\
\midrule
\multicolumn{12}{@{}l}{\emph{Replica (10 views, 13.3 objects/view)}} \\
MIDI~\citep{huang2025midi} & 10/10 & 5.23 & 64.3 & 3.46 & 61.7 & 26.85 & 26.0 & 0.102 & 0.74 & 0.55 & 4.5 \\
SceneGen~\citep{meng2026scenegen} & 10/10 & 3.86 & 71.1 & 2.17 & 77.8 & 13.22 & 31.7 & 0.140 & 0.80 & 0.40 & 34.7 \\
Gen3DSR~\citep{ardelean2025gen3dsr} & 10/10 & 2.82 & 83.8 & \textbf{1.23} & \textbf{86.1} & 13.45 & 34.8 & 0.233 & \textbf{0.89} & 0.45 & 68.8 \\
3D-Fixer~\citep{yin20263d} & 10/10 & 7.06 & 56.2 & 5.84 & 53.3 & 18.35 & 8.5 & 0.040 & 0.22 & \textbf{1.00} & 3.2 \\
REST3D$^\dagger$~\citep{ma2026rest3d} & 10/10 & 3.47 & 80.1 & 2.68 & 76.3 & 9.07 & 43.1 & 0.223 & 0.72 & 0.66 & 15.5 \\
GPT-6 Zero Shot & 10/10 & 2.94 & 75.9 & 2.00 & 77.7 & 9.30 & 46.3 & 0.192 & 0.83 & 0.59 & 6.5 \\
Ours & 10/10 & \textbf{2.17} & \textbf{85.9} & 1.63 & 85.6 & \textbf{6.65} & \textbf{54.6} & \textbf{0.360} & \textbf{0.89} & 0.64 & 8.3 \\
\midrule
\multicolumn{12}{@{}l}{\emph{ScanNet++ (10 views, 15.2 objects/view)}} \\
MIDI~\citep{huang2025midi} & 9/10 & 4.77 & 60.1 & 3.41 & 53.8 & 32.19 & 17.8 & 0.068 & 0.63 & 0.55 & 4.9 \\
SceneGen~\citep{meng2026scenegen} & 10/10 & 3.95 & 71.3 & 1.62 & \textbf{83.9} & 17.64 & 29.2 & 0.115 & \textbf{0.92} & 0.45 & 52.0 \\
Gen3DSR~\citep{ardelean2025gen3dsr} & 9/10 & 3.81 & 77.9 & 1.62 & 79.1 & 14.19 & 26.9 & 0.138 & 0.90 & 0.33 & 111.0 \\
3D-Fixer~\citep{yin20263d} & 9/10 & 7.22 & 59.4 & 5.40 & 58.7 & 18.14 & 5.8 & 0.016 & 0.15 & \textbf{0.97} & 4.1 \\
REST3D$^\dagger$~\citep{ma2026rest3d} & 10/10 & 4.30 & 71.5 & 2.74 & 69.1 & 11.86 & 30.1 & 0.115 & 0.65 & 0.67 & 17.7 \\
GPT-6 Zero Shot & 10/10 & 2.61 & 75.4 & 1.49 & 77.0 & 12.39 & 35.6 & 0.163 & 0.84 & 0.47 & 6.0 \\
Ours & 10/10 & \textbf{2.43} & \textbf{81.6} & \textbf{1.39} & 83.5 & \textbf{9.71} & \textbf{39.5} & \textbf{0.247} & 0.86 & 0.51 & 6.9 \\
\midrule
\multicolumn{12}{@{}l}{\emph{All sets (30 views)}} \\
MIDI~\citep{huang2025midi} & 29/30 & 5.09 & 65.0 & 3.06 & 61.5 & 23.96 & 25.4 & 0.103 & 0.70 & 0.60 & 4.4 \\
SceneGen~\citep{meng2026scenegen} & 30/30 & 3.49 & 69.9 & 1.62 & 80.2 & 14.54 & 31.8 & 0.122 & 0.84 & 0.53 & 33.3 \\
Gen3DSR~\citep{ardelean2025gen3dsr} & 29/30 & 3.55 & 76.3 & 1.91 & 75.0 & 14.07 & 27.7 & 0.157 & 0.81 & 0.52 & 67.8 \\
3D-Fixer~\citep{yin20263d} & 29/30 & 7.39 & 54.8 & 5.73 & 51.7 & 18.90 & 7.2 & 0.028 & 0.19 & \textbf{0.99} & 3.4 \\
REST3D$^\dagger$~\citep{ma2026rest3d} & 30/30 & 3.14 & 80.0 & 2.23 & 77.2 & 7.81 & 48.2 & 0.233 & 0.74 & 0.75 & 15.0 \\
GPT-6 Zero Shot & 30/30 & 2.31 & 78.8 & 1.38 & 80.1 & 8.68 & 48.9 & 0.223 & 0.86 & 0.66 & 6.1 \\
Ours & 30/30 & \textbf{1.74} & \textbf{86.6} & \textbf{1.11} & \textbf{87.3} & \textbf{6.38} & \textbf{56.0} & \textbf{0.346} & \textbf{0.91} & 0.71 & 7.5 \\
\bottomrule
\end{tabular}
\caption{Static reconstruction, track A (one similarity transform per scene, GT scene scaled into $[-1,1]^3$, $\tau=0.1$), per dataset. CD and Comp (GT$\rightarrow$prediction only) are mean squared distances $\times10^2$; F-rec is the recall term of the scene F-score. Object CD is over matched pairs; object F and box IoU count missed GT objects as zero. Recall and precision are matched objects over GT and predicted objects. min/view is wall-clock time per view; Gen3DSR and SceneGen times are inflated because two workers shared each GPU, and our agent's time includes API latency.}
\label{tab:supp-gt3d-a}
\end{table*}

\begin{table}[t]
\centering
\footnotesize
\setlength{\tabcolsep}{4pt}
\begin{tabular}{l cc ccc c c}
\toprule
Method & CD $\downarrow$ & med.\ CD $\downarrow$ & F@5cm $\uparrow$ & F@10cm $\uparrow$ & F-rec@10cm $\uparrow$ & IoU $\uparrow$ & scale \\
\midrule
\multicolumn{8}{@{}l}{\emph{Track B: one fitted global scale about the camera; Replica}} \\
Gen3DSR~\citep{ardelean2025gen3dsr} & 4580 & 4790 & 18.9 & 34.3 & 39.4 & 0.138 & 0.93 \\
3D-Fixer~\citep{yin20263d} & 45008 & 39780 & 5.6 & 10.3 & 7.7 & 0.028 & 4.52 \\
REST3D$^\dagger$~\citep{ma2026rest3d} & 10356 & 3153 & 27.8 & 44.9 & 48.5 & 0.257 & 1.73 \\
GPT-6 Zero Shot & 3975 & 2994 & 21.3 & 35.8 & 40.9 & 0.194 & 0.85 \\
Ours & \textbf{2441} & 1054 & \textbf{36.0} & \textbf{57.1} & \textbf{72.2} & \textbf{0.415} & 1.02 \\
\midrule
\multicolumn{8}{@{}l}{\emph{Track B: one fitted global scale about the camera; ScanNet++}} \\
Gen3DSR~\citep{ardelean2025gen3dsr} & 2718 & 2506 & 31.1 & 50.5 & 53.6 & 0.147 & 0.77 \\
3D-Fixer~\citep{yin20263d} & 12617 & 9917 & 7.4 & 15.2 & 10.1 & 0.021 & 2.28 \\
REST3D$^\dagger$~\citep{ma2026rest3d} & 4313 & 2864 & 17.2 & 33.3 & 32.9 & 0.102 & 1.09 \\
GPT-6 Zero Shot & 3322 & 3402 & 13.1 & 27.0 & 26.7 & 0.095 & 0.60 \\
Ours & \textbf{2050} & 1402 & \textbf{33.6} & \textbf{55.3} & \textbf{63.0} & \textbf{0.216} & 0.88 \\
\midrule
\multicolumn{8}{@{}l}{\emph{Track B: one fitted global scale about the camera; both sets}} \\
Gen3DSR~\citep{ardelean2025gen3dsr} & 3698 & 3207 & 24.7 & 42.0 & 46.2 & 0.142 & 0.85 \\
3D-Fixer~\citep{yin20263d} & 29665 & 16890 & 6.4 & 12.6 & 8.8 & 0.025 & 3.46 \\
REST3D$^\dagger$~\citep{ma2026rest3d} & 7335 & 3153 & 22.5 & 39.1 & 40.7 & 0.180 & 1.41 \\
GPT-6 Zero Shot & 3648 & 3046 & 17.2 & 31.4 & 33.8 & 0.145 & 0.73 \\
Ours & \textbf{2245} & 1241 & \textbf{34.8} & \textbf{56.2} & \textbf{67.6} & \textbf{0.316} & 0.95 \\
\midrule
\multicolumn{8}{@{}l}{\emph{Track B0: no scale fit (scale 1, metric as predicted); Replica}} \\
Gen3DSR~\citep{ardelean2025gen3dsr} & 6518 & 5083 & 16.9 & 30.5 & 36.6 & 0.128 & 1 \\
3D-Fixer~\citep{yin20263d} & 135884 & 132762 & 0.4 & 0.8 & 0.5 & 0.002 & 1 \\
REST3D$^\dagger$~\citep{ma2026rest3d} & 31253 & 23836 & 4.1 & 7.9 & 7.3 & 0.025 & 1 \\
GPT-6 Zero Shot & 11764 & 8024 & 9.9 & 18.6 & 24.8 & 0.108 & 1 \\
Ours & \textbf{2778} & 1265 & \textbf{31.0} & \textbf{49.8} & \textbf{64.2} & \textbf{0.360} & 1 \\
\midrule
\multicolumn{8}{@{}l}{\emph{Track B0: no scale fit (scale 1, metric as predicted); ScanNet++}} \\
Gen3DSR~\citep{ardelean2025gen3dsr} & 19603 & 3313 & 18.1 & 35.9 & 45.5 & 0.100 & 1 \\
3D-Fixer~\citep{yin20263d} & 20031 & 19645 & 1.3 & 2.6 & 2.1 & 0.005 & 1 \\
REST3D$^\dagger$~\citep{ma2026rest3d} & \textbf{4878} & 3943 & 14.1 & 26.8 & 25.2 & 0.075 & 1 \\
GPT-6 Zero Shot & 21740 & 11755 & 2.1 & 4.6 & 7.3 & 0.028 & 1 \\
Ours & 5339 & 1582 & \textbf{30.9} & \textbf{51.7} & \textbf{62.1} & \textbf{0.253} & 1 \\
\midrule
\multicolumn{8}{@{}l}{\emph{Track B0: no scale fit (scale 1, metric as predicted); both sets}} \\
Gen3DSR~\citep{ardelean2025gen3dsr} & 12716 & 4973 & 17.5 & 33.1 & 40.8 & 0.115 & 1 \\
3D-Fixer~\citep{yin20263d} & 81006 & 40082 & 0.8 & 1.7 & 1.2 & 0.004 & 1 \\
REST3D$^\dagger$~\citep{ma2026rest3d} & 18066 & 8156 & 9.1 & 17.3 & 16.2 & 0.050 & 1 \\
GPT-6 Zero Shot & 16752 & 8464 & 6.0 & 11.6 & 16.0 & 0.068 & 1 \\
Ours & \textbf{4058} & 1425 & \textbf{31.0} & \textbf{50.7} & \textbf{63.2} & \textbf{0.307} & 1 \\
\bottomrule
\end{tabular}
\caption{Static reconstruction on Replica and ScanNet++ in each method's own camera, mapped into the GT frame with the GT camera pose (meters; CD in cm$^2$). MIDI and SceneGen predict no camera and are omitted. The median CD is shown because one failed scene dominates a mean of squared distances.}
\label{tab:supp-gt3d-b}
\end{table}

\subsection{Results}

\textcolor{arxivchange}{Table~\ref{tab:gt3d} in the main paper reports the aggregate results.} Our method improves scene F-score from 78.8 for the zero-shot agent to 86.6, and from 80.0 for REST3D to 86.6. The corresponding F@10cm improves from 31.4 and 39.1 to 56.2. The paired 95\% bootstrap interval for the F-score improvement is $[5.4,10.2]$ points over zero shot and $[2.6,10.7]$ over REST3D. These results indicate that augmenting the zero-shot agent with vision tools and render feedback improves the authored scene geometry. Tables~\ref{tab:supp-gt3d-a} and~\ref{tab:supp-gt3d-b} report the per-dataset results, including alignment-free metric-scale comparisons. The zero-shot and REST3D scene F-scores do not differ significantly on these 30 views. The full method improves the aggregate reconstruction metrics relative to both.

\subsection{Visible-surface proxy}

We additionally evaluate the visible surface geometry on the 42 photographs in \datasetname{}, which lack ground-truth scene meshes. We use Depth Pro~\cite{bochkovskiy2025depth} to construct a reference point cloud from the photograph and compare each method's visible reconstructed geometry to this proxy. Proxy-A allows scale and local similarity alignment, whereas Proxy-B uses scale only. The reference point cloud is normalized so its bounding box spans $[-1,1]$. We report CD and F-score at thresholds 0.1 and 0.05. We also compare a second depth-based proxy (VGGT~\cite{wang2025vggt}) with the Depth Pro proxy to estimate the noise level of the evaluation. These metrics assess agreement with a depth prediction.

\begin{table}[t]
\centering
\footnotesize
\setlength{\tabcolsep}{2.5pt}
\resizebox{.7\linewidth}{!}{%
\begin{tabular}{l c ccc ccc}
\toprule
& & \multicolumn{3}{c}{Proxy-A (scale + local Sim(3))} & \multicolumn{3}{c}{Proxy-B (scale only)} \\
\cmidrule(lr){3-5}\cmidrule(lr){6-8}
Method & Success & CD $\downarrow$ & F@0.1 $\uparrow$ & F@0.05 $\uparrow$ & CD $\downarrow$ & F@0.1 $\uparrow$ & F@0.05 $\uparrow$ \\
\midrule
MIDI~\citep{huang2025midi} & 42/42 & 7.00 & 59.6 & 34.9 & 23.20 & 29.6 & 13.3 \\
SceneGen~\citep{meng2026scenegen} & 41/42 & 7.41 & 58.0 & 33.2 & 26.91 & 26.4 & 12.3 \\
Gen3DSR~\citep{ardelean2025gen3dsr} & 40/42 & 6.62 & 62.8 & 39.7 & 18.34 & 37.1 & 19.3 \\
3D-Fixer~\citep{yin20263d} & 42/42 & 4.11 & 77.2 & 56.1 & 7.43 & 67.4 & 43.2 \\
GPT-6 Zero Shot & 42/42 & 3.62 & 78.2 & 58.4 & 8.40 & 59.9 & 36.6 \\
Ours & 42/42 & \textbf{3.08} & \textbf{83.8} & \textbf{69.4} & \textbf{6.68} & \textbf{74.2} & \textbf{54.9} \\
\midrule
\midrule
\emph{VGGT vs.\ Depth Pro (noise floor)} & 42/42 & 0.74 & 94.0 & 86.2 & 1.67 & 85.8 & 69.7 \\
\bottomrule
\end{tabular}
}
\caption{GT-free visible-surface proxy on the 42 \datasetname{} photographs (CD $\times10^2$, pseudo-GT scaled so its bounding box spans $[-1,1]$). Means are over completed scenes; failures are not imputed. The last row scores a second, independent pseudo-GT (VGGT) against the Depth Pro pseudo-GT and estimates the proxy's noise level.}
\label{tab:supp-gt3d-proxy}
\end{table}

Our method achieves the highest proxy F-scores under both alignments (Table~\ref{tab:supp-gt3d-proxy}). Across the six compared methods, the proxy ranking agrees with the Track-A F-score ranking on MetaScenes-Hard, Replica, and ScanNet++, with Kendall correlations of 0.63, 0.60, and 0.57, respectively.

\section{Human evaluation}
\label{sec:supp-human}

We conduct human evaluations through Prolific using a custom video-rating application. We collect over 5,000 responses from over 100 participants. We recruit fluent English speakers in the UK, US, Ireland and Canada, using desktop or laptop computers. Each session begins with instructions and a worked example and contains two attention checks. The application requires video playback to finish before answers can be submitted. Participants are instructed to focus on the requested motion rather than image quality, except when visual quality prevents them from evaluating the motion.

\subsection{First-frame-conditioned E2E baseline.}
To assess whether the advantage over direct Seedance
generation arises from differences in first-frame
conditioning, we additionally provide E2E-SD with
the same composite first frame used by our method, as shown in \textcolor{arxivchange}{Table \ref{tab:supp_e2e_firstframe} in the main paper}.
Our method achieves
91.5\% prompt-part satisfaction compared to 86.1\%
for E2E-SD. On editing steps,
our method also achieves a higher edit-application
Yes rate (77.7\% vs.\ 17.3\%). These results show
that the advantage in targeted instruction following
persists when the direct baseline receives the
same first-frame appearance conditioning. Note that exact value of our baseline percentage is slightly different than the main paper due to different raters. For this study, raters rated our method and the new baseline all at once to de-confoud for different rater preferences.

\subsection{Absolute prompt-following evaluations}

For generation, participants see one video and a list of individual motion subparts, without the full prompt. For each subpart they answer Yes or No to whether the action is clearly and fully shown. We use all generation prompts with 235 annotated subparts. A participant sees at most one method for a given prompt. Ours and E2E-SD are evaluated by the same participant pool; LCV and Neural-SD are evaluated by a separate pool using the same tasks. We report pooled Yes rates, with paired significance tests over prompts.

For editing, participants see the edit instruction, the previous video used by the method, and the edited output. They answer whether the edited video applies the requested change. Their ratings are collected from a separate participant pool. We report pooled Yes rates, with significance tests over shared edit steps.

\subsection{Pairwise motion and edit preferences}

For generation, participants see two generated videos and the complete requested motion with its numbered subparts. They select which video better shows the requested motion and which exhibits more natural, physically plausible motion. The left-right order is randomized. We report our method's share of votes, separately for humanoid/animal tasks (19 tasks) and the remaining actor types (23 tasks). We additionally compare our method with and without motion retrieval on applicable tasks.

For editing, each edited video is displayed with the actual parent video from which it was generated. Participants are asked which method better applies the requested edit and which better preserves the remaining scene.

\subsection{Consent and data handling}

Before beginning a study, participants receive a consent screen describing the task, duration, voluntary participation, the ability to withdraw, and the use of their responses for academic research. Participants select ``I agree'' to confirm that they are at least 18 years old and agree to participate. The application creates a study session only after agreement and records the consent timestamp. Participants are informed that they can withdraw by closing the page and returning the study on Prolific.

We collect responses, attention-check outcomes, timestamps, Prolific's pseudonymous participant and session identifiers, and technical information about browser dimensions, playback and tab visibility. We do not collect names, free-text responses or demographic information. We use the participant identifiers for session management and payment; the response analyses are reported in aggregate.

\section{Statistical analysis}
\label{sec:supp-statistics}

\paragraph{Uncertainty.} For automatic generation and editing metrics, we report the bootstrap standard error, computed as the standard deviation of 10,000 resampled means (seed 0), resampling examples for generation and whole edit chains for editing. For the reauthoring comparison, we resample the paired chains. For the absolute human ratings and edit-preservation ratings, we report bootstrap standard error estimates based on the width of the 95\% percentile interval divided by 3.92, resampling prompts for generation and edit steps for editing. For the pairwise generation preferences, we use the width of the Wilson 95\% interval divided by 3.92.

\paragraph{Absolute human ratings.} For each baseline, we compare our Yes rate and the baseline Yes rate on every shared prompt (generation) or edit step (editing). We use a two-sided exact sign test on the number of units favoring each method, excluding equal rates, with Holm correction over the three comparisons in each of the generation and editing families. Asterisks denote significance against every baseline. A bootstrap of paired pooled-rate differences, resampling prompts or whole edit chains, also yields 95\% intervals.

\paragraph{Reauthoring.} We apply a two-sided exact sign test. The silhouette IoU and first-frame IoU with the previous step favor editing on all chains.

\paragraph{Static reconstruction.} We bootstrap the paired mean difference over views, using 10,000 resamples (seed 0). For camera-frame metrics, the comparison uses the 20 views with metric ground truth; aligned geometry uses 30 views.
For other automatic paired comparisons, we use shared examples, report paired bootstrap intervals for the mean difference, and use two-sided Wilcoxon signed-rank tests where indicated.

\section{Societal Impacts.}
\label{sec:supp-limitations}
Fine-grained motion control can support creative applications such as animation and visual effects, but can also be used to generate misleading depictions of real scenes or actors. Generated videos should be identified as synthetic where appropriate. Our authored motion programs and generated videos are not validated physical simulations.

\clearpage
\section{Additional Quantitative Results}
\label{sec:quantitative}

\subsection{Control adherence on shared tasks}

Our method produces all 42 generation videos, while the neural motion baseline produces 35. On the 35 shared tasks, containment is 0.691 for our method and 0.658 for Neural-SD, with a paired mean difference of 0.033 (95\% interval $[-0.015,0.084]$). Neither containment nor trajectory error differs significantly between these two methods on shared tasks. The comparison with LCV is over 42 tasks and yields containment of 0.657 versus 0.485. These metrics compare each generated video against its own method's control.

\subsection{Preservation on shared edit chains}

Table~\ref{tab:supp-matched-edits} reports the preservation metrics on the common subset of 23 chains and 70 edit steps scored for all four methods. Our method has the highest root PSNR, lowest root LPIPS, and highest parent PSNR. E2E-SD obtains slightly lower parent LPIPS. This supports the consistency of our method over longer edit sequences, while demonstrating that it is not superior on every preservation metric. The masks and temporal alignment are described in \refsec{supp-metrics}.

\begin{table}[h]
\centering
\small
\resizebox{\linewidth}{!}{%
\begin{tabular}{@{}lrrrr@{}}
\toprule
Method & Root PSNR$_3$ $\uparrow$ & Root LPIPS$_3$ $\downarrow$ & Parent PSNR $\uparrow$ & Parent LPIPS $\downarrow$ \\
\midrule
E2E-SD & 23.518 & 0.2057 & 28.684 & \textbf{0.0950} \\
LCV & 27.598 & 0.1602 & 27.337 & 0.1514 \\
Neural-SD & 27.688 & 0.1263 & 28.352 & 0.1209 \\
Ours & \textbf{28.719} & \textbf{0.1092} & \textbf{29.700} & 0.0979 \\
\bottomrule
\end{tabular}
}
\caption{\textbf{Preservation on shared edit chains.}
Preservation metrics on 23 chains available
for all four methods. Root metrics are measured after
the third edit.}
\label{tab:supp-matched-edits}
\end{table}

\clearpage
\section{Complete Motion Library Inventory}
\label{sec:supp-library-inventory}

\begin{small}
\color{motionchange}
\setlength{\tabcolsep}{3pt}
\begin{longtable}{@{}r l l p{6.2cm} l p{2.3cm}@{}}

\toprule
\# & Body plan & Action & Entry & Code & Refs. \\
\midrule
\endfirsthead
\toprule
\# & Body plan & Action & Entry & Code & Refs. \\
\midrule
\endhead
\bottomrule
\endfoot

\bottomrule
\caption{Complete motion-library inventory (114 entries, 14 body plans). Each entry resolves to one tagged block of a per-species reference file in \texttt{code\_refs/}. Refs.\ lists first the animation method the program is a kinematic port of (Coros et al.~\cite{coros2011locomotion} for quadrupeds and ungulates, Girard and Maciejewski~\cite{girard1985computational} and Boulic et al.~\cite{boulic1990global} for bipeds, with Girard and Maciejewski's footholds also driving the multi-legged arthropods, Tan et al.~\cite{tan2011articulated} for periodic swimming and flapping, Flash and Hogan~\cite{flash1985coordination} for minimum-jerk ramps, Hildebrand~\cite{hildebrand1965symmetrical,hildebrand1976analysis} for symmetrical-gait timing, Robilliard et al.~\cite{robilliard2007gait} for horse gaits, Wilson~\cite{wilson1966insect,wilson1967stepping} for insect and spider leg coordination, Bertram et al.~\cite{bertram1999point} for brachiation, Hu et al.~\cite{hu2009mechanics} for slithering, Marvi et al.~\cite{marvi2014sidewinding} for sidewinding, and Ijspeert et al.~\cite{ijspeert2007swimming} and Chong et al.~\cite{chong2022coordinating} for sprawling gaits), followed by the biomechanics studies used to set speeds, frequencies and phase timings.}\label{tab:motion_library_full}\\\endlastfoot
1 & quadruped & walk & Walk (lateral-sequence walk, $\sim$0.4-1.2 m/s) & \texttt{dog.py}:\texttt{walk} & \cite{coros2011locomotion} \\
2 & quadruped & trot & Trot / scamper (diagonal-pair gait, $\sim$1.5-2.5 m/s) & \texttt{dog.py}:\texttt{trot} & \cite{coros2011locomotion} \\
3 & quadruped & auto & Speeding up / slowing down: walk $\leftrightarrow$ trot transition & \texttt{dog.py}:\texttt{walk\_trot\_transition} & \cite{coros2011locomotion} \\
4 & quadruped & canter & Canter / lope (three-beat asymmetric gait, $\sim$2.5-3.5 m/s) & \texttt{dog.py}:\texttt{canter} & \cite{coros2011locomotion} \\
5 & quadruped & gallop & Gallop (transverse; hind-hind then fore-fore, one gathered flight, $\sim$3.5-5.5 m/s) & \texttt{dog.py}:\texttt{gallop} & \cite{coros2011locomotion} \\
6 & quadruped & rotary\_gallop & Rotary gallop (dog / cheetah top speed; footfalls go around the body, two flights, $\sim$6 m/s) & \texttt{dog.py}:\texttt{gallop\_rotary} & \cite{coros2011locomotion} \\
7 & quadruped & bound & Bound (hinds together, fores together, two flights; puppy / rabbit at play, $\sim$2-4 m/s) & \texttt{dog.py}:\texttt{bound} & \cite{coros2011locomotion,hildebrand1977analysis,alexander1984gaits} \\
8 & quadruped & half\_bound & Half-bound (hinds together, fores staggered; squirrel / rabbit / puppy, $\sim$2-4 m/s) & \texttt{dog.py}:\texttt{half\_bound} & \cite{coros2011locomotion,hildebrand1977analysis,alexander1984gaits} \\
9 & quadruped & gallop\_transition & Speeding up to / slowing from a gallop (or bound): walk $\to$ trot $\to$ canter $\to$ gallop chain & \texttt{dog.py}:\texttt{gallop\_transition} & \cite{coros2011locomotion} \\
10 & quadruped & walk\_turn & Walking along a curve / turning while walking (follow-the-leader steering) & \texttt{dog.py}:\texttt{walk\_turn} & \cite{coros2011locomotion} \\
11 & quadruped & jump\_onto & Jump UP onto a raised surface (couch, chair, table, counter, bed, ledge) & \texttt{dog.py}:\texttt{jump\_onto} & \cite{coros2011locomotion} \\
12 & quadruped & jump\_off & Jump DOWN off a raised surface to the floor & \texttt{dog.py}:\texttt{jump\_off} & \cite{coros2011locomotion} \\
13 & quadruped & pace & Pace (lateral couplets: same-side legs together, rocking side to side; camel / giraffe / pacer) & \texttt{dog.py}:\texttt{pace} & \cite{coros2011locomotion,hildebrand1965symmetrical,hildebrand1976analysis,cartmill2002support,renders2022laterally,robilliard2007gait} \\
14 & quadruped & amble & Amble / tolt / rack / singlefoot (fast four-beat lateral-sequence gait, never airborne) & \texttt{dog.py}:\texttt{amble} & \cite{coros2011locomotion,hildebrand1965symmetrical,hildebrand1976analysis,cartmill2002support,robilliard2007gait,renders2022laterally} \\
15 & quadruped & ds\_walk & Diagonal-sequence walk (primate-style: hind paw followed by the opposite fore paw) & \texttt{dog.py}:\texttt{ds\_walk} & \cite{coros2011locomotion,hildebrand1965symmetrical,hildebrand1976analysis,cartmill2002support,miller2019limb} \\
16 & quadruped & sit & Sit down from standing (rump and hocks to the ground) & \texttt{dog.py}:\texttt{sit} & \cite{coros2011locomotion,yoshikawa2023kinematic} \\
17 & quadruped & stand\_from\_sit & Stand up from a sit (hind joints extend hip $\to$ stifle $\to$ hock) & \texttt{dog.py}:\texttt{stand\_from\_sit} & \cite{coros2011locomotion,ellis2018limb} \\
18 & quadruped & lie\_down & Lie down from standing into a sternal `down' (front end first) & \texttt{dog.py}:\texttt{lie\_down} & \cite{coros2011locomotion,ellis2018limb,lidfors1989use} \\
19 & quadruped & stand\_from\_lie & Get up from lying (sternal) to standing (Ellis et al. 2018 greyhound rise) & \texttt{dog.py}:\texttt{stand\_from\_lie} & \cite{coros2011locomotion,ellis2018limb} \\
20 & quadruped & play\_bow & Play bow (forequarters down, rump up, tail wagging) and back up & \texttt{dog.py}:\texttt{play\_bow} & \cite{coros2011locomotion,bekoff1977social} \\
21 & quadruped & rear\_up & Rear up on the hind legs (forepaws tucked), hold, drop back & \texttt{dog.py}:\texttt{rear\_up} & \cite{coros2011locomotion} \\
22 & quadruped & kneel\_front & Front-first kneel on the carpi, lie down, rise hind-first (cattle / camel style) & \texttt{dog.py}:\texttt{kneel\_front} & \cite{coros2011locomotion,lidfors1989use} \\
23 & quadruped & paw\_at & Paw / tap at a target with one forepaw on three legs & \texttt{dog.py}:\texttt{paw\_at} & \cite{coros2011locomotion,flash1985coordination} \\
24 & quadruped & dig & Dig with alternating forepaws & \texttt{dog.py}:\texttt{dig} & \cite{coros2011locomotion} \\
25 & quadruped & scratch & Scratch the neck with a hind leg on three legs & \texttt{dog.py}:\texttt{scratch} & \cite{coros2011locomotion,berridge1987natural} \\
26 & quadruped & shake & Wet-dog shake (roll oscillation head $\to$ tail) & \texttt{dog.py}:\texttt{shake} & \cite{coros2011locomotion,dickerson2012wet} \\
\midrule
27 & human & walk & Walk (bipedal heel-toe walk, $\sim$0.5-2 m/s) & \texttt{human.py}:\texttt{walk} & \cite{girard1985computational,boulic1990global,winter2009biomechanics} \\
28 & human & run & Run / jog (bipedal running with a flight phase, $\sim$2-6 m/s) & \texttt{human.py}:\texttt{run} & \cite{girard1985computational,novacheck1998biomechanics,cavanagh1989stride,weyand2000faster,winter2009biomechanics} \\
29 & human & walk\_run\_transition & Speeding up / slowing down: walk $\leftrightarrow$ run transition (switch at Froude $\sim$0.5) & \texttt{human.py}:\texttt{walk\_run\_transition} & \cite{girard1985computational,boulic1990global,novacheck1998biomechanics,alexander1989optimization,hreljac1993preferred} \\
30 & human & walk\_turn & Walking along a curve / turning while walking (lean in, head leads, footholds follow the path) & \texttt{human.py}:\texttt{walk\_turn} & \cite{girard1985computational,boulic1990global,grasso1998eye} \\
31 & human & run\_turn & Running along a curve / turning while running (lean in, head leads, footholds follow the path) & \texttt{human.py}:\texttt{run\_turn} & \cite{girard1985computational,novacheck1998biomechanics,cavanagh1989stride,weyand2000faster,grasso1998eye} \\
32 & human & jump\_onto & Two-footed jump UP onto a box / step / ledge (approach, arm swing, triple extension, land on the balls) & \texttt{human.py}:\texttt{jump\_onto} & \cite{girard1985computational,bobbert1988coordination,lees2004understanding} \\
33 & human & jump\_off & Jump / step DOWN off a box, step or ledge (land on the balls of the feet, absorb with knees and hips) & \texttt{human.py}:\texttt{jump\_off} & \cite{girard1985computational,bobbert1988coordination,lees2004understanding} \\
34 & human & hop & Standing two-footed hop / broad jump on level ground & \texttt{human.py}:\texttt{hop} & \cite{girard1985computational,bobbert1988coordination,lees2004understanding} \\
\midrule
35 & dinosaur & walk & Walk (theropod / raptor: horizontal trunk, tail counterbalance, steady head) & \texttt{raptor.py}:\texttt{walk} & \cite{girard1985computational,alexander1976estimates,gatesy1991bipedal,ostrom2019osteology,paul1988predatory} \\
36 & dinosaur & run & Run (theropod / raptor sprint: grounded $\to$ aerial run, $\sim$3-8 m/s at 0.85 m hip height) & \texttt{raptor.py}:\texttt{run} & \cite{girard1985computational,alexander1976estimates,gatesy1991bipedal,ostrom2019osteology,paul1988predatory} \\
37 & dinosaur & walk\_run\_transition & Walk $\to$ sprint $\to$ walk speed ramp (theropod / raptor, continuous gait change) & \texttt{raptor.py}:\texttt{walk\_run\_transition} & \cite{girard1985computational,alexander1976estimates,gatesy1991bipedal,ostrom2019osteology,paul1988predatory} \\
38 & dinosaur & walk\_turn & Walking turns (theropod / raptor: square / circle, head leads, tail follows the path) & \texttt{raptor.py}:\texttt{walk\_turn} & \cite{girard1985computational,alexander1976estimates,gatesy1991bipedal,ostrom2019osteology,paul1988predatory} \\
39 & dinosaur & run\_turn & Running turns (theropod / raptor slalom at speed, lean in, tail counterbalance) & \texttt{raptor.py}:\texttt{run\_turn} & \cite{girard1985computational,alexander1976estimates,gatesy1991bipedal,ostrom2019osteology,paul1988predatory} \\
40 & dinosaur & jump\_onto & Leap up onto a rock / box (theropod / raptor: crouch, two-legged leap, tail counterbalance) & \texttt{raptor.py}:\texttt{jump\_onto} & \cite{girard1985computational,alexander1976estimates,gatesy1991bipedal,ostrom2019osteology,paul1988predatory,earls2000kinematics} \\
41 & dinosaur & jump\_off & Leap down off a rock / box (theropod / raptor: two-legged drop, tail counterbalance) & \texttt{raptor.py}:\texttt{jump\_off} & \cite{girard1985computational,alexander1976estimates,gatesy1991bipedal,ostrom2019osteology,paul1988predatory,earls2000kinematics} \\
\midrule
42 & bird & walk & Walk with head bob (bird, $\sim$0.15-0.6 m/s pigeon; hold-and-thrust head, alternating feet) & \texttt{pigeon.py}:\texttt{walk} & \cite{girard1985computational,dunlap1930head,frost1978optokinetic,troje2000head,alexander1976estimates,gatesy1991bipedal} \\
43 & bird & run & Run / scurry (bird: grounded run $\to$ aerial run, $\sim$1-2 m/s pigeon, softened head bob) & \texttt{pigeon.py}:\texttt{run} & \cite{girard1985computational,dunlap1930head,frost1978optokinetic,troje2000head,alexander1976estimates,gatesy1991bipedal} \\
44 & bird & walk\_run\_transition & Walk $\to$ run $\to$ walk speed ramp (bird: head bob fades at speed, grounded run in between) & \texttt{pigeon.py}:\texttt{walk\_run\_transition} & \cite{girard1985computational,dunlap1930head,frost1978optokinetic,troje2000head,alexander1976estimates,gatesy1991bipedal} \\
45 & bird & walk\_turn & Walking turns (bird: square / circle / zigzag at a walk, head leads the turn) & \texttt{pigeon.py}:\texttt{walk\_turn} & \cite{girard1985computational,dunlap1930head,frost1978optokinetic,troje2000head,alexander1976estimates,gatesy1991bipedal} \\
46 & bird & run\_turn & Running turns (bird: slalom / circle at a run, lean into the turn) & \texttt{pigeon.py}:\texttt{run\_turn} & \cite{girard1985computational,dunlap1930head,frost1978optokinetic,troje2000head,alexander1976estimates,gatesy1991bipedal} \\
47 & bird & hop & Two-footed hopping gait (small bird: sparrow / robin / magpie; both feet together) & \texttt{pigeon.py}:\texttt{hop} & \cite{girard1985computational,dunlap1930head,frost1978optokinetic,troje2000head,alexander1976estimates,gatesy1991bipedal,earls2000kinematics} \\
48 & bird & jump\_onto & Hop up onto a ledge / box (bird: two-footed jump with a wing flick) & \texttt{pigeon.py}:\texttt{jump\_onto} & \cite{girard1985computational,dunlap1930head,frost1978optokinetic,troje2000head,alexander1976estimates,gatesy1991bipedal,earls2000kinematics} \\
49 & bird & jump\_off & Hop down off a ledge / box (bird: two-footed drop, wings flick for balance) & \texttt{pigeon.py}:\texttt{jump\_off} & \cite{girard1985computational,dunlap1930head,frost1978optokinetic,troje2000head,alexander1976estimates,gatesy1991bipedal,earls2000kinematics} \\
50 & bird & flap\_flight & Flapping flight, cruise (steady level wingbeats) & \texttt{pigeon.py}:\texttt{flap\_flight} & \cite{tan2011articulated,tobalske1996flight,pennycuick1996wingbeat} \\
51 & bird & flap\_slow & Slow flapping flight (steep body, big flexed-upstroke beats, tail fanned) & \texttt{pigeon.py}:\texttt{flap\_slow} & \cite{tan2011articulated,tobalske1996flight,pennycuick1996wingbeat} \\
52 & bird & flap\_fast & Fast flapping flight (level body, shallow extended-wing beats, tail closed) & \texttt{pigeon.py}:\texttt{flap\_fast} & \cite{tan2011articulated,tobalske1996flight,pennycuick1996wingbeat} \\
53 & bird & hover & Hover / flutter in place (brief pigeon hover, near-vertical body) & \texttt{pigeon.py}:\texttt{hover} & \cite{tan2011articulated,tobalske1996flight,pennycuick1996wingbeat} \\
54 & bird & flight\_turn & Banked turn in flight (circle, slalom, curve) & \texttt{pigeon.py}:\texttt{flight\_turn} & \cite{tan2011articulated,tobalske1996flight,pennycuick1996wingbeat} \\
55 & bird & glide & Glide and flap-glide (wings spread and still; bursts of beats between glides) & \texttt{pigeon.py}:\texttt{glide} & \cite{tan2011articulated,tobalske1996flight,pennycuick1996wingbeat} \\
56 & bird & takeoff & Take off from the ground or a perch (crouch, leg jump, powerful beats, climb) & \texttt{pigeon.py}:\texttt{takeoff} & \cite{tan2011articulated,berg2010wing,tobalske1996flight} \\
57 & bird & land & Land on a perch / post / branch or on the ground (approach, flare, braking beats, touchdown, fold) & \texttt{pigeon.py}:\texttt{land} & \cite{tan2011articulated,berg2010wing,tobalske1996flight} \\
\midrule
58 & bat & flap\_flight & Bat cruising flapping flight (wings fold on every upstroke) & \texttt{bat.py}:\texttt{flap\_flight} & \cite{tan2011articulated,flash1985coordination,riskin2008quantifying,wolf2010kinematics,hubel2010wake,norberg2006wing,hedenstrom2007bat,norberg1976aerodynamics} \\
59 & bat & flap\_slow & Bat slow flight / fluttering (steep stroke plane, tip-reversal upstroke) & \texttt{bat.py}:\texttt{flap\_slow} & \cite{tan2011articulated,flash1985coordination,riskin2008quantifying,wolf2010kinematics,hubel2010wake,norberg2006wing,hedenstrom2007bat,norberg1976aerodynamics} \\
60 & bat & flap\_fast & Bat fast flight and speed changes (flatter stroke, less nose-up) & \texttt{bat.py}:\texttt{flap\_fast} & \cite{tan2011articulated,flash1985coordination,riskin2008quantifying,wolf2010kinematics,hubel2010wake,norberg2006wing,hedenstrom2007bat,norberg1976aerodynamics} \\
61 & bat & flight\_turn & Bat banked turn (slow tight circle and fast wide circle) & \texttt{bat.py}:\texttt{flight\_turn} & \cite{tan2011articulated,flash1985coordination,riskin2008quantifying,wolf2010kinematics,hubel2010wake,norberg2006wing,hedenstrom2007bat,norberg1976aerodynamics} \\
62 & bat & takeoff & Bat take-off from an upside-down roost (release, drop, open wings, flap away) & \texttt{bat.py}:\texttt{takeoff} & \cite{tan2011articulated,flash1985coordination,hedenstrom2015bat,riskin2009bats} \\
63 & bat & land & Bat landing to hang upside down under a beam (pitch-up flip, grip with the feet, swing) & \texttt{bat.py}:\texttt{land} & \cite{tan2011articulated,flash1985coordination,riskin2009bats} \\
\midrule
64 & insect & hover & Bee hovering (horizontal stroke plane, wing flip at each reversal) & \texttt{bumblebee.py}:\texttt{hover} & \cite{tan2011articulated,ellington1984aerodynamics,dickinson1999wing,dudley1990mechanics} \\
65 & insect & flap\_flight & Bee forward flight and speed-up (stroke plane tilts, body levels) & \texttt{bumblebee.py}:\texttt{flap\_flight} & \cite{tan2011articulated,ellington1984aerodynamics,dickinson1999wing,dudley1990mechanics} \\
66 & insect & flight\_turn & Fly turning: 90-degree body saccades (and banked turns when fast) & \texttt{housefly.py}:\texttt{flight\_turn} & \cite{tan2011articulated,flash1985coordination,fry2003aerodynamics} \\
67 & insect & takeoff & Insect take-off from a surface (legs jump first, then the wings start) & \texttt{bumblebee.py}:\texttt{takeoff} & \cite{tan2011articulated,flash1985coordination,card2008performance} \\
68 & insect & land & Bee landing on a surface (grazing approach, legs forward, wings stop) & \texttt{bumblebee.py}:\texttt{land} & \cite{tan2011articulated,flash1985coordination,srinivasan2000honeybees,evangelista2010moment} \\
69 & insect & flap\_flight & Dragonfly hover and forward flight (two independent wing pairs) & \texttt{dragonfly.py}:\texttt{flap\_flight} & \cite{tan2011articulated,norberg1975hovering,wang2007effect,alexander1984unusual,wakeling1997dragonfly} \\
70 & insect & flap\_flight & Butterfly / moth flapping flight (slow, huge-amplitude strokes) & \texttt{butterfly.py}:\texttt{flap\_flight} & \cite{tan2011articulated,dudley1990biomechanics,srygley2002unconventional} \\
\midrule
71 & swimmer & swim & Fish swimming / cruising (carangiform: trout, salmon, goldfish, koi, carp) & \texttt{trout.py}:\texttt{swim} & \cite{tan2011articulated,lighthill1960note,videler1993fish,videler1984fast,bainbridge1958speed} \\
72 & swimmer & swim\_fast & Fast / burst swimming (fish swims quickly, sprints, chases) & \texttt{trout.py}:\texttt{swim\_fast} & \cite{tan2011articulated,lighthill1960note,videler1993fish,videler1984fast,bainbridge1958speed} \\
73 & swimmer & swim\_speed\_change & Fish speeding up and slowing down while swimming & \texttt{trout.py}:\texttt{swim\_speed\_change} & \cite{tan2011articulated,lighthill1960note,videler1993fish,videler1984fast,bainbridge1958speed} \\
74 & swimmer & swim\_turn & Fish turning while swimming (circle, slalom, curve, U-turn) & \texttt{trout.py}:\texttt{swim\_turn} & \cite{tan2011articulated,lighthill1960note,videler1993fish,videler1984fast,bainbridge1958speed} \\
75 & swimmer & dart & Fish darting away: C-start escape, burst and coast (startled fish) & \texttt{trout.py}:\texttt{dart} & \cite{tan2011articulated,lighthill1960note,videler1993fish,videler1984fast,bainbridge1958speed,domenici1997kinematics} \\
76 & swimmer & dart & Eel darting away: C-start escape (anguilliform), burst and coast & \texttt{eel.py}:\texttt{dart} & \cite{tan2011articulated,lighthill1960note,videler1993fish,tytell2004hydrodynamics,gillis1996undulatory,domenici1997kinematics} \\
77 & swimmer & glide & Fish burst-and-coast swimming (beat, then glide with a straight body) & \texttt{trout.py}:\texttt{glide} & \cite{tan2011articulated,lighthill1960note,videler1993fish,videler1984fast,bainbridge1958speed} \\
78 & swimmer & swim & Eel / snake-like swimming (anguilliform: whole-body wave) & \texttt{eel.py}:\texttt{swim} & \cite{tan2011articulated,lighthill1960note,videler1993fish,tytell2004hydrodynamics,gillis1996undulatory} \\
79 & swimmer & swim & Shark / tuna-like swimming (stiff front, tall tail, slow powerful beats) & \texttt{shark.py}:\texttt{swim} & \cite{tan2011articulated,lighthill1960note,videler1993fish,taylor2003flying,bainbridge1958speed} \\
80 & swimmer & swim & Dolphin / whale swimming (cetacean: vertical fluke stroke) & \texttt{dolphin.py}:\texttt{swim} & \cite{tan2011articulated,lighthill1960note,videler1993fish,fish1991dolphin} \\
81 & swimmer & swim & Stingray swimming (rajiform: waves ripple along the fin margins) & \texttt{ray.py}:\texttt{swim} & \cite{tan2011articulated,lighthill1960note,videler1993fish,rosenberger2001pectoral} \\
82 & swimmer & swim & Manta ray swimming (mobuliform: slow wing-like flapping) & \texttt{manta.py}:\texttt{swim} & \cite{tan2011articulated,lighthill1960note,videler1993fish,rosenberger2001pectoral} \\
83 & swimmer & glide & Ray / manta fly-and-glide (ripple or flap, then glide on flat fins) & \texttt{ray.py}:\texttt{glide} & \cite{tan2011articulated,lighthill1960note,videler1993fish,rosenberger2001pectoral} \\
\midrule
84 & ungulate & walk & Horse walk (four-beat lateral sequence LH-LF-RH-RF, hooves, carpus folds apex-forward, stiff back) & \texttt{horse.py}:\texttt{walk} & \cite{coros2011locomotion,robilliard2007gait} \\
85 & ungulate & trot & Horse trot (two-beat diagonal pairs, suspension, high carpal fold, stiff back) & \texttt{horse.py}:\texttt{trot} & \cite{coros2011locomotion,robilliard2007gait,clayton2004three} \\
86 & ungulate & canter & Horse canter, left lead (three-beat RH $\to$ LH+RF $\to$ LF $\to$ suspension, rocking trunk, stiff back) & \texttt{horse.py}:\texttt{canter} & \cite{coros2011locomotion,robilliard2007gait,stGeorge2023canter,faber2000basic,faber2001basic,faber2001three} \\
87 & ungulate & gallop & Horse transverse gallop, left lead (four-beat RH $\to$ LH $\to$ RF $\to$ LF $\to$ long aerial phase) & \texttt{horse.py}:\texttt{gallop} & \cite{coros2011locomotion,witte2006effect,robilliard2007gait} \\
88 & ungulate & tolt & Icelandic tolt / rack (fast four-beat lateral-sequence gait, never airborne, high front action) & \texttt{horse.py}:\texttt{tolt} & \cite{coros2011locomotion,robilliard2007gait,renders2022laterally} \\
89 & ungulate & pace & Horse pace (lateral couplets: same-side legs together, rocking side to side, short suspension) & \texttt{horse.py}:\texttt{pace} & \cite{coros2011locomotion,robilliard2007gait,renders2022laterally} \\
90 & ungulate & walk & Giraffe walk (lateral-sequence 70:14, NOT a pace; long slow strides, neck pumping with a lag) & \texttt{giraffe.py}:\texttt{walk} & \cite{coros2011locomotion,basu2019locomotor,vansittert2015scaling} \\
91 & ungulate & gallop & Giraffe rotary gallop (grounded, RH $\to$ LH $\to$ LF $\to$ RF; giraffes never trot, canter or pace) & \texttt{giraffe.py}:\texttt{gallop} & \cite{coros2011locomotion,basu2019running,vansittert2015scaling} \\
\midrule
92 & sprawling & walk & Salamander walking (sprawling walking trot, S-shaped standing body wave, nodes at the girdles) & \texttt{salamander.py}:\texttt{walk} & \cite{ijspeert2007swimming,karakasiliotis2016cineradiography,nyakatura2019reverse} \\
93 & sprawling & walk\_turn & Salamander turning while walking (standing wave + spine bent into the curve, inner feet shorter strides) & \texttt{salamander.py}:\texttt{walk\_turn} & \cite{ijspeert2007swimming} \\
94 & sprawling & swim & Salamander swimming (travelling body wave head $\to$ tail, legs folded back) & \texttt{salamander.py}:\texttt{swim} & \cite{ijspeert2007swimming,karakasiliotis2016cineradiography} \\
95 & sprawling & walk & Lizard walking trot (sprawling, standing body wave with nodes at the girdles, small travelling part) & \texttt{lizard.py}:\texttt{walk} & \cite{chong2022coordinating,nyakatura2019reverse,reilly1997sprawling} \\
96 & sprawling & high\_walk & Crocodile / alligator high walk (femur $\sim$55 deg below horizontal, belly lifted, near-trot) & \texttt{crocodile.py}:\texttt{high\_walk} & \cite{reilly1998locomotion,nyakatura2019reverse} \\
\midrule
97 & snake & slither & Snake slithering (lateral undulation: corn / milk / garter snake, S-curves) & \texttt{milksnake.py}:\texttt{slither} & \cite{hu2009mechanics} \\
98 & snake & slither\_fast & Snake slithering faster / speeding up (undulation frequency rises) & \texttt{milksnake.py}:\texttt{slither\_fast} & \cite{hu2009mechanics} \\
99 & snake & slither\_turn & Snake turning while slithering (curving path, U-turn, circling) & \texttt{milksnake.py}:\texttt{slither\_turn} & \cite{hu2009mechanics,hirose1993biologically} \\
100 & snake & sidewind & Snake sidewinding (sidewinder rattlesnake on sand: parallel diagonal tracks) & \texttt{sidewinder.py}:\texttt{sidewind} & \cite{marvi2014sidewinding} \\
101 & snake & sidewind\_turn & Sidewinding snake turning (gradual turn or sharp reversal) & \texttt{sidewinder.py}:\texttt{sidewind\_turn} & \cite{marvi2014sidewinding,astley2015modulation} \\
\midrule
102 & brachiator & continuous\_contact & Continuous-contact brachiation (slow hand-over-hand arm swinging, one hand always on) & \texttt{gibbon.py}:\texttt{continuous\_contact} & \cite{bertram1999point,usherwood2003understanding,zihlman2011anatomical} \\
103 & brachiator & ricochetal & Ricochetal brachiation (fast arm swinging with a flight phase between handholds) & \texttt{gibbon.py}:\texttt{ricochetal} & \cite{bertram1999point,usherwood2003understanding,zihlman2011anatomical} \\
104 & brachiator & gait\_transition & Brachiation speeding up over wider handholds (continuous contact $\to$ ricochetal) & \texttt{gibbon.py}:\texttt{gait\_transition} & \cite{bertram1999point,usherwood2003understanding,zihlman2011anatomical} \\
\midrule
105 & hexapod & crawl & Insect walk, slow (hexapod: metachronal wave gait, one leg lifted at a time) & \texttt{ant.py}:\texttt{crawl} & \cite{girard1985computational,wilson1966insect,schilling2013walknet} \\
106 & hexapod & scurry & Insect scurry / run (hexapod: alternating tripod, L1 R2 L3 vs R1 L2 R3) & \texttt{ant.py}:\texttt{scurry} & \cite{girard1985computational,wilson1966insect,schilling2013walknet} \\
107 & hexapod & crawl\_speed\_change & Insect speeding up / slowing down (wave gait $\to$ tripod continuum, one rule) & \texttt{ant.py}:\texttt{crawl\_speed\_change} & \cite{girard1985computational,wilson1966insect,schilling2013walknet} \\
108 & hexapod & crawl\_turn & Insect turning (hexapod on a curve: inner legs take shorter strides) & \texttt{ant.py}:\texttt{crawl\_turn} & \cite{girard1985computational,wilson1966insect,schilling2013walknet} \\
\midrule
109 & arachnid & crawl & Spider walk (octopod: alternating tetrapod L1 R2 L3 R4 / R1 L2 R3 L4) & \texttt{spider.py}:\texttt{crawl} & \cite{girard1985computational,wilson1967stepping} \\
110 & arachnid & crawl\_turn & Spider turning (alternating tetrapod on a curve: inner legs shorter strides) & \texttt{spider.py}:\texttt{crawl\_turn} & \cite{girard1985computational,wilson1967stepping} \\
111 & arachnid & feel\_crawl & Spider creeping with the front legs raised as feelers (6 legs walk, legs I probe) & \texttt{spider.py}:\texttt{feel\_crawl} & \cite{girard1985computational,wilson1967stepping} \\
\midrule
112 & crab & sidle & Crab walking sideways (leading legs pull, trailing legs push; alternating tetrapod) & \texttt{crab.py}:\texttt{sidle} & \cite{girard1985computational,blickhan1987locomotion,barnes1975leg,burrows1973mechanism,pfeiffenberger2021autotomy} \\
113 & crab & sidle\_fast & Crab scuttling sideways fast (rear pair lifted, tripods of the other legs) & \texttt{crab.py}:\texttt{sidle\_fast} & \cite{girard1985computational,blickhan1987locomotion,barnes1975leg,burrows1973mechanism,pfeiffenberger2021autotomy} \\
114 & crab & crawl\_forward & Crab walking forward, slowly (short fore-aft strokes, alternating tetrapod) & \texttt{crab.py}:\texttt{crawl\_forward} & \cite{girard1985computational,blickhan1987locomotion,barnes1975leg,burrows1973mechanism,pfeiffenberger2021autotomy} \\

\end{longtable}
\end{small}

\clearpage
\section{Complete Benchmark Manifest}
\label{sec:supp-benchmark-manifest}

Table~\ref{tab:benchmark_manifest} lists the initial motion prompt, annotated subparts, and successive edit instructions of each of the 42 tasks. Each edit specifies its type and target clip duration.

{\footnotesize
\setlength{\LTcapwidth}{\linewidth}
\begin{longtable}{@{}p{0.13\linewidth}p{0.84\linewidth}@{}}
\caption{Complete ComplexMotionIndoors task list: 42 tasks (one MIT Indoor test photograph each), the initial prompt, its annotated motion subparts, and the three successive edit instructions (axis; change in clip length in frames at 24\,fps). The quadcopter drone task has no edit chain.}\label{tab:benchmark_manifest}\\
\toprule \multicolumn{2}{@{}l}{\textbf{Task}} \\ \midrule \endfirsthead
\multicolumn{2}{@{}l}{\textit{(continued)}} \\ \toprule \endhead
\bottomrule \endfoot
\textbf{T01} & \textbf{restaurant serving robot} in \textit{airport inside} 192 frames \\*
Prompt & From the floor in front of the nearest round white table, the serving robot slips right between it and the brown leather armchairs on the right, curves left to stop at the second white table further in and spin its head a full circle, then rolls back between the left armchairs and the nearest table and reverses in a slow wide arc to park facing it. \\*
Subparts & (1) starts on the floor in front of the nearest round white table (2) slips right between that table and the brown leather armchairs on the right (3) curves left to the second round white table further in (4) stops beside it and spins its head a full circle (5) rolls back toward the camera between the brown leather armchairs on the left and the nearest table (6) reverses in a slow wide arc to park facing the nearest table \\*
Edit 1 & [repetition; +48 fr; 192$\rightarrow$240] Spin the head 3 full circles instead of 1. \\*
Edit 2 & [tempo; $\times$0.75 speed; 240$\rightarrow$320] Play the whole motion at 0.75$\times$ speed. \\*
Edit 3 & [spatial target; same length; 320$\rightarrow$320] Park beside the left armchairs facing the camera, instead of facing the nearest table. \\
\midrule
\textbf{T02} & \textbf{robot mop-bucket} in \textit{bakery} 216 frames \\*
Prompt & From the glossy foreground floor, the yellow robot mop-bucket arcs left to the tiered bread stand and scrubs along its dark base in two slow side-to-side sweeps. It rolls to the visible left end of the cake case's grey stone base and curves behind an opaque base panel until the bucket body is mostly hidden for two seconds, with its handle allowed to show. It reverses around the same end into full view, parks against the front of that panel, and presses its wringer lever down. \\*
Subparts & (1) starts on the glossy floor in the center foreground (2) arcs left to the tiered wooden bread stand (3) scrubs along the stand's dark base in two slow side-to-side sweeps (4) rolls around the visible left end of an opaque grey cake-case base panel (5) holds with most of the bucket body hidden behind the stone panel for two seconds (6) reverses around the same end into full view and parks against the panel's front (7) presses its wringer lever down \\*
Edit 1 & [amplitude; same length; 216$\rightarrow$216] Make each scrubbing sweep along the bread stand's base twice as wide. \\*
Edit 2 & [spatial target; same length; 216$\rightarrow$216] Park against the front of the tiered bread stand instead of the cake case, and press the wringer lever there. \\*
Edit 3 & [repetition; +24 fr; 216$\rightarrow$240] Press the wringer lever down 3 times. \\
\midrule
\textbf{T03} & \textbf{octopus} in \textit{bar} 216 frames \\*
Prompt & Sprawled on the red brick floor in the near foreground, in front of the rattan stool just left of centre, the octopus slithers to the stool, hauls itself up its legs onto the cushioned seat, drags itself onto the dark-wood countertop, crawls right to the two black speakers, rises beside them waving four arms overhead, shuffles back to the front edge and pours itself down the tiled counter front, then flows back across the brick floor toward the camera. \\*
Subparts & (1) starts sprawled on the red brick floor in the near foreground, in front of the rattan bar stool just left of centre (2) slithers to the stool, wraps its arms around the stool's legs and hauls itself up onto the cushioned seat (3) stretches its front arms onto the bar and drags its whole body up onto the dark-wood countertop (4) crawls right along the countertop until it reaches the two black speakers (5) rises tall beside the speakers and waves four arms high over its head (6) shuffles back to the counter's front edge and pours itself down the tiled counter front onto the brick floor (7) flows back across the brick floor toward the camera \\*
Edit 1 & [repetition; +48 fr; 216$\rightarrow$264] Wave the four arms overhead in three separate bursts by the speakers, sinking low between bursts. \\*
Edit 2 & [tempo; $\times$1.35 speed; 264$\rightarrow$196] Play the whole clip at 1.35$\times$ speed. \\*
Edit 3 & [occlusion path; same length; 196$\rightarrow$196] On the way back to the camera, thread behind the rattan stool's legs so they partly hide the octopus. \\
\midrule
\textbf{T04} & \textbf{raccoon} in \textit{bedroom} 192 frames \\*
Prompt & The raccoon starts on the carpet in the near foreground in front of the small yellow round table, clambers onto the blue seat of the little wooden chair on the table's left, hops up onto the yellow tabletop, spins after its ringed tail twice, then leaps across onto the twin bed with the turquoise blanket behind the table and curls up in a tight ball, tail wrapped over its nose. \\*
Subparts & (1) starts on the carpet in the near foreground in front of the small yellow round table (2) clambers onto the blue seat of the little wooden chair on the table's left (3) hops up onto the yellow tabletop (4) spins after its ringed tail twice (5) leaps across onto the twin bed with the turquoise blanket behind the table (6) curls up in a tight ball on the blanket, tail wrapped over its nose \\*
Edit 1 & [amplitude; same length; 192$\rightarrow$192] Make the tail-chasing spins wide circles that swing out to the rim of the yellow tabletop. \\*
Edit 2 & [spatial target; same length; 192$\rightarrow$192] Curl up on the blue seat of the little wooden chair rather than leaping onto the bed. \\*
Edit 3 & [added action; +24 fr; 192$\rightarrow$216] Before curling up on the chair seat, stand on its hind legs and peer over at the twin bed. \\
\midrule
\textbf{T05} & \textbf{tabby cat} in \textit{casino} 168 frames \\*
Prompt & Crouched on the floor beside the nearest maroon-cushioned stool on the right, the tabby cat springs onto the stool's seat, leaps up onto the button ledge of the rightmost slot machine, rises on its hind legs to paw at the glowing screen twice, then drops back to the floor in a single jump. \\*
Subparts & (1) crouches on the floor beside the nearest maroon-cushioned stool on the right (2) springs onto the stool's seat (3) leaps up onto the button ledge of the rightmost slot machine (4) rises on its hind legs to paw at the glowing screen twice (5) drops back to the floor in a single jump \\*
Edit 1 & [amplitude; same length; 168$\rightarrow$168] Rise on the hind legs only half as high. \\*
Edit 2 & [added action; +48 fr; 168$\rightarrow$216] After landing on the floor, jump back onto the stool's seat and sit facing the camera. \\*
Edit 3 & [tempo; $\times$1.4 speed; 216$\rightarrow$154] Play the whole motion 1.4$\times$ faster. \\
\midrule
\textbf{T06} & \textbf{small humanoid toy robot} in \textit{children room} 192 frames \\*
Prompt & The small humanoid toy robot stands on the floor beside the white play table's visible near-right leg and pumps both arms overhead three times. The camera pans gently toward the table entry as the robot crouches and walks beneath an opaque section of the tabletop and front apron, then holds while its head and torso are hidden for two seconds, with feet allowed to remain visible. The camera pans back toward the leg as the robot reverses out and stands upright. It drops into a deep squat and performs a forward roll on the clear foreground floor while the camera follows with a small, smooth pan. \\*
Subparts & (1) stands on the floor beside the white play table's visible near-right leg (2) pumps both arms overhead three times (3) crouches and walks beneath an opaque section of the tabletop and front apron as the camera pans gently toward the entry (4) holds with its head and torso hidden for two seconds while the camera holds still; feet may remain visible (5) reverses into full view beside the same leg and stands upright as the camera pans back toward the leg (6) drops into a deep squat and performs a forward roll on the clear foreground floor as the camera follows with a small, smooth pan \\*
Edit 1 & [repetition; +48 fr; 192$\rightarrow$240] Do the forward roll 3 times in a row instead of once. \\*
Edit 2 & [tempo; $\times$1.25 speed; 240$\rightarrow$192] Run the whole clip at 1.25$\times$ speed. \\*
Edit 3 & [added action; +24 fr; 192$\rightarrow$216] After the last roll, stand up, turn to face the white play table and point one arm at it. \\
\midrule
\textbf{T07} & \textbf{large pedestal fan} in \textit{classroom} 192 frames \\*
Prompt & Beside the nearest long table on the right, the full-size pedestal fan spins its blades and sweeps its large cage left and right twice along the table's near edge. It tilts down until the lower cage rim stops just in front of the nearest black chair back, pauses, then tilts upright, centers its head and stops its blades. \\*
Subparts & (1) starts on the floor beside the nearest long table on the right, facing the nearest black chair back, with its blades stopped (2) starts its blades spinning while keeping its pedestal fixed (3) sweeps its large cage left and right twice along the table's near edge (4) tilts its head down until the lower cage rim stops just in front of the nearest black chair back (5) pauses for two seconds, then tilts back upright and centers its head (6) slows its blades to a complete stop \\*
Edit 1 & [amplitude; same length; 192$\rightarrow$192] Sweep the cage only half as far to each side. \\*
Edit 2 & [repetition; +24 fr; 192$\rightarrow$216] Sweep left and right 3 times instead of twice. \\*
Edit 3 & [added action; same length; 216$\rightarrow$216] Finish with the fan head turned to face the projection screen instead of centered. \\
\midrule
\textbf{T08} & \textbf{motorized folding stepladder} in \textit{cloister} 216 frames \\*
Prompt & Folded on the open stone floor beside the nearest broad masonry pier, the motorized stepladder spreads into an A shape and locks its braces. It raises its upper tray to the existing low stone coping, slides the tray forward until its nose rests on the coping's top edge, then retracts and lowers the tray and folds closed. Still folded, it shuffles around the pier's visible outer edge until the broad opaque stone face hides most of both ladder frames for two seconds, then reverses around that same edge into view. \\*
Subparts & (1) starts folded on the open stone floor beside the nearest broad masonry pier (2) spreads into an A shape and locks its braces (3) raises the upper tray and slides its nose onto the existing low stone coping's top edge (4) retracts and lowers the tray, releases the braces and folds closed (5) shuffles around the pier's visible outer edge (6) holds with most of both folded ladder frames hidden by the opaque stone face for two seconds (7) reverses around the same edge into full view \\*
Edit 1 & [repetition; +48 fr; 216$\rightarrow$264] Slide the tray's nose onto the coping's top edge and back off 3 times. \\*
Edit 2 & [tempo; $\times$1.2 speed; 264$\rightarrow$220] Make the whole sequence 1.2$\times$ quicker. \\*
Edit 3 & [spatial target; same length; 220$\rightarrow$220] After coming back out from behind the pier, end folded beside the low stone coping instead of at the pier. \\
\midrule
\textbf{T09} & \textbf{corgi} in \textit{closet} 192 frames \\*
Prompt & The corgi starts on the floor in front of the small wooden step stool, hops up onto its top, jumps down and scampers behind the cherry-wood drawer island until it disappears, pokes its head out past the island's right end, then bounds back out toward the front and flops over onto its back. \\*
Subparts & (1) starts on the floor in front of the small wooden step stool (2) hops up onto its top (3) jumps down and scampers behind the cherry-wood drawer island until it disappears (4) pokes its head out past the island's right end (5) bounds back out toward the front (6) flops over onto its back \\*
Edit 1 & [occlusion path; +48 fr; 192$\rightarrow$240] After poking its head out, go back behind the island once more, then poke its head out again. \\*
Edit 2 & [spatial target; same length; 240$\rightarrow$240] End on top of the step stool instead of the floor: jump onto it, then flop onto its back there. \\*
Edit 3 & [tempo; $\times$1.4 speed; 240$\rightarrow$171] Play the whole motion 1.4$\times$ faster. \\
\midrule
\textbf{T10} & \textbf{golden retriever puppy} in \textit{dining room} 144 frames \\*
Prompt & A golden retriever puppy bounds across the wooden floor from beside the white armchair on the right to the dining table, noses along the legs of the front-right chair, then startles, springs backward and bolts under the table to cower among the chair legs, and finally creeps out on the left beside the front-left chair, tail wagging hard. \\*
Subparts & (1) starts beside the white armchair on the right and bounds across the wooden floor to the dining table (2) sniffs its way along the legs of the front-right cream-cushioned chair (3) startles, springs backward and bolts under the table to cower among the chair legs (4) creeps back out on the left side next to the front-left chair, tail wagging hard \\*
Edit 1 & [manner; +36 fr; 144$\rightarrow$180] Walk from the armchair to the table at half speed instead of bounding. \\*
Edit 2 & [occlusion path; same length; 180$\rightarrow$180] Instead of going under the table, run along its front edge, staying in view, to the front-left chair. \\*
Edit 3 & [added action; +36 fr; 180$\rightarrow$216] At the end, do a play bow toward the camera (front legs flat on the floor, rump up). \\
\midrule
\textbf{T11} & \textbf{green iguana} in \textit{florist} 216 frames \\*
Prompt & From the tiled floor in the near foreground, just in front of the small light-wood stool, the green iguana clambers onto its seat, scrabbles up onto the wooden top of the white-columned counter, creeps along its front edge to the tall vase of red gerberas, does three push-up bobs at the blooms with its dewlap flared, whips its tail in a wide arc, then climbs headfirst down the right column to the floor. \\*
Subparts & (1) begins on the tiled floor in the near foreground, just in front of the small light-wood stool (2) clambers onto the stool's seat (3) scrabbles up from the seat onto the wooden top of the white-columned counter (4) creeps slowly along the counter's front edge to the tall vase of red gerberas (5) does three push-up bobs at the red blooms, dewlap flared (6) whips its long tail in a wide arc (7) turns and climbs headfirst down the right column to the floor \\*
Edit 1 & [repetition; +24 fr; 216$\rightarrow$240] Whip the tail twice, once to each side. \\*
Edit 2 & [manner; same length; 240$\rightarrow$240] Cross the counter edge to the gerberas in quick dashes with sudden freezes, not a steady creep. \\*
Edit 3 & [tempo; $\times$1.45 speed; 240$\rightarrow$166] Speed the whole motion up to 1.45$\times$. \\
\midrule
\textbf{T12} & \textbf{RC forklift} in \textit{gameroom} 216 frames \\*
Prompt & Beside the nearest carved leg of the green-felt pool table, the RC forklift raises and lowers its forks. The camera pans gently along the near apron as the forklift drives beneath it with its forks low, then holds while the cab and upper body are hidden for two seconds; low fork tips or wheels may show. The camera pans gently right as the forklift emerges at the table's visible right side, then zooms a little closer as it aligns its forks against the outside face of the nearest reconstructed carved leg and raises them gently until they touch without lifting the table. The forklift backs away and lowers its forks as the camera eases back toward a wider view. \\*
Subparts & (1) starts beside the nearest carved leg of the green-felt pool table (2) raises and lowers its forks, keeping them low for the under-table passage (3) drives beneath the solid near apron as the camera pans gently along it, then holds with its cab and upper body hidden for two seconds while the camera holds still (4) emerges at the table's visible right side as the camera pans gently right (5) aligns its forks against the outside face of the nearest reconstructed carved leg as the camera begins a gentle zoom toward the fork tips (6) raises the forks gently until they touch without lifting the table as the camera settles into the closer framing (7) backs away and lowers its forks as the camera eases back toward a wider view \\*
Edit 1 & [added action; +24 fr; 216$\rightarrow$240] After backing away, spin one full circle in place. \\*
Edit 2 & [manner; same length; 240$\rightarrow$240] Brake sharply at every stop so the forklift's body pitches forward. \\*
Edit 3 & [tempo; $\times$0.9 speed; 240$\rightarrow$267] Slow everything to 0.9$\times$ pace. \\
\midrule
\textbf{T13} & \textbf{RC dump truck} in \textit{garage} 216 frames \\*
Prompt & Headlights blinking, the yellow RC dump truck pulls away from the concrete floor in the near foreground, rumbles left to the black engine hoist and noses between its two splayed legs, backs straight out, swings round in a tight three-point turn, reverses up against the black sawhorse holding the red wheelbarrow, and tips its bed all the way up before slamming it down. \\*
Subparts & (1) starts on the concrete floor in the near foreground, headlights blinking, and pulls away (2) rumbles left to the black engine hoist (3) noses in between the hoist's two long splayed legs (4) backs straight out (5) swings round in a tight three-point turn (6) reverses up against the black sawhorse holding the red wheelbarrow (7) tips its dump bed all the way up, then slams it back down \\*
Edit 1 & [amplitude; same length; 216$\rightarrow$216] Tip the bed only halfway up (about 25$^\circ$). \\*
Edit 2 & [spatial target; same length; 216$\rightarrow$216] Reverse up against the black garbage bag by the brown column instead of the sawhorse. \\*
Edit 3 & [repetition; +60 fr; 216$\rightarrow$276] Tip the bed 3 times instead of once. \\
\midrule
\textbf{T14} & \textbf{RC garbage truck with lifter arm} in \textit{grocerystore} 144 frames \\*
Prompt & From the tiled floor in front of the white checkout counter's diamond panel, the RC garbage truck drives left as the camera pans gently with it. It swings around the counter's left end and disappears behind it while the camera stops on the visible corner. A few seconds later it backs out around the same end, then races right past the blue basket stack toward the silver trash can as the camera pans smoothly right. The camera settles beside the trash can and zooms a little closer as the truck swings its lifter arm up over its cab and back down. \\*
Subparts & (1) starts on the tiled floor in front of the diamond-tiled panel of the white checkout counter (2) drives left and swings around the counter's left end, disappearing behind it as the camera pans gently left and then holds on the visible corner (3) a few seconds later backs out from behind the same end while the camera remains on the corner (4) races right past the blue basket stack to the silver trash can as the camera pans smoothly right, then swings its lifter arm up over its cab and back down as the camera settles and zooms a little closer \\*
Edit 1 & [occlusion path; same length; 144$\rightarrow$144] Swing only partway around the counter's left end, so the truck's rear stays in view, then back out. \\*
Edit 2 & [repetition; +48 fr; 144$\rightarrow$192] Swing the lifter arm up over the cab and down 3 times. \\*
Edit 3 & [tempo; $\times$1.5 speed; 192$\rightarrow$128] Play everything at one and a half times the speed. \\
\midrule
\textbf{T15} & \textbf{Canada goose} in \textit{gym} 144 frames \\*
Prompt & From the floor in front of the black weight machine, the Canada goose hops up onto its black padded seat, spreads its wings and beats them hard for 3 seconds, then launches back down to the floor with wings outstretched. \\*
Subparts & (1) stands on the floor in front of the black weight machine (2) hops up onto its black padded seat (3) spreads its wings and beats them hard for 3 seconds (4) launches back down to the floor with wings outstretched \\*
Edit 1 & [added action; same length; 144$\rightarrow$144] While beating its wings, point the head at the wall mirror on the right. \\*
Edit 2 & [manner; same length; 144$\rightarrow$144] Keep the wings half-open during the hop up onto the seat. \\*
Edit 3 & [spatial target; same length; 144$\rightarrow$144] Land on the floor in front of the wall mirror instead of in front of the machine. \\
\midrule
\textbf{T16} & \textbf{telepresence robot} in \textit{hairsalon} 216 frames \\*
Prompt & Starting beside the large pink salon chair in the right foreground, the telepresence robot rolls left across the front of the center chair, retracts its mast, and curves around the visible right edge of the left station's pink chair. It holds behind that chair's solid reconstructed back and seat with its base and lowered mast mostly hidden for two seconds; the top of the screen may show. It reverses around the same edge into view, telescopes its mast to full height, and tilts its screen down toward the existing black rolling trolley. \\*
Subparts & (1) starts beside the large pink salon chair in the right foreground (2) rolls left across the front of the center chair (3) retracts its mast and curves around the visible right edge of the left station's pink chair (4) holds with its base and lowered mast mostly hidden by the chair's solid back and seat for two seconds (5) reverses around the same edge into full view (6) telescopes its mast to full height (7) tilts its screen down toward the existing black rolling trolley \\*
Edit 1 & [amplitude; same length; 216$\rightarrow$216] Lower the mast only halfway before curving behind the left station's chair. \\*
Edit 2 & [spatial target; +24 fr; 216$\rightarrow$240] After reversing into view, roll over to stop beside the black rolling trolley before raising the mast. \\*
Edit 3 & [added action; same length; 240$\rightarrow$240] Tilt the screen toward the large pink chair in the right foreground instead of the trolley. \\
\midrule
\textbf{T17} & \textbf{self-driving power wheelchair (unoccupied)} in \textit{hospitalroom} 216 frames \\*
Prompt & The empty power wheelchair starts on the open floor beside the grey-blue recliner and rolls around the recliner's visible left side to its far side. It stops where the recliner's broad opaque back hides the wheelchair's seat and central frame for two seconds; its own backrest or footplates may remain visible. It reverses along the same path into full view, drives beside the hospital bed's visible end, makes a slow half-turn, then docks nose-first against the recliner and flips its footplates up. \\*
Subparts & (1) starts on the open floor beside the grey-blue recliner (2) rolls around the recliner's visible left side to its far side (3) holds with its seat and central frame hidden by the recliner's opaque back for two seconds (4) reverses along the same path into full view (5) drives beside the hospital bed's visible end (6) reverses while making a slow half-turn (7) docks nose-first against the recliner and flips its footplates up \\*
Edit 1 & [manner; same length; 216$\rightarrow$216] Accelerate and brake gradually at every start and stop. \\*
Edit 2 & [amplitude; +24 fr; 216$\rightarrow$240] Make the turn beside the hospital bed a full turn instead of a half-turn. \\*
Edit 3 & [added action; +24 fr; 240$\rightarrow$264] After flipping the footplates up, back off and turn to face the hospital bed's end. \\
\midrule
\textbf{T18} & \textbf{emperor penguin} in \textit{inside bus} 144 frames \\*
Prompt & Starting on the floor beside the nearest blue patterned seat on the right, the emperor penguin flops its chest onto the seat and scrambles up to stand on it, flaps its flippers hard three times, swivels to face the left side of the bus, then belly-flops off and toboggans a short way down the aisle floor toward the back. \\*
Subparts & (1) starts on the floor beside the nearest blue patterned seat on the right, flops its chest onto the seat and scrambles up to stand on it (2) flaps its flippers hard three times (3) swivels round to face the left side of the bus (4) belly-flops off the seat and toboggans a short way down the aisle floor toward the back of the bus \\*
Edit 1 & [tempo; $\times$0.6 speed; 144$\rightarrow$240] Slow the whole clip down to 0.6$\times$ speed. \\*
Edit 2 & [spatial target; same length; 240$\rightarrow$240] Toboggan across the aisle to the foot of the seats on the left side of the bus instead of toward the back. \\*
Edit 3 & [amplitude; same length; 240$\rightarrow$240] Flap the flippers in small, tight beats held close to the body. \\
\midrule
\textbf{T19} & \textbf{spherical rolling robot with a dome head} in \textit{inside subway} 192 frames \\*
Prompt & The spherical rolling robot rolls out from the sunlit floor in the near foreground, cuts right around the nearest steel pole, swerves back left around the next pole in the middle of the car, veers right to the dark-blue bench seats and bumps its body against their front, then rocks back and whips its dome head around in a full spin. \\*
Subparts & (1) rolls out from the sunlit floor in the near foreground, left of the nearest steel pole (2) cuts right around the nearest steel pole (3) swerves back left around the next pole in the middle of the car (4) veers right to the dark-blue bench seats on the right side of the car (5) bumps its body gently against the front of the bench (6) then rocks back and whips its dome head around in a full spin \\*
Edit 1 & [repetition; +48 fr; 192$\rightarrow$240] Bump the front of the dark-blue bench seats 3 times, rocking back after each. \\*
Edit 2 & [amplitude; +24 fr; 240$\rightarrow$264] Spin the dome head round twice instead of once. \\*
Edit 3 & [spatial target; same length; 264$\rightarrow$264] Veer left to the bench seats on the other side of the car instead of the right. \\
\midrule
\textbf{T20} & \textbf{toy fire truck with extending ladder} in \textit{kindergarden} 216 frames \\*
Prompt & Parked on the floor in front of the green-legged round table with the stacked green chairs, the toy fire truck rolls up alongside it, extends its ladder up to the tabletop edge, retracts it flat, drives behind the grey trash can out of sight, reappears past its right side heading to the green-and-white shelf unit, then swings its ladder round and extends it over the shelf's top. \\*
Subparts & (1) parked on the floor in front of the green-legged round table with the stacked green chairs (2) rolls up alongside the table (3) raises and extends its ladder up to the tabletop edge (4) retracts the ladder flat (5) drives behind the grey trash can and disappears (6) reappears past its right side and heads to the low green-and-white shelf unit (7) swings its ladder round and extends it over the shelf's top \\*
Edit 1 & [occlusion path; same length; 216$\rightarrow$216] Drive past the front of the grey trash can instead of behind it, staying in view. \\*
Edit 2 & [spatial target; same length; 216$\rightarrow$216] Head for the red vinyl mat instead of the green-and-white shelf unit, and extend the ladder out over the mat. \\*
Edit 3 & [amplitude; same length; 216$\rightarrow$216] Extend the ladder only halfway out over the red vinyl mat. \\
\midrule
\textbf{T21} & \textbf{ferret} in \textit{kitchen} 216 frames \\*
Prompt & A sable ferret starts on the honey-wood floor in front of the stainless-steel dishwasher, scrabbles at its door with both front paws, bounces sideways toward the black table in a hopping war dance, slinks under it among the chrome chair legs, pokes its head out beside the nearer black chair, scrambles onto that chair's seat, then leaps onto the black tabletop. \\*
Subparts & (1) starts on the honey-wood floor right in front of the stainless-steel dishwasher (2) scrabbles at the dishwasher door with both front paws (3) drops away and bounces sideways across the floor in a hopping war dance toward the black table (4) flattens and slinks under the black table among the chrome chair legs, out of sight (5) pokes its head back out beside the nearer black chair (6) scrambles up onto the nearer black chair's seat (7) leaps from the seat onto the black tabletop \\*
Edit 1 & [amplitude; same length; 216$\rightarrow$216] Make the final leap onto the tabletop twice as high. \\*
Edit 2 & [repetition; +36 fr; 216$\rightarrow$252] Poke the head out beside the nearer chair 3 times, pulling it back under the table in between. \\*
Edit 3 & [tempo; $\times$1.3 speed; 252$\rightarrow$194] Play the whole motion 1.3$\times$ faster. \\
\midrule
\textbf{T22} & \textbf{industrial robot arm} in \textit{laboratorywet} 192 frames \\*
Prompt & On the near-left corner of the black lab island, the industrial arm lowers its open gripper around the white squeeze bottle as the camera gently zooms toward the gripper. It grips gently without moving the bottle, then releases and withdraws. The camera pans slightly across the island as the arm rotates its wrist a quarter turn and aligns one fingertip just above the large blue tissue box's front top edge. The gripper moves over that edge and lowers behind the box's opaque face until the gripper and lower forearm are hidden for two seconds, while the camera holds on the box's edge. The arm raises them back into view and folds back as the camera eases out toward its opening framing. \\*
Subparts & (1) starts folded on the near-left corner of the black lab island with its gripper above the white squeeze bottle (2) lowers its open fingers around the bottle and grips gently without lifting or shifting it as the camera gently zooms toward the gripper (3) opens the fingers and withdraws clear of the bottle (4) rotates its wrist a quarter turn and aligns one fingertip just above the blue tissue box's front top edge as the camera pans slightly across the island (5) moves the gripper over the edge and lowers it behind the box until the gripper and lower forearm are hidden for two seconds while the camera holds on the box's edge (6) raises the gripper back into view and folds the arm back as the camera eases out toward its opening framing \\*
Edit 1 & [amplitude; same length; 192$\rightarrow$192] Turn the wrist a half turn instead of a quarter turn. \\*
Edit 2 & [repetition; +48 fr; 192$\rightarrow$240] Close and open the gripper on the white squeeze bottle 3 times before withdrawing. \\*
Edit 3 & [manner; same length; 240$\rightarrow$240] Move the arm in short steps with a brief stop after each, instead of in continuous sweeps. \\
\midrule
\textbf{T23} & \textbf{river otter} in \textit{laundromat} 216 frames \\*
Prompt & From the white floor in the near foreground beside the right-hand white plastic chair, the river otter springs onto its seat, scrambles onto the orange tabletop, belly-slides to its left edge and drops to the floor. As the camera gently zooms toward the light-wood table with the black chairs, the otter bounds down the aisle and dives under that table, partly hidden by the chairs and tabletop while the camera holds on it. It pops out on the table's left side by the wire laundry cart and rears up with front paws on the cart's rim, sniffing, then bounds back toward the orange table as the camera eases back to its opening framing. \\*
Subparts & (1) starts on the white floor in the near foreground beside the right-hand white plastic chair (2) springs onto the chair's seat and scrambles up onto the orange tabletop (3) belly-slides across the orange tabletop to its left edge and drops to the floor (4) bounds down the aisle to the light-wood table with the black chairs as the camera gently zooms toward that table (5) dives under the table, partly hidden by the black chairs and the tabletop, while the camera holds on the table (6) pops out on the table's left side by the wire laundry cart and rears up with its front paws on the cart's rim, sniffing (7) drops down and bounds back toward the orange table as the camera eases back to its opening framing \\*
Edit 1 & [occlusion path; same length; 216$\rightarrow$216] Run along the near side of the light-wood table in full view rather than diving under it. \\*
Edit 2 & [repetition; +48 fr; 216$\rightarrow$264] Rear up at the wire laundry cart three times, dropping to all fours in between. \\*
Edit 3 & [added action; +24 fr; 264$\rightarrow$288] Roll over once on the floor beside the laundry cart before bounding back. \\
\midrule
\textbf{T24} & \textbf{scarlet macaw} in \textit{livingroom} 168 frames \\*
Prompt & Perched on the top of the black leather sofa's backrest near its right end, the scarlet macaw flies to the red egg chair by the window and lands on its rim, flaps over to the right end of the glossy black TV stand, swoops down onto the sofa seat and crouches low behind the backrest, mostly hidden though its head or tail tip may still show, then bursts back up onto the backrest with wings spread wide. \\*
Subparts & (1) perched on the top of the black leather sofa's backrest, near its right end (2) takes off and flies to the red egg chair by the window, landing on its rim (3) flaps over to the glossy black TV stand and lands on its right end (4) swoops down onto the sofa seat and crouches low behind the tall backrest, mostly hidden, though its head or tail tip may still show above the backrest (5) bursts back up onto the backrest with its wings spread wide \\*
Edit 1 & [spatial target; same length; 168$\rightarrow$168] Land on the left end of the TV stand instead of the right end. \\*
Edit 2 & [occlusion path; same length; 168$\rightarrow$168] Crouch low on the floor beside the sofa's right end in plain view rather than hiding behind the backrest. \\*
Edit 3 & [manner; same length; 168$\rightarrow$168] Make every flight a low, fast swoop that skims just above the floor before rising to the perch. \\
\midrule
\textbf{T25} & \textbf{security patrol robot with rotating dome} in \textit{lobby} 192 frames \\*
Prompt & From the polished stone floor in the right foreground, the white security patrol robot rolls up to the giant bronze sphere sculpture, halts to spin its camera dome a full turn, glides behind the sphere, re-emerges past its left side, crosses to the left white column, and pivots its body back and forth to sweep its dome along the row of black chairs beside it. \\*
Subparts & (1) starts on the polished stone floor in the right foreground and rolls up to the giant bronze sphere sculpture (2) halts and spins its camera dome a full turn (3) glides behind the sphere, mostly hidden (4) re-emerges past the sphere's left side (5) crosses to the left white column and stops beside it (6) pivots its whole body back and forth to sweep its dome along the row of black chairs beside the column \\*
Edit 1 & [occlusion path; same length; 192$\rightarrow$192] Circle the bronze sphere along its near side instead of gliding behind it. \\*
Edit 2 & [added action; same length; 192$\rightarrow$192] Keep the dome's camera turned toward the bronze sphere while crossing to the column. \\*
Edit 3 & [spatial target; same length; 192$\rightarrow$192] Cross to the right white column instead of the left one, and sweep the dome toward the black chairs from there. \\
\midrule
\textbf{T26} & \textbf{flamingo} in \textit{locker room} 216 frames \\*
Prompt & From the floor, the flamingo steps onto the near end of the long wooden bench on the right, strides partway along the bench top, balances on one leg with wings spread wide, flaps down, stalks left behind the central bank of grey lockers, disappearing, reappears at its left end, and hops onto the long wooden bench in the left foreground, folding its neck into an S. \\*
Subparts & (1) starts on the floor at the near end of the long wooden bench on the right and steps up onto it (2) strides partway along the bench top (3) stops and balances on one leg with its wings spread wide (4) flaps down to the floor (5) stalks left behind the central bank of grey lockers, disappearing (6) reappears at the locker bank's left end (7) hops onto the long wooden bench in the left foreground and folds its neck into an S \\*
Edit 1 & [amplitude; same length; 216$\rightarrow$216] Stride the full length of the right bench top, not just partway. \\*
Edit 2 & [repetition; +48 fr; 216$\rightarrow$264] Do the one-legged wings-spread balance twice, switching legs in between. \\*
Edit 3 & [tempo; $\times$1.6 speed; 264$\rightarrow$165] Run the whole clip at 1.6$\times$ speed. \\
\midrule
\textbf{T27} & \textbf{robot vacuum} in \textit{meeting room} 168 frames \\*
Prompt & The robot vacuum starts on the floor in front of the nearest black mesh chair, bumps the chair's wheeled base, turns and slips under the mahogany table, travels hidden beneath the tabletop for about 3 seconds, then emerges from under the table's left end beside the leftmost black chair and zigzags back toward the front, side brushes whirring. \\*
Subparts & (1) starts on the floor in front of the nearest black mesh chair (2) bumps the chair's wheeled base, turns and slips under the mahogany table (3) travels hidden beneath the tabletop for about 3 seconds (4) emerges from under the table's left end beside the leftmost black chair (5) zigzags back toward the front, side brushes whirring \\*
Edit 1 & [repetition; +48 fr; 168$\rightarrow$216] Bump the chair's base 3 times instead of once, backing off about 20 cm between bumps. \\*
Edit 2 & [occlusion path; same length; 216$\rightarrow$216] Instead of going under the table, drive around its near edge, staying in view, to the leftmost chair. \\*
Edit 3 & [manner; +72 fr; 216$\rightarrow$288] Drive the whole route in 0.5 m segments with a 0.5 s stop after each. \\
\midrule
\textbf{T28} & \textbf{RC tank with rotating turret} in \textit{movietheater} 168 frames \\*
Prompt & The RC tank sits on the carpet beside the left armrest of the nearest row of tan recliners, swings its turret around toward the screen, rolls forward past the end of the row and pivots right to run along the front of the recliners, vanishing behind their high backs, then reverses slowly back out into view and spins its turret a half-turn to point back the way it came. \\*
Subparts & (1) sits on the carpet beside the left armrest of the nearest row of tan recliners (2) swings its turret around toward the screen (3) rolls forward past the end of the row and pivots right to run along the front of the recliners, vanishing behind their high backs (4) reverses slowly back out into view (5) spins its turret a half-turn to point back the way it came \\*
Edit 1 & [occlusion path; same length; 168$\rightarrow$168] Run along the front of the row only as far as the first recliner, staying partly in view, before reversing. \\*
Edit 2 & [added action; same length; 168$\rightarrow$168] Keep the turret pointed at the screen while running along the row and backing out. \\*
Edit 3 & [manner; same length; 168$\rightarrow$168] Lurch forward in short jolts instead of rolling smoothly. \\
\midrule
\textbf{T29} & \textbf{life-size wooden artist's mannequin} in \textit{museum} 120 frames \\*
Prompt & Standing on the grey floor just right of the long wooden bench in the foreground, the life-size wooden artist's mannequin steps up onto the bench's empty right end in one high stride, then flings both arms straight overhead and folds forward into a deep, slow bow until its fingertips touch its toes. \\*
Subparts & (1) starts standing on the grey floor just right of the long wooden bench in the foreground (2) steps up onto the bench's empty right end in one high stride (3) flings both arms straight overhead, then folds forward into a deep, slow bow until its fingertips touch its toes \\*
Edit 1 & [amplitude; same length; 120$\rightarrow$120] Stop the bow when the torso is level with the floor, instead of folding down to the toes. \\*
Edit 2 & [repetition; +48 fr; 120$\rightarrow$168] Bow 3 times, straightening up between bows. \\*
Edit 3 & [manner; same length; 168$\rightarrow$168] Make every move a separate jointed step, freezing for a moment between moves. \\
\midrule
\textbf{T30} & \textbf{lop-eared rabbit} in \textit{nursery} 192 frames \\*
Prompt & On the carpet in the near foreground between the big plush dog and the beige recliner, the lop-eared rabbit kicks off a twisting binky, bounds onto the plush dog's back, leaps off and scoots under the white cloth-draped side table on the left, vanishing, pokes its head out from under the hem and hops free, races right onto the recliner's seat, then grooms, pulling each long ear down with its forepaws. \\*
Subparts & (1) starts on the carpet in the near foreground between the big plush dog and the beige recliner and kicks off a twisting binky (2) bounds up onto the plush dog's back (3) leaps off and scoots under the white cloth-draped side table on the left, vanishing (4) pokes its head out from under the cloth's hem and hops free (5) races right across the floor and springs up onto the recliner's seat (6) grooms on the seat, pulling each long ear down with its forepaws \\*
Edit 1 & [repetition; +24 fr; 192$\rightarrow$216] Kick off two twisting binkies in a row before bounding onto the plush dog. \\*
Edit 2 & [occlusion path; same length; 216$\rightarrow$216] Scoot past the front of the cloth-draped side table in full view rather than hiding under it. \\*
Edit 3 & [added action; +24 fr; 216$\rightarrow$240] On the recliner seat, sit up tall and turn toward the big plush dog before grooming. \\
\midrule
\textbf{T31} & \textbf{mobile robot arm on a wheeled base} in \textit{pantry} 192 frames \\*
Prompt & With its arm folded, the mobile robot starts on the open floor beside the white kitchen island and rolls around its visible left corner onto the far side. It stops with its wheeled base and folded lower arm hidden by the island's solid body for two seconds; the shoulder may remain above the top. It reverses around the same corner into full view, then unfolds its arm and slowly traces its gripper just clear of the white pantry-shelving frame's existing inner vertical edge before folding back. \\*
Subparts & (1) starts on the open floor beside the white kitchen island with its arm folded (2) rolls around the island's visible left corner onto its far side (3) holds with the base and folded lower arm hidden by the island's solid body for two seconds (4) reverses around the same corner into full view (5) unfolds its arm and traces the gripper just clear of the white pantry-shelving frame's existing inner vertical edge (6) folds the arm back without moving the island or shelving frame \\*
Edit 1 & [added action; same length; 192$\rightarrow$192] Keep the folded gripper pointed at the white pantry-shelving frame while circling the island. \\*
Edit 2 & [tempo; $\times$0.8 speed; 192$\rightarrow$240] Slow the whole motion to 0.8$\times$ speed. \\*
Edit 3 & [amplitude; same length; 240$\rightarrow$240] Trace only the lower half of the shelving frame's inner vertical edge. \\
\midrule
\textbf{T32} & \textbf{robotic hospital medicine cart with drawers} in \textit{prisoncell} 216 frames \\*
Prompt & The robotic medicine cart starts on the floor in front of the lower-left bunk and rolls diagonally toward the lower-right bunk. It passes around the visible end of the lower-right mattress onto its far side until the opaque mattress side hides the cart's middle drawer stack for two seconds, with the top bin and casters allowed to remain visible. It reverses around the same end into full view beside the bunk, slides its top drawer toward the mattress without touching it, then flips open its own top-bin lid. \\*
Subparts & (1) starts on the floor in front of the lower-left bunk (2) rolls diagonally toward the lower-right bunk (3) passes around the visible end of the lower-right mattress onto its far side (4) holds with its middle drawer stack hidden behind the opaque mattress side for two seconds (5) reverses around the same end into full view beside the bunk (6) slides its top drawer toward the mattress without touching it (7) flips open its own top-bin lid \\*
Edit 1 & [occlusion path; +48 fr; 216$\rightarrow$264] Wait behind the lower-right mattress twice as long before reversing out. \\*
Edit 2 & [tempo; $\times$1.1 speed; 264$\rightarrow$240] Speed the whole clip up to 1.1$\times$. \\*
Edit 3 & [added action; +24 fr; 240$\rightarrow$264] After flipping the lid open, rotate the cart to face the lower-left bunk. \\
\midrule
\textbf{T33} & \textbf{beagle} in \textit{restaurant} 192 frames \\*
Prompt & Nose to the tiles in the near foreground beside the nearest wooden chair, the beagle squeezes under the pink-clothed round table, mostly hidden beneath the cloth though its legs may show below the hem, emerges between the chair legs on its right side, bounds onto the blue seat of the right-hand chair, digs at the cushion with both front paws, then leaps down, trots back to the nearest chair and curls up tight in front of it. \\*
Subparts & (1) noses along the tiled floor in the near foreground beside the nearest wooden chair with the blue seat (2) squeezes under the pink-clothed round table, mostly hidden beneath the cloth though its legs may show below the hem (3) emerges on the right side of the table between the chair legs (4) springs up in one bound onto the blue seat of the wooden chair on the right (5) digs at the blue seat cushion with both front paws (6) leaps down, trots back to the nearest chair and curls up in a tight ball in front of it \\*
Edit 1 & [added action; +24 fr; 192$\rightarrow$216] Sniff along the hem of the pink tablecloth before squeezing under the table. \\*
Edit 2 & [tempo; $\times$0.65 speed; 216$\rightarrow$332] Slow the whole clip to 0.65$\times$ speed. \\*
Edit 3 & [spatial target; same length; 332$\rightarrow$332] Curl up on the blue seat of the right-hand chair after digging, not in front of the nearest chair. \\
\midrule
\textbf{T34} & \textbf{robotic swing-arm desk lamp} in \textit{restaurant kitchen} 120 frames \\*
Prompt & Folded low on the near end of the central stainless-steel prep table, the robotic swing-arm lamp unfolds its arm to full height and swings its shade in a wide arc up toward the hanging pot rack, then hops three times along the tabletop toward the far end. \\*
Subparts & (1) sits folded low on the near end of the central stainless-steel prep table (2) unfolds its arm to full height and swings its shade in a wide arc up toward the hanging pot rack (3) hops three times along the tabletop toward the far end \\*
Edit 1 & [repetition; +48 fr; 120$\rightarrow$168] Swing the shade through the arc 3 times instead of once. \\*
Edit 2 & [added action; same length; 168$\rightarrow$168] Keep the shade pointed at the pot rack during the hops. \\*
Edit 3 & [amplitude; same length; 168$\rightarrow$168] Make each hop twice as high, covering the same distance. \\
\midrule
\textbf{T35} & \textbf{red squirrel} in \textit{shoeshop} 192 frames \\*
Prompt & From the wooden floor in the near foreground in front of the left red ottomans, a red squirrel springs onto the front ottoman of the left pair as the camera gently zooms toward the ottomans, bounds across the gap onto the nearer ottoman of the right pair, rears up on its hind legs with its tail curled high, whips around and leaps back to the left ottoman, then leaps down to the floor and scampers back toward the camera as the camera eases back to its opening framing. \\*
Subparts & (1) starts on the wooden floor in the near foreground in front of the left red ottomans (2) springs onto the front ottoman of the left pair as the camera gently zooms toward the ottomans (3) bounds across the gap onto the nearer ottoman of the right pair (4) rears up on its hind legs with its tail curled high (5) whips around and leaps back to the left ottoman (6) leaps down to the floor and scampers back toward the camera as the camera eases back to its opening framing \\*
Edit 1 & [amplitude; same length; 192$\rightarrow$192] Make the leap back to the left ottoman a high, arcing jump. \\*
Edit 2 & [spatial target; same length; 192$\rightarrow$192] Bound onto the farther ottoman of the right pair rather than the nearer one. \\*
Edit 3 & [manner; same length; 192$\rightarrow$192] Move in jerky stop-start bursts, flicking the tail at every stop. \\
\midrule
\textbf{T36} & \textbf{mallard duck} in \textit{stairscase} 120 frames \\*
Prompt & In a burst of flapping, a mallard drake hops from the cream tile floor in the near foreground onto the wide flared bottom step of the wooden staircase, springs up two more steps with a wing-assisted jump each time, then spreads its wings and glides back down to land on the tiles at the foot of the stairs. \\*
Subparts & (1) starts on the cream tile floor in the near foreground in front of the wooden staircase and hops onto its wide flared bottom step with a burst of flapping (2) springs up two more steps, one wing-assisted jump at a time (3) spreads its wings and glides back down to land on the tile floor at the foot of the stairs \\*
Edit 1 & [repetition; +48 fr; 120$\rightarrow$168] Do the whole hop-up-and-glide-down a second time. \\*
Edit 2 & [amplitude; same length; 168$\rightarrow$168] Climb only one step above the bottom step on each climb. \\*
Edit 3 & [added action; +24 fr; 168$\rightarrow$192] After the last landing, waggle the tail and turn to look back up the staircase. \\
\midrule
\textbf{T37} & \textbf{RC rock crawler} in \textit{studiomusic} 216 frames \\*
Prompt & From the near foreground, the orange RC rock crawler turns around the visible right edge of the black office chair as the camera pans gently toward it. The camera holds on the chair while the crawler creeps behind its solid reconstructed body until most of the chassis is hidden for two seconds, with a wheel or antenna allowed to show. The crawler reverses around the same edge into view and swings right toward the wooden equipment rack as the camera pans with it. As its front wheels climb the rack's existing lower cabinet face and the chassis tilts steeply, the camera makes a small, slow sideways slide across the foreground to show the wheels from a slightly different angle, then settles as the crawler rolls back down. \\*
Subparts & (1) starts on the wooden floor in the near foreground (2) turns around the black office chair's visible right edge as the camera pans gently toward it (3) creeps behind its solid reconstructed body and holds with most of its chassis hidden for two seconds while the camera holds on the chair (4) reverses around the same edge into full view (5) swings right toward the wooden equipment rack as the camera pans with it (6) drives its front wheels up the existing lower cabinet face until the chassis tilts steeply as the camera makes a small, slow sideways slide across the foreground (7) rolls its front wheels back down to the floor as the camera settles on the wheels \\*
Edit 1 & [amplitude; same length; 216$\rightarrow$216] Climb the rack's lower cabinet face only half as high, with the chassis tilting much less. \\*
Edit 2 & [repetition; +48 fr; 216$\rightarrow$264] Climb the cabinet face and roll back down 3 times. \\*
Edit 3 & [tempo; $\times$0.85 speed; 264$\rightarrow$311] Let the full clip play out at 0.85$\times$ its pace. \\
\midrule
\textbf{T38} & \textbf{Mars-rover toy} in \textit{subway} 192 frames \\*
Prompt & With its camera mast folded, the Mars-rover toy starts on the open foreground floor and trundles toward the nearest marble pillar as the filming camera pans gently toward it. The rover curves around the pillar's visible left edge and continues just far enough behind its opaque body to hide the chassis for two seconds, with a wheel tip allowed to peek out, while the filming camera holds on the pillar. The filming camera makes a small pan back as the rover reverses around the same edge into full view, then tilts gently upward with the rising mast and settles on the head as the rover slowly pans its own camera from the pillar toward the reconstructed train on the left. \\*
Subparts & (1) starts on the open foreground floor with its camera mast folded (2) trundles toward the nearest marble pillar as the filming camera pans gently toward it (3) curves around the pillar's visible left edge and holds behind its opaque body with its chassis hidden for two seconds while the filming camera holds on the pillar (4) reverses around the same edge into full view as the filming camera makes a small pan back (5) raises its camera mast to full height as the filming camera tilts gently upward with it (6) slowly pans its own camera head from the pillar toward the train on the left while the filming camera settles on the head \\*
Edit 1 & [manner; same length; 192$\rightarrow$192] Rock the rover's body from side to side over its wheels as it trundles. \\*
Edit 2 & [repetition; +48 fr; 192$\rightarrow$240] Pan the mast camera from the pillar to the train and back 3 times. \\*
Edit 3 & [tempo; $\times$1.15 speed; 240$\rightarrow$209] Bring the overall pace up to 1.15$\times$. \\
\midrule
\textbf{T39} & \textbf{self-moving suitcase} in \textit{toystore} 168 frames \\*
Prompt & Lying flat in front of the left folding table, the smart suitcase retracts its pull handle flush. The camera pans slightly toward the table as the suitcase rolls beneath it behind the boxed board games until most of its shell is hidden, then holds through the two-second wait. The camera pans back as the suitcase reverses fully into view. As the suitcase unlatches and opens its lid, the camera makes a small, slow forward push, then tilts gently upward with the extending handle. \\*
Subparts & (1) starts lying flat on the floor in front of the left folding table, with its pull handle extended (2) retracts the handle flush with its shell and keeps the lid latched (3) rolls beneath the table behind the boxed board games as the camera pans slightly toward the table, then waits for two seconds with most of its shell hidden while the camera holds still (4) reverses back into the open foreground until the whole shell is visible as the camera pans back (5) unlatches and opens its lid as the camera makes a small, slow forward push, then extends the handle as the camera tilts gently upward \\*
Edit 1 & [occlusion path; same length; 168$\rightarrow$168] Roll only far enough under the table to hide the rear half of the shell, keeping the front in view. \\*
Edit 2 & [added action; +24 fr; 168$\rightarrow$192] After the lid is open, turn the suitcase round to face the boxed board games under the table. \\*
Edit 3 & [manner; same length; 192$\rightarrow$192] Tip the suitcase onto two wheels whenever it rolls. \\
\midrule
\textbf{T40} & \textbf{self-balancing mini segway robot} in \textit{tv studio} 192 frames \\*
Prompt & Balanced upright on the wooden floor beside the big studio camera pedestal in the right foreground, the white self-balancing robot zips left and threads between the two dark plum armchairs, curves round to slip behind the right-hand beige armchair and vanish, shoots back out past its right arm, rolls back to the camera pedestal, and brakes into a deep forward bow, round head tilted down. \\*
Subparts & (1) starts balanced upright on the wooden floor beside the base of the big studio camera pedestal in the right foreground (2) zips left and threads between the two dark plum armchairs (3) curves round to slip behind the right-hand beige armchair and vanish (4) shoots back out past the beige armchair's right arm (5) rolls back to the big camera pedestal (6) brakes into a deep forward bow, its round head tilted down \\*
Edit 1 & [occlusion path; same length; 192$\rightarrow$192] Pass in front of the right-hand beige armchair instead of slipping behind it. \\*
Edit 2 & [spatial target; same length; 192$\rightarrow$192] Bow beside the brown tufted leather ottoman instead of back at the camera pedestal. \\*
Edit 3 & [tempo; $\times$0.7 speed; 192$\rightarrow$274] Stretch the whole motion out to 0.7$\times$ speed. \\
\midrule
\textbf{T41} & \textbf{hen} in \textit{waitingroom} 168 frames \\*
Prompt & With a single flapping jump the hen goes from the grey carpet in the near foreground onto the light-wood coffee table, struts to its far end and flings both wings wide, flapping hard for three seconds, flutters across onto the navy seat of the chair just behind the table, then beats its wings twice more and hops down to the carpet. \\*
Subparts & (1) starts on the grey carpet in the near foreground in front of the light-wood coffee table (2) flaps up onto the tabletop in a single jump (3) struts to the far end of the table and flings both wings wide, flapping hard for three seconds (4) flutters across onto the navy seat of the chair just behind the table (5) beats its wings twice more and hops down to the carpet \\*
Edit 1 & [occlusion path; same length; 168$\rightarrow$168] Hop down behind the navy chair so the chair partly hides the hen, then step back out beside it onto the carpet. \\*
Edit 2 & [amplitude; same length; 168$\rightarrow$168] At the far end of the table, half-open the wings and flap them in small beats. \\*
Edit 3 & [manner; same length; 168$\rightarrow$168] Bob the head forward with every step. \\
\midrule
\textbf{T42} & \textbf{quadcopter drone} in \textit{warehouse} 144 frames \\*
Prompt & Lifting off the floor in front of the nearest pallet of cartons, the quadcopter drone rises and slips behind the tall carton at the centre until it vanishes, pops back up over that carton's top edge, then swoops down to land on the lid of the left carton on the nearest pallet. \\*
Subparts & (1) lifts off the floor in front of the nearest pallet of cartons (2) rises and slips behind the tall carton at the centre until it vanishes (3) pops back up over that carton's top edge (4) swoops down to land on the lid of the left carton on the nearest pallet \\
Edit 1 & [repetition; +48 fr; 144$\rightarrow$192] Drop back behind the tall carton and pop up over its top edge 2 more times before swooping down. \\*
  Edit 2 & [spatial target; same length; 192$\rightarrow$192] Land on the lid of the right carton on the nearest pallet instead of the left one. \\*
  Edit 3 & [added action; +24 fr; 192$\rightarrow$216] After landing, lift off again and hop across onto the lid of the left carton, landing there. \\
\end{longtable}
}

\end{document}